\documentclass{article}
\pdfoutput=1
\usepackage{arxiv}
\AtBeginDocument{\newgeometry{textwidth=5.5in, textheight=9in, top=1in, headheight=14pt, headsep=25pt, footskip=30pt}}

\usepackage[T1]{fontenc}
\usepackage{times}
\usepackage{amsmath, amsthm}
\usepackage{newtxmath}
\usepackage[varqu,varl,scaled=.95]{zi4}
\usepackage{microtype}

\usepackage[table]{xcolor}
\definecolor{accent}{HTML}{034F46}   
\definecolor{tint}{HTML}{F1F5F3}     
\definecolor{tintrow}{HTML}{E1EBE7}  
\definecolor{trained}{gray}{0.38}    

\usepackage[round,semicolon]{natbib}
\usepackage{graphicx}
\usepackage{booktabs, tabularx}
\usepackage{enumitem}
\usepackage{placeins}
\usepackage[font=small,labelfont={bf,color=accent},labelsep=period,skip=6pt,singlelinecheck=false]{caption}
\usepackage{tcolorbox}
\tcbuselibrary{skins,breakable}
\usepackage[colorlinks,allcolors=accent]{hyperref}
\hypersetup{pdftitle={They Train the Fusion. We Measure It.}, pdfauthor={Madhav Khanal, Fanurs Chi-En Teh, Kimberly Elenberg, Artur Dubrawski}}
\usepackage{url}

\newcommand*{\doi}[1]{doi: \href{https://doi.org/#1}{\begingroup\fontencoding{T1}\urlstyle{rm}\Url{#1}}}
\graphicspath{{figures/}}

\makeatletter
\renewcommand{\normalsize}{%
  \@setfontsize\normalsize\@xpt{11.6}%
  \abovedisplayskip 7\p@ \@plus 2\p@ \@minus 4\p@
  \abovedisplayshortskip 2\p@ \@plus 2\p@
  \belowdisplayskip \abovedisplayskip
  \belowdisplayshortskip 5\p@ \@plus 2\p@ \@minus 2\p@}
\normalsize
\renewcommand{\section}{\@startsection{section}{1}{\z@}%
  {-2.6ex \@plus -0.6ex \@minus -0.2ex}{1.1ex \@plus 0.2ex}{\large\bfseries\raggedright\color{accent}}}
\renewcommand{\subsection}{\@startsection{subsection}{2}{\z@}%
  {-2.0ex \@plus -0.5ex \@minus -0.2ex}{0.6ex \@plus 0.2ex}{\normalsize\bfseries\raggedright}}
\renewcommand{\subsubsection}{\@startsection{subsubsection}{3}{\z@}%
  {-1.6ex \@plus -0.4ex \@minus -0.2ex}{0.3ex \@plus 0.2ex}{\normalsize\bfseries\raggedright}} 
\renewcommand{\paragraph}{\@startsection{paragraph}{4}{\z@}%
  {1.0ex \@plus 0.3ex \@minus 0.2ex}{-0.8em}{\normalsize\bfseries}}
\renewenvironment{table}{\@float{table}}{\end@float}
\makeatother
\newcommand{\needroom}[1]{\par\penalty0\relax\ifdim\dimexpr\pagegoal-\pagetotal\relax<#1\newpage\fi}

\tcbset{statement/.style={enhanced, breakable, frame hidden, boxrule=0pt, sharp corners, colback=tint,
  borderline west={1.6pt}{0pt}{accent},
  left=9pt, right=9pt, top=6pt, bottom=6pt, before skip=10pt plus 2pt minus 2pt, after skip=10pt plus 2pt minus 2pt}}
\newenvironment{statement}[1]{\par\noindent{\bfseries\color{accent}#1.}\enspace\ignorespaces}{\par}
\tcolorboxenvironment{statement}{statement}
\newcommand{\scorepart}[3][4.3em]{\underbrace{#2\vphantom{\tfrac12}}_{\makebox[#1][c]{\scriptsize #3}}}
\newtheoremstyle{maintext}{0pt}{0pt}{\upshape}{}{\bfseries\color{accent}}{.}{5pt plus 1pt minus 1pt}{}
\theoremstyle{maintext}
\newtheorem{proposition}{Proposition}
\newtheorem{corollary}[proposition]{Corollary}
\newtheorem{theorem}[proposition]{Theorem}
\theoremstyle{plain}
\tcolorboxenvironment{proposition}{statement}
\tcolorboxenvironment{corollary}{statement}
\tcolorboxenvironment{theorem}{statement}

\newlist{contributions}{enumerate}{1}
\setlist[contributions]{label={\bfseries\color{accent}\arabic*.}, leftmargin=1.7em, itemsep=3pt, topsep=2pt}
\newlist{parts}{enumerate}{1}
\setlist[parts]{label={(\alph*)}, leftmargin=1.8em, itemsep=1pt, topsep=2pt}
\newlist{steps}{enumerate}{1}
\setlist[steps]{label={\bfseries\arabic*.}, leftmargin=1.5em, itemsep=2pt, topsep=2pt}

\newcommand{\ourrow}{\rowcolor{tintrow}}          
\newcommand{\tr}[1]{\textcolor{trained}{#1}}      
\newcommand{\hd}[1]{\begin{tabular}[b]{@{}c@{}}#1\end{tabular}}  
\newcommand{\diff}[2]{\ensuremath{#1\ [#2]}}      
\newcolumntype{L}[1]{>{\raggedright\arraybackslash}p{#1}}
\newcolumntype{M}[1]{>{\centering\arraybackslash}p{#1}}
\newcolumntype{Y}{>{\raggedright\arraybackslash}X}
\newcolumntype{C}{>{\centering\arraybackslash}X}
\newcolumntype{W}[1]{>{\hsize=#1\hsize\centering\arraybackslash}X}

\newcommand{\ours}{Measured Fusion}
\newcommand{\freshQuestionRows}{646}
\newcommand{\freshProblemGroups}{448}
\newcommand{\freshBudget}{32}
\newcommand{\freshJudges}{5}
\newcommand{\freshScores}{2}
\newcommand{\freshBQuestions}{500}
\newcommand{\freshCProblemsAll}{500}
\newcommand{\freshCProblems}{342}
\newcommand{\freshCUnits}{594}
\newcommand{\freshCParityLo}{.993}
\newcommand{\gjpWeeklyEvents}{336}
\newcommand{\gjpWeeklyRows}{5{,}312}
\newcommand{\gjpWeeklyOrigins}{171}
\newcommand{\gjpWeeklyLabelsLo}{34}
\newcommand{\gjpWeeklyLabelsHi}{346}
\newcommand{\gjpWeeklySourceEvents}{382}
\newcommand{\gjpWeeklySourceOrigins}{197}
\newcommand{\gjpWeeklyMinReaders}{2}
\newcommand{\gjpWeeklyMinMeasurement}{20}
\newcommand{\gjpWeeklyMinLabels}{32}
\newcommand{\gjpWeeklyBootstrap}{2{,}000}
\newcommand{\gjpWeeklyRecoveredShare}{92}
\newcommand{\gjpWeeklyRecoveredShareLo}{20}
\newcommand{\gjpWeeklyRecoveredShareHi}{113}
\newcommand{\sameHeadSeeds}{10}
\newcommand{\sameHeadCeMinusProductBrier}{\ensuremath{-}.012}
\newcommand{\sameHeadCeMinusProductBrierLo}{\ensuremath{-}.023}
\newcommand{\sameHeadCeMinusProductBrierHi}{\ensuremath{-}.001}
\newcommand{\sameHeadCeMinusSumBrier}{\ensuremath{-}.009}
\newcommand{\sameHeadCeMinusSumBrierLo}{\ensuremath{-}.019}
\newcommand{\sameHeadCeMinusSumBrierHi}{+.002}
\newcommand{\sameHeadCeMinusFittedBrier}{\ensuremath{-}.002}
\newcommand{\sameHeadCeMinusFittedBrierLo}{\ensuremath{-}.003}
\newcommand{\sameHeadCeMinusFittedBrierHi}{\ensuremath{-}.001}
\newcommand{\hfcRawEvents}{197}
\newcommand{\hfcRawPredictions}{2{,}525}
\newcommand{\hfcCalEvents}{152}
\newcommand{\hfcCalPredictions}{1{,}635}
\newcommand{\hfcSourceGamma}{1.89}
\newcommand{\hfcRawMinusLogit}{+.012}
\newcommand{\hfcRawMinusLogitLo}{+.004}
\newcommand{\hfcRawMinusLogitHi}{+.019}
\newcommand{\superQuestions}{891}
\newcommand{\superAttempts}{16}
\newcommand{\superReadings}{57{,}024}
\newcommand{\superFields}{18}
\newcommand{\superEmptyAttempts}{309}
\newcommand{\superLabelsLo}{712}
\newcommand{\superLabelsHi}{714}
\newcommand{\superOracleAcc}{73.8}
\newcommand{\superJudgeBalancedLo}{58.3}
\newcommand{\superJudgeBalancedHi}{61.6}
\newcommand{\superLogisticC}{0.001}
\newcommand{\repeatCellOwnLo}{22}
\newcommand{\repeatCellOwnHi}{58}
\newcommand{\forecastEvents}{380}
\newcommand{\forecastFixedExponent}{2.5}
\newcommand{\forecastReadings}{319{,}908}
\newcommand{\mvRepTargets}{369}
\newcommand{\mvRepViews}{eight}
\newcommand{\mvRepSamples}{eight}
\newcommand{\mvRepAttributes}{three}
\newcommand{\mvRepPoolMinusNoLabels}{2.0}
\newcommand{\mvRepPoolMinusNoLabelsLo}{0.1}
\newcommand{\mvRepPoolMinusNoLabelsHi}{4.1}
\newcommand{\mvRepNoLabelsMinusMajority}{9.6}
\newcommand{\mvRepNoLabelsMinusMajorityLo}{5.5}
\newcommand{\mvRepNoLabelsMinusMajorityHi}{13.5}
\newcommand{\mvRepOffdiagTop}{.048}
\newcommand{\mvRepOffdiagTopLo}{.051}
\newcommand{\mvRepOffdiagTopHi}{.084}
\newcommand{\mvRepFrobFist}{.043}
\newcommand{\mvRepFrobFistLo}{.013}
\newcommand{\mvRepFrobFistHi}{.039}
\newcommand{\gjpRevTowardShare}{86}
\newcommand{\gjpRevSystematicShare}{39}
\newcommand{\gjpRevDriftShare}{.63}
\newcommand{\gjpRevDriftGate}{.10}
\newcommand{\gjpRevVarRatio}{1.56}
\newcommand{\gjpRevVarRatioLo}{1.50}
\newcommand{\gjpRevVarRatioHi}{1.63}
\newcommand{\gjpRevVarGate}{1.5}
\newcommand{\gjpRevPairs}{120{,}151}
\newcommand{\mvSumSceneAccDelta}{0.2}
\newcommand{\nFrozenVerifierPanels}{four}
\newcommand{\mvSumSceneBrierDelta}{.019}
\newcommand{\mvSumSceneEceSum}{.108}
\newcommand{\mvSumSceneEceBridge}{.036}
\newcommand{\mvSumHandBrierDelta}{.0007}
\newcommand{\priorMissLo}{0.0}
\newcommand{\priorMissHi}{33}
\newcommand{\priorMissImpliedThirtyTwo}{3.0}
\newcommand{\rcmlPublishedSceneAcc}{76.19}
\newcommand{\rcmlPublishedPieAcc}{94.71}
\newcommand{\nSceneSeeds}{30}
\newcommand{\nVisionBenchmarks}{three}
\newcommand{\swBar}{0.10}
\newcommand{\superVoteGap}{4.6}
\newcommand{\superVoteGapLo}{2.5}
\newcommand{\superVoteGapHi}{6.7}
\newcommand{\baronExponentLo}{1.78}
\newcommand{\baronExponentHi}{3.08}
\newcommand{\crowdMedian}{488}
\newcommand{\crowdKeff}{2.6}
\newcommand{\viewKeff}{1.7}
\newcommand{\hfcCalMeasuredBrier}{.128}

\newcommand{\IdenticalHeadBrierTable}{%
\begin{table}[htbp]
\caption{Brier score (lower is better) of eight sets of trained classifiers under each pool. Native fusion is the rule built into
TMC or RCML, so CE heads have none.}
\label{tab:identical_head_brier}
\footnotesize
\setlength{\tabcolsep}{3pt}
\begin{tabularx}{\linewidth}{ll*{4}{C}>{\columncolor{tintrow}}CCC}
\toprule
Dataset & Heads & \hd{Mean\\prob.} & \hd{Mean\\log-prob.} & Product & Sum & \cellcolor{white}\hd{Measured\\Fusion} & Fitted & Native \\
\midrule
Scene-15 & CE & .458 & .386 & .352 & .349 & .340 & .342 & \\
 & TMC & .545 & .516 & .430 & .435 & .445 & .440 & .426 \\
 & RCML & .531 & .500 & .431 & .433 & .437 & .432 & .445 \\
\addlinespace[3pt]
Handwritten & CE & .106 & .026 & .024 & .024 & .023 & .023 & \\
 & TMC & .277 & .081 & .036 & .036 & .034 & .032 & .030 \\
\addlinespace[3pt]
PIE & CE & .255 & .151 & .111 & .108 & .108 & .103 & \\
 & TMC & .243 & .137 & .110 & .105 & .105 & .093 & .114 \\
 & RCML & .237 & .139 & .108 & .105 & .105 & .093 & .114 \\
\bottomrule
\end{tabularx}
\end{table}
}

\newcommand{\IdenticalHeadContrastsTable}{%
\begin{table}[htbp]
\caption{\ours{} minus the other pools, on the same calibrated classifiers, with $95\%$ intervals. Negative values favor \ours{}.}
\label{tab:identical_head_contrasts}
\footnotesize
\setlength{\tabcolsep}{3pt}
\begin{tabularx}{\linewidth}{lXcccc}
\toprule
& & \multicolumn{2}{c}{Minus the mean probability} & \multicolumn{2}{c}{Minus the mean log-probability} \\
\cmidrule(lr){3-4}\cmidrule(l){5-6}
Dataset & Heads & Brier (adjusted) & Log loss & Brier (adjusted) & Log loss \\
\midrule
Scene-15 & CE & \lead{-.118}{-.138, -.097} & \lead{-.292}{-.331, -.249} & \lead{-.045}{-.058, -.032} & \lead{-.089}{-.119, -.055} \\
 & TMC & \lead{-.100}{-.120, -.079} & \lead{-.268}{-.308, -.224} & \lead{-.071}{-.087, -.054} & \lead{-.200}{-.233, -.164} \\
 & RCML & \lead{-.094}{-.113, -.074} & \lead{-.260}{-.297, -.220} & \lead{-.064}{-.079, -.048} & \lead{-.186}{-.216, -.154} \\
\addlinespace[3pt]
Handwritten & CE & \lead{-.083}{-.101, -.064} & \lead{-.220}{-.266, -.159} & \lead{-.003}{-.009, +.003} & \lead{+.004}{-.026, +.045} \\
 & TMC & \lead{-.242}{-.266, -.215} & \lead{-.574}{-.639, -.490} & \lead{-.047}{-.066, -.025} & \lead{-.145}{-.204, -.067} \\
\addlinespace[3pt]
PIE & CE & \lead{-.147}{-.214, -.079} & \lead{-.453}{-.590, -.304} & \lead{-.043}{-.095, +.011} & \lead{-.130}{-.233, -.014} \\
 & TMC & \lead{-.138}{-.188, -.077} & \lead{-.412}{-.521, -.279} & \lead{-.032}{-.082, +.024} & \lead{-.086}{-.202, +.053} \\
 & RCML & \lead{-.132}{-.186, -.069} & \lead{-.392}{-.500, -.263} & \lead{-.034}{-.088, +.026} & \lead{-.082}{-.200, +.056} \\
\midrule
& & Minus the product & Minus the sum & Minus the fitted pool & \\
\cmidrule(lr){3-3}\cmidrule(lr){4-4}\cmidrule(lr){5-5}
Scene-15 & CE, Brier & \lead{\sameHeadCeMinusProductBrier}{\sameHeadCeMinusProductBrierLo,\sameHeadCeMinusProductBrierHi} &
\lead{\sameHeadCeMinusSumBrier}{\sameHeadCeMinusSumBrierLo,\sameHeadCeMinusSumBrierHi} &
\lead{\sameHeadCeMinusFittedBrier}{\sameHeadCeMinusFittedBrierLo,\sameHeadCeMinusFittedBrierHi} & \\
\bottomrule
\end{tabularx}
\end{table}
}

\newcommand{\HfcRawTable}{%
\begin{table}[htbp]
\caption{HFC forecasts: Brier score and log loss (lower is better). Later predictions come late enough to fit a rule on
earlier HFC outcomes; the two sets cover different horizons and should not be compared with each other.}
\label{tab:hfc_raw}
\footnotesize
\setlength{\tabcolsep}{4pt}
\begin{tabularx}{\linewidth}{Xlcccc}
\toprule
& & \multicolumn{2}{c}{All predictions} & \multicolumn{2}{c}{Later predictions} \\
\cmidrule(lr){3-4}\cmidrule(l){5-6}
Pool & Outcomes used & Brier & Log loss & Brier & Log loss \\
\midrule
Mean probability & none & .153 & .473 & .141 & .440 \\
Mean log-odds & none & .153 & .483 & .139 & .442 \\
Fixed exponent 2.5 (planned) & none in this evaluation & .177 & .792 & .161 & .716 \\
\ourrow \ours{} & none & .164 & .598 & .150 & .556 \\
\midrule
\tr{GJP-fitted exponent, \hfcSourceGamma{} (planned)} & \tr{GJP only} & \tr{.169} & \tr{.646} & \tr{.153} & \tr{.585} \\
\tr{HFC-fitted exponent} & \tr{earlier HFC outcomes} & & & \tr{.141} & \tr{.447} \\
\tr{HFC intercept + slope} & \tr{earlier HFC outcomes} & & & \tr{.127} & \tr{.412} \\
\bottomrule
\end{tabularx}
\end{table}
}

\newcommand{\GjpWeeklyTable}{%
\begin{table}[htbp]
\caption{Good Judgment forecasts: Brier score and log loss (lower is better), and our pool minus the row in Brier score ($10^{-3}$,
$95\%$ interval). The last column is from an earlier analysis without the mean probability.}
\label{tab:gjp_weekly}
\footnotesize
\setlength{\tabcolsep}{4pt}
\begin{tabularx}{\linewidth}{Xccccc}
\toprule
& \multicolumn{3}{c}{Weekly forecasts} & & \hd{Last\\forecasts} \\
\cmidrule(lr){2-4}\cmidrule(l){6-6}
Pool & Brier & Log loss & Our pool minus row & & Brier \\
\midrule
\multicolumn{6}{l}{\emph{Without outcomes}} \\
Mean probability & .126 & .419 & $-31.3\ [-42.8, -18.9]$ & & \\
Mean log-odds & .105 & .354 & $-10.3\ [-19.2, -0.9]$ & & .058 \\
Fixed exponent 2.5 & .094 & .296 & $+0.5\ [-0.1, +1.1]$ & & .055 \\
\ourrow \ours{} & .094 & .297 & & & .056 \\
\midrule
\multicolumn{6}{l}{\emph{Fitted on outcomes of earlier events}} \\
\tr{Fitted exponent (planned comparison)} & \tr{.093} & \tr{.298} & \tr{$+0.9\ [-2.1, +4.1]$} & & \tr{.052} \\
\tr{Intercept + slope} & \tr{.096} & \tr{.306} & \tr{$-1.9\ [-5.4, +1.7]$} & & \tr{.042} \\
\bottomrule
\end{tabularx}
\end{table}
}

\newcommand{\HeadlineTable}{%
\begin{table}[t]
\caption{Answer-selection accuracy (\%). Rows are fusion rules and columns are panels, each a benchmark
with sampled answers and verifier scores. Without labels, \ours{} is on average more accurate than label-tuned Weaver and about as accurate as
logistic regression. Bold marks the best of these rules without labels. The protocols of the frozen tests were fixed
before scoring, but some baselines were added later (Table~\ref{tab:rules}). Tables~\ref{tab:orientation} and~\ref{tab:fresh_panel} cover the other two frozen tests. The last column averages the
ten panels of Table~\ref{tab:orientation}. The Weaver rows are our runs of its released code on our folds, with settings that we chose.
Table~\ref{tab:fuse} compares our fit with published FUSE results~\citep{lee2026fuse} on two other benchmarks.}
\label{tab:main}
\footnotesize
\renewcommand{\arraystretch}{1.14}
\setlength{\tabcolsep}{3pt}
\begin{tabularx}{\linewidth}{lW{.92}W{.92}W{1.3}W{.92}W{1}W{1}W{.94}}
\toprule
& \multicolumn{4}{c}{PPE panels} & \multicolumn{2}{c}{Frozen tests} & \multicolumn{1}{@{}c@{}}{10 panels} \\
\cmidrule(lr){2-5}\cmidrule(lr){6-7}\cmidrule(l){8-8}
Rule & GPQA & MATH & MMLU-Pro & Mean & \shortstack{MATH\strut\\Level-5\strut} & \shortstack{Super\strut\\GPQA\strut} & Mean \\
\midrule
\multicolumn{8}{l}{\emph{Without labels}} \\
Majority vote & 47.3 & 60.7 & 58.0 & 55.3 & 70.7 & 41.4 & 53.4 \\
Dawid--Skene & 46.1 & 62.1 & 67.6 & 58.6 & 72.7 & 44.2 & 55.5 \\
GLAD & 46.1 & 62.1 & 68.4 & 58.9 & 72.9 & 43.2 & 55.7 \\
Rank pool (attempt) & 45.5 & 55.7 & 70.3 & 57.2 & 59.6 & 44.6 & 52.6 \\
Rank pool (answer) & 41.6 & 38.9 & 61.1 & 47.2 & 32.5 & 45.1 & 43.6 \\
Rank pool + our count prior & 47.9 & \textbf{65.0} & 64.8 & 59.2 & 74.6 & \textbf{46.2} & 56.1 \\
Weaver without labels & 47.1 & 59.6 & 70.3 & 59.0 & 67.5 & 44.0 & 54.9 \\
\ourrow Measured Fusion & \textbf{49.2} & 62.7 & \textbf{76.2} & \textbf{62.7} & \textbf{75.4} & 46.0 & \textbf{57.4} \\
\midrule
\multicolumn{8}{l}{\emph{Trained on labels}} \\
\tr{Weaver} & \tr{45.5} & \tr{60.9} & \tr{68.4} & \tr{58.3} & \tr{71.2} & \tr{43.7} & \tr{54.5} \\
\tr{Logistic regression} & \tr{47.1} & \tr{67.0} & \tr{74.4} & \tr{62.8} & \tr{75.3} & \tr{46.5} & \tr{57.4} \\
\tr{Measured Fusion with labels} & \tr{49.0} & \tr{68.2} & \tr{76.0} & \tr{64.4} & \tr{75.6} & \tr{45.7} & \tr{57.8} \\
\bottomrule
\end{tabularx}
\end{table}
}

\newcommand{\PoolingTable}{%
\begin{table}[htbp]
\caption{Brier score (lower is better). Bold marks the best result without labels.
Mean and summed evidence use log-odds for human forecasts and $Q_{1/K}$ and $Q_1$, respectively, for
multi-view classifiers (Appendix~\ref{app:identical-heads}). All multi-view rows use the same cross-entropy
classifiers, with labels for training, calibration and the class prior. We fixed the Hybrid Forecasting Competition (HFC)
protocol before scoring and added the sum later. The fitted HFC exponent comes from the Good Judgment Project (GJP). Tables~\ref{tab:gjp_weekly},
\ref{tab:hfc_raw} and~\ref{tab:identical_head_brier} compare more pools.}
\label{tab:pooling}
\footnotesize
\renewcommand{\arraystretch}{1.14}
\setlength{\tabcolsep}{3pt}
\begin{tabularx}{\linewidth}{L{1.6in}*{5}{C}}
\toprule
& \multicolumn{2}{c}{Human forecasts} & \multicolumn{3}{c}{Multi-view classifiers} \\
\cmidrule(lr){2-3}\cmidrule(l){4-6}
Rule & GJP & HFC & Scene-15 & Handwritten & PIE \\
\midrule
\multicolumn{6}{l}{\emph{Without labels}} \\
Mean probability & .126 & \textbf{.153} & .458 & .106 & .255 \\
Mean evidence & .105 & \textbf{.153} & .386 & .026 & .151 \\
Summed evidence & .132 & .213 & .349 & .024 & \textbf{.108} \\
\ourrow Measured Fusion & \textbf{.094} & .164 & \textbf{.340} & \textbf{.023} & \textbf{.108} \\
\midrule
\multicolumn{6}{l}{\emph{Trained on labels}} \\
\tr{Fitted exponent} & \tr{.093} & \tr{.169} & \tr{.342} & \tr{.023} & \tr{.103} \\
\bottomrule
\end{tabularx}
\end{table}
}

\newcommand{\OrientationTable}{%
\begin{table}[htbp]
\caption{All ten panels. Top: accuracy (\%); ``no sign check'' skips Appendix~\ref{app:orientation}. Bottom: our fit minus each rule, in points; a win or loss has a $95\%$ interval without zero, and the last interval is adjusted for the sixteen comparisons.}
\label{tab:orientation}
\footnotesize
\setlength{\tabcolsep}{2.5pt}
\begin{tabularx}{\linewidth}{lW{.96}W{.92}W{.88}W{1.14}W{.96}>{\columncolor{tintrow}}W{.92}W{1.24}W{.98}}
\toprule
& \multicolumn{6}{c}{Without labels} & \multicolumn{2}{c}{Trained on labels} \\
\cmidrule(lr){2-7}\cmidrule(l){8-9}
Panel & \hd{Majority\\vote} & \hd{Dawid--\\Skene} & \hd{\strut\\GLAD} & \hd{Rank pool\\(attempt)} & \hd{No sign\\check} & \cellcolor{white}\hd{Our\\fit}
 & \tr{\hd{Logistic\\regression}} & \tr{\hd{Our\\fit}} \\
\midrule
PPE GPQA & 47.3 & 46.1 & 46.1 & 45.5 & 49.6 & 49.2 & \tr{47.1} & \tr{49.0} \\
PPE MATH & 60.7 & 62.1 & 62.1 & 55.7 & 61.3 & 62.7 & \tr{67.0} & \tr{68.2} \\
PPE MMLU-Pro & 58.0 & 67.6 & 68.4 & 70.3 & 76.2 & 76.2 & \tr{74.4} & \tr{76.0} \\
\addlinespace[3pt]
Qwen-Math & 82.2 & 81.8 & 81.4 & 78.8 & 81.4 & 81.4 & \tr{82.0} & \tr{81.4} \\
Phi-3.5 & 55.0 & 57.2 & 57.4 & 53.0 & 59.0 & 59.0 & \tr{57.4} & \tr{59.2} \\
Hermes-3 & 41.2 & 43.2 & 44.0 & 39.6 & 44.2 & 44.2 & \tr{43.6} & \tr{44.2} \\
\addlinespace[3pt]
MATH Level-5 & 70.7 & 72.7 & 72.9 & 59.6 & 75.4 & 75.4 & \tr{75.3} & \tr{75.6} \\
SuperGPQA & 41.4 & 44.2 & 43.2 & 44.6 & 46.0 & 46.0 & \tr{46.5} & \tr{45.7} \\
Hermes-3 GPQA & 31.1 & 31.7 & 32.7 & 31.7 & 30.2 & 30.2 & \tr{30.5} & \tr{29.9} \\
Hermes-3 MMLU-Pro & 46.6 & 48.8 & 48.4 & 46.8 & 49.2 & 49.2 & \tr{50.4} & \tr{48.6} \\
\midrule
Mean & 53.4 & 55.5 & 55.7 & 52.6 & 57.3 & 57.4 & \tr{57.4} & \tr{57.8} \\
\bottomrule
\end{tabularx}\\[9pt]
\setlength{\tabcolsep}{3pt}
\begin{tabularx}{\linewidth}{l*{5}{C}c}
\toprule
Our fit minus & Wins & Losses & Open & Median & Mean & Interval of the mean \\
\midrule
\multicolumn{7}{l}{\emph{Without labels}} \\
Majority vote & 4 & 0 & 6 & $+2.8$ & $+3.9$ & $[+2.3,+5.5]$ \\
Weighted vote & 1 & 0 & 9 & $+1.0$ & $+1.5$ & $[+0.1,+2.9]$ \\
Standardized pool (attempt) & 6 & 0 & 4 & $+3.8$ & $+4.4$ & $[+2.7,+6.1]$ \\
Standardized pool (answer) & 8 & 0 & 2 & $+11.8$ & $+13.9$ & $[+11.9,+15.9]$ \\
Standardized pool + count prior & 2 & 0 & 8 & $+0.8$ & $+1.4$ & $[0.0,+2.8]$ \\
Rank pool (attempt) & 6 & 0 & 4 & $+4.2$ & $+4.8$ & $[+3.1,+6.5]$ \\
Rank pool (answer) & 8 & 0 & 2 & $+11.4$ & $+13.8$ & $[+11.8,+15.8]$ \\
Rank pool + count prior (strongest pool) & 1 & 0 & 9 & $+0.8$ & $+1.2$ & $[-0.2,+2.6]$ \\
Dawid--Skene & 2 & 0 & 8 & $+1.4$ & $+1.8$ & $[+0.4,+3.2]$ \\
GLAD & 2 & 0 & 8 & $+1.2$ & $+1.7$ & $[+0.3,+3.1]$ \\
Scalar starting rule & 1 & 0 & 9 & $+0.3$ & $+1.0$ & $[-0.3,+2.3]$ \\
Weaver without labels & 3 & 0 & 7 & $+2.2$ & $+2.5$ & $[+0.9,+4.1]$ \\
\midrule
\multicolumn{7}{l}{\emph{With labels}} \\
\tr{Best pool per panel (oracle)} & \tr{1} & \tr{0} & \tr{9} & \tr{$+0.5$} & \tr{$+0.4$} & \tr{$[-1.0,+1.8]$} \\
\tr{Weaver} & \tr{4} & \tr{0} & \tr{6} & \tr{$+2.8$} & \tr{$+2.9$} & \tr{$[+1.3,+4.4]$} \\
\tr{Logistic regression} & \tr{0} & \tr{1} & \tr{9} & \tr{$-0.1$} & \tr{$-0.1$} & \tr{$[-1.4,+1.2]$} \\
\tr{Measured Fusion with labels} & \tr{0} & \tr{1} & \tr{9} & \tr{$+0.1$} & \tr{$-0.4$} & \tr{$[-1.3,+0.5]$} \\
\bottomrule
\end{tabularx}
\end{table}
}

\newcommand{\lead}[2]{{\scriptsize$#1\ [#2]$}}
\newcommand{\FreshPanelTable}{%
\begin{table}[htbp]
\caption{The four frozen verifier tests: accuracy (\%) and, in small type, our fit minus the row (points, $95\%$ interval).
On MATH Level-5 and Hermes-3, rules without an interval were added after scoring. A blank marks a rule that does not apply or that enters only Table~\ref{tab:orientation}. For SuperGPQA, Tables~\ref{tab:intervals} and~\ref{tab:frozen} have intervals. Std.: standardized.}
\label{tab:fresh_panel}
\label{tab:panel_c}
\label{tab:supergpqa_all}
\footnotesize
\setlength{\tabcolsep}{3.5pt}
\begin{tabularx}{\linewidth}{Xr@{\hspace{3pt}}lr@{\hspace{3pt}}lr@{\hspace{3pt}}lr}
\toprule
& \multicolumn{2}{c}{MATH Level-5} & \multicolumn{2}{c}{Hermes-3 GPQA} & \multicolumn{2}{c}{Hermes-3 MMLU-Pro} & \hd{Super\\GPQA} \\
\midrule
\multicolumn{8}{l}{\emph{Without labels}} \\
Majority vote & 70.7 & \lead{+4.7}{+1.2, +8.3} & 31.1 & \lead{-0.9}{-4.6, +2.5} & 46.6 & \lead{+2.6}{-0.8, +6.4} & 41.4 \\
Weighted vote & 74.4 & \lead{+1.0}{-2.0, +3.8} & 31.0 & \lead{-0.8}{-4.2, +2.6} & 48.2 & \lead{+1.0}{-2.4, +4.4} & 44.9 \\
Std.\ pool (attempt) & 59.4 & \lead{+16.0}{+11.8, +20.1} & 32.8 & \lead{-2.6}{-6.7, +1.4} & 48.0 & \lead{+1.2}{-2.2, +4.6} & 44.6 \\
Std.\ pool (answer) & 32.7 & \lead{+42.8}{+38.0, +47.3} &  &  &  &  & 45.8 \\
Std.\ pool + count prior & 74.9 & \lead{+0.5}{-2.4, +3.3} &  &  &  &  & 44.1 \\
Rank pool (attempt) & 59.6 & \lead{+15.8}{+11.9, +19.9} & 31.7 &  & 46.8 &  & 44.6 \\
Rank pool (answer) & 32.5 & \lead{+42.9}{+38.3, +47.5} &  &  &  &  & 45.1 \\
Rank pool + count prior & 74.6 & \lead{+0.8}{-2.0, +3.6} &  &  &  &  & 46.2 \\
Scalar starting rule & 74.9 & \lead{+0.5}{-2.0, +2.9} & 31.0 & \lead{-0.8}{-4.2, +2.5} & 50.0 & \lead{-0.8}{-3.8, +2.4} & 46.1 \\
Our fit, $\beta=0$ &  &  & 32.4 & \lead{-2.2}{-5.7, +1.4} & 45.2 & \lead{+4.0}{+0.4, +7.8} & 45.2 \\
Our fit, scores only &  &  & 30.3 & \lead{-0.2}{-3.9, +3.7} & 49.8 & \lead{-0.6}{-2.8, +1.4} &  \\
Our fit, verdicts only &  &  & 31.1 & \lead{-0.9}{-4.4, +2.3} & 48.0 & \lead{+1.2}{-2.2, +4.4} &  \\
Product of judge marginals &  &  &  &  &  &  & 46.1 \\
\ourrow Measured Fusion & 75.4 &  & 30.2 &  & 49.2 &  & 46.0 \\
\midrule
\multicolumn{8}{l}{\emph{Trained on labels}} \\
\tr{Our fit with labels} & \tr{75.6} & \tr{\lead{-0.2}{-1.4, +1.1}} & \tr{29.9} & \tr{\lead{+0.3}{-3.3, +3.8}} & \tr{48.6} & \tr{\lead{+0.6}{-1.6, +2.8}} & \tr{45.7} \\
\tr{Logistic regression} & \tr{75.3} &  & \tr{30.5} &  & \tr{50.4} &  & \tr{46.5} \\
\midrule
At least one right attempt & all & &  92.6 & & 88.2 & & \superOracleAcc \\
\bottomrule
\end{tabularx}
\end{table}
}
\newcommand{\FrozenGenerators}{%
\multicolumn{2}{l}{\quad gemma-2-9b-it, 91 pairs} & $+16.5$ & $[+7.7, +25.3]$ & & \\
\multicolumn{2}{l}{\quad Yi-1.5-9B-Chat, 183 pairs} & $+22.4$ & $[+14.2, +30.1]$ & & \\
\multicolumn{2}{l}{\quad Qwen2.5-7B-Instruct, 235 pairs} & $+11.1$ & $[+4.7, +17.9]$ & & \\
\multicolumn{2}{l}{\quad Hermes-3-Llama-3.1-8B, 85 pairs} & $+14.1$ & $[+3.5, +24.7]$ & & \\
}

\newcommand{\SamplingBudgetTable}{%
\begin{table}[htbp]
\caption{Sampling on the PPE panels: accuracy (\%) and, in small type, differences in points with $95\%$ intervals. AC is
Adaptive-Consistency, and std.\ is standardized.}
\label{tab:sampling_budgets}
\label{tab:sampling_pools}
\label{tab:ppe_runs}
\footnotesize
\setlength{\tabcolsep}{3pt}
\begin{tabularx}{\linewidth}{Xrlrlrl}
\toprule
& \multicolumn{2}{c}{GPQA} & \multicolumn{2}{c}{MATH} & \multicolumn{2}{c}{MMLU-Pro} \\
\midrule
\multicolumn{7}{l}{\emph{Our fit at a fixed budget, with its lead over AC}} \\
4 attempts & 46.9 & \lead{-0.3}{-2.8, +2.2} & 50.9 & \lead{-9.7}{-13.1, -6.6} & 66.9 & \lead{+8.9}{+6.1, +11.9} \\
8 attempts & 48.1 & \lead{+0.9}{-1.7, +3.5} & 56.9 & \lead{-3.7}{-7.1, -0.6} & 71.7 & \lead{+13.8}{+10.6, +17.2} \\
16 attempts & 49.2 & \lead{+2.0}{-0.9, +4.8} & 61.2 & \lead{+0.6}{-3.0, +4.0} & 74.5 & \lead{+16.5}{+13.1, +20.1} \\
32 attempts & 49.2 & \lead{+2.1}{-1.5, +5.5} & 62.7 & \lead{+2.0}{-2.5, +6.3} & 76.2 & \lead{+18.2}{+14.3, +22.2} \\
AC & 47.2 & & 60.7 & & 57.9 & \\
\quad mean number of attempts & 19.6 & & 23.1 & & 17.8 & \\
\addlinespace[3pt]
\multicolumn{7}{l}{\emph{Other rules at eight attempts, and the lead of our fit over them}} \\
Majority vote & 45.0 & \lead{+3.1}{+1.3, +4.8} & 50.7 & \lead{+6.3}{+4.1, +8.5} & 56.9 & \lead{+14.8}{+12.3, +17.5} \\
Std.\ pool (attempt) & 46.6 & \lead{+1.5}{-0.6, +3.6} & 52.4 & \lead{+4.6}{+2.7, +6.5} & 65.4 & \lead{+6.4}{+4.2, +8.7} \\
Std.\ pool (answer) & 44.6 & \lead{+3.4}{+0.8, +6.3} & 47.3 & \lead{+9.6}{+7.2, +12.0} & 62.1 & \lead{+9.6}{+7.1, +12.3} \\
Std.\ pool + count prior & 46.6 & \lead{+1.5}{+0.3, +2.7} & 55.7 & \lead{+1.3}{-0.6, +3.1} & 62.8 & \lead{+8.9}{+6.8, +11.1} \\
Rank pool (attempt) & 46.3 & \lead{+1.7}{-0.4, +3.8} & 52.4 & \lead{+4.6}{+2.6, +6.5} & 65.5 & \lead{+6.3}{+4.1, +8.6} \\
Rank pool (answer) & 44.6 & \lead{+3.5}{+0.8, +6.3} & 47.2 & \lead{+9.7}{+7.3, +12.2} & 62.2 & \lead{+9.6}{+7.0, +12.2} \\
Rank pool + count prior & 46.6 & \lead{+1.5}{+0.3, +2.7} & 55.7 & \lead{+1.2}{-0.6, +3.1} & 62.9 & \lead{+8.9}{+6.7, +11.1} \\
\addlinespace[3pt]
\multicolumn{7}{l}{\emph{Votes and stops}} \\
\PpeRunRows
\bottomrule
\end{tabularx}
\end{table}
}

\newcommand{\SupervisedComparisonTable}{%
\begin{table}[htbp]
\caption{Complete pipelines trained on labels: accuracy (\%) and Brier score (lower is better). Bold is best.}
\label{tab:trainedmain}
\footnotesize
\setlength{\tabcolsep}{4pt}
\begin{tabularx}{\linewidth}{Xcccccc}
\toprule
& \multicolumn{2}{c}{Handwritten} & \multicolumn{2}{c}{Scene-15} & \multicolumn{2}{c}{PIE} \\
\cmidrule(lr){2-3}\cmidrule(lr){4-5}\cmidrule(l){6-7}
Pipeline & Acc. & Brier & Acc. & Brier & Acc. & Brier \\
\midrule
TMC & 97.9 & .196 & 71.8 & .751 & 93.1 & .659 \\
RCML & 97.9 & .490 & 70.1 & .852 & \textbf{93.9} & .851 \\
Calibrated CE heads + undiscounted sum & \textbf{98.6} & .023 & 75.0 & .372 & \textbf{93.9} & \textbf{.092} \\
\ourrow Calibrated CE heads + \ours{} & \textbf{98.6} & \textbf{.022} & \textbf{75.2} & \textbf{.353} & \textbf{93.9} & \textbf{.092} \\
\bottomrule
\end{tabularx}
\end{table}
}

\newcommand{\MatchedSamplingTable}{%
\begin{table}[htbp]
\caption{Stopping early on the ten panels: accuracy (\%), average number of attempts per question (mean $n$), and differences in
points with $95\%$ intervals. AC is Adaptive-Consistency.}
\label{tab:sampling_matched}
\footnotesize
\setlength{\tabcolsep}{3pt}
\begin{tabularx}{\linewidth}{lCCCCCcc}
\toprule
& \multicolumn{3}{c}{\ours{}} & \multicolumn{2}{c}{AC} & \multicolumn{2}{c}{Difference} \\
\cmidrule(lr){2-4}\cmidrule(lr){5-6}\cmidrule(l){7-8}
Panel & All & Stop & Mean $n$ & Acc. & Mean $n$ & Stop $-$ all & Stop $-$ AC \\
\midrule
PPE GPQA & 49.2 & 49.2 & 28.0 & 47.2 & 19.6 & \lead{0.0}{-0.1,+0.1} & \lead{+2.0}{-1.5,+5.4} \\
PPE MATH & 62.7 & 62.6 & 24.5 & 60.7 & 23.1 & \lead{-0.1}{-0.7,+0.4} & \lead{+1.9}{-2.5,+6.1} \\
PPE MMLU-Pro & 76.2 & 75.8 & 18.5 & 57.9 & 17.8 & \lead{-0.4}{-0.8,+0.1} & \lead{+17.9}{+14.0,+21.7} \\
\addlinespace[4pt]
Qwen-Math & 81.4 & 81.4 & 11.6 & 82.2 & 8.6 & \lead{0.0}{-0.1,0.0} & \lead{-0.8}{-2.4,+0.8} \\
Phi-3.5 & 59.0 & 57.7 & 18.2 & 54.9 & 19.0 & \lead{-1.3}{-1.9,-0.7} & \lead{+2.7}{+0.2,+5.2} \\
Hermes-3 & 44.2 & 43.7 & 24.8 & 41.2 & 25.8 & \lead{-0.5}{-1.0,-0.2} & \lead{+2.5}{-0.6,+5.5} \\
\addlinespace[4pt]
MATH Level-5 & 75.4 & 75.2 & 27.2 & 70.6 & 22.2 & \lead{-0.3}{-0.5,-0.1} & \lead{+4.5}{+1.1,+8.0} \\
SuperGPQA & 46.0 & 46.1 & 10.6 & 41.5 & 10.0 & \lead{0.0}{-0.1,+0.2} & \lead{+4.6}{+2.4,+6.7} \\
Hermes-3 GPQA & 30.2 & 30.2 & 23.9 & 31.1 & 20.3 & \lead{0.0}{-0.4,+0.4} & \lead{-0.9}{-4.3,+2.4} \\
Hermes-3 MMLU-Pro & 49.2 & 49.6 & 17.3 & 46.6 & 18.1 & \lead{+0.4}{-0.1,+1.0} & \lead{+3.0}{-0.1,+6.5} \\
\midrule
Mean & 57.4 & 57.1 & 20.5 & 53.4 & 18.4 & \lead{-0.2}{-0.3,-0.1} & \lead{+3.7}{+2.7,+4.8} \\
\bottomrule
\end{tabularx}
\end{table}
}

\newcommand{\AppendixMap}{%
\begingroup
\footnotesize
\renewcommand{\arraystretch}{1.1}
\setlength{\tabcolsep}{4pt}
\noindent\begin{tabularx}{\linewidth}{l l X l r}
\toprule
& Section & Question & Look first at & Page \\
\midrule
\ref{app:notation} & Notation & What do the symbols mean? & Table~\ref{tab:notation} & \pageref{app:notation} \\
\ref{app:proof} & Proofs & Why do the claims of Section~\ref{sec:guarantees} hold? & tinted statements & \pageref{app:proof} \\
\ref{app:estimator} & Fitting the model & How is it fitted, and when does the fit fail? & Appendix~\ref{app:updates} & \pageref{app:estimator} \\
\ref{app:datasets} & Data & Where do the readings come from? & Table~\ref{tab:panels} & \pageref{app:datasets} \\
\ref{app:verifier} & The ten verifier panels & What stands behind Table~\ref{tab:main}? & Table~\ref{tab:orientation} & \pageref{app:verifier} \\
\ref{app:frozen} & Frozen tests & What was planned, and how did it end? & Table~\ref{tab:frozen} & \pageref{app:frozen} \\
\ref{app:stopping} & Adaptive sampling & What does it cost to stop early? & Table~\ref{tab:sampling_matched} & \pageref{app:stopping} \\
\ref{app:forecast-matched} & Forecast pooling & Does a measured exponent match a fitted one? & Figure~\ref{fig:strength} & \pageref{app:forecast-matched} \\
\ref{app:multiview} & Multi-view classifiers & What does the discount add on fixed classifiers? & Table~\ref{tab:identical_head_brier} & \pageref{app:multiview} \\
\ref{app:checks} & Checks of the assumptions & Where do the data depart from the model? & Table~\ref{tab:assumptions} & \pageref{app:checks} \\
\bottomrule
\end{tabularx}\par
\endgroup
}

\newcommand{\NotationTable}{%
\begin{table}[!ht]
\caption{Main symbols. A hat marks a fitted value. An $\alpha$ without a subscript is an error level
(Eq.~\eqref{eq:sequential_bound}). Later sections reuse some letters with a local meaning.}
\label{tab:notation}
\footnotesize
\renewcommand{\arraystretch}{1.06}
\setlength{\tabcolsep}{3pt}
\begin{tabularx}{\linewidth}{l Y @{\hspace{10pt}} l Y}
\toprule
Symbol & Meaning & Symbol & Meaning \\
\midrule
$q,\,c,\,i,\,k$ & question, answer cell, attempt, reader & $D,\ S_w$ & covariances of $\delta_c$ (diagonal), $\varepsilon_i$ (full) \\
$\mathcal C_q$ & valid answer cells of question $q$ & $B,\ \Sigma_c$ & $B=bb^{\top}+D$; $\Sigma_c=B+S_w/n_c$ \\
$H_q,\ y_c$ & correct cell or $\varnothing$; $y_c=\mathbf1\{H_q=c\}$ & $\alpha_y,\ \beta$ & verdict intercepts, factor loadings \\
$N,\ n_c,\ n_{\varnothing}$ & attempts: all, in cell $c$, unextractable & $\varrho$ & within-judge verdict correlations given $y_c,\eta_c,n_c$ \\
$K_S,\ K_B,\ K$ & score readers, verdict readers, both & $f_y$ & likelihood of a cell of class $y$ \\
$z_i,\ \bar z_c$ & scores of an attempt; mean in cell $c$ & $s_c(\psi)$ & log-likelihood ratio, class $1$ to class $0$ \\
$Y_c$ & yes counts $(Y_{kc})$ of the verdict readers & $p_c(\psi),\ p_{\varnothing}(\psi)$ & probability that $c$, or no cell, is right \\
$T_c$ & observed statistics $(\bar z_c,Y_c)$ of a cell & $\hat s_c,\ \hat p_c$ & fitted outputs $s_c(\hat\psi)$, $p_c(\hat\psi)$ \\
$\psi,\ \hat\psi$ & population parameters; fitted values & $\lambda_{ck}$ & log-likelihood ratio of reader $k$ alone \\
$m,\ d,\ b$ & midpoint, separation, factor loadings & $\rho_c,\ \hat\rho$ & within-class, marginal correlation \\
$\eta_c,\ \delta_c,\ \varepsilon_i$ & cell factor, reader error, attempt noise & $K_{\mathrm{eff}}$ & effective reader count $K/[1+(K-1)\rho]$ \\
\bottomrule
\end{tabularx}
\end{table}
}

\newcommand{\RareTable}{%
\begin{table}[htbp]
\caption{How much of the length of $d$ the fit finds in simulated data, by the chance that an attempt is right. ``Within'' says how far the
fitted length is from the true one. Exact weights replace $w_c=n_c$ by the Bayes weights for the known chance.}
\label{tab:rare}
\footnotesize
\begin{tabularx}{\linewidth}{lCCCC}
\toprule
Fit & $.12$ or below & $.2$ & $.3$ & $.5$ \\
\midrule
\ourrow Without labels & none & $23\%$ & within $4\%$ & within $13\%$ \\
Without labels, exact weights & within $2\%$ & within $2\%$ & within $2\%$ & within $2\%$ \\
\tr{With labels} & \tr{within $2\%$} & \tr{within $2\%$} & \tr{within $2\%$} & \tr{within $2\%$} \\
\bottomrule
\end{tabularx}
\end{table}
}

\newcommand{\ChangesTable}{%
\begin{table}[htbp]
\caption{Replacing one part of the fit at a time, on the PPE panels and our own. Differences are in points.}
\label{tab:changes}
\footnotesize
\setlength{\tabcolsep}{4pt}
\begin{tabularx}{\linewidth}{L{2.35in} Y}
\toprule
Changed part & Effect \\
\midrule
Quadrature nodes adapted to the mode and curvature, or the closed form for scores alone, instead of 32 fixed nodes (also on the two Hermes-3 tests) &
The same attempt on at least $94.4\%$ of the questions of each panel. Accuracy moves by at most $0.4$ points. \\
\addlinespace[2pt]
Constant noise $h_fS_w$ instead of $S_w/n_c$, with $h_f$ the unweighted mean of $1/n_c$ over the training cells of fold $f$ &
$+2.7$ $[0.8,4.7]$ on PPE MATH and $-1.2$ $[-2.5,0.0]$ on PPE MMLU-Pro; the other four intervals also contain zero. Specified after the main results
were known. \\
\addlinespace[2pt]
Counts left out of the final decision (one fit per panel, original verifier signs) & A loss of $3.8$ to $18.4$ points. \\
\addlinespace[2pt]
Twenty random starts, $r_c$ uniform on $[.05,.95]$ (one fit per panel, original verifier signs) & The start with the highest likelihood is within $.5$ points of the most
accurate one. \\
\bottomrule
\end{tabularx}
\end{table}
}

\newcommand{\PanelsTable}{%
\begin{table}[htbp]
\caption{The ten verifier panels. $N$ is the attempt budget per question for each model. A pair is one problem and one model.}
\label{tab:panels}
\label{tab:models}
\footnotesize
\setlength{\tabcolsep}{4pt}
\begin{tabularx}{\linewidth}{X l l c c l}
\toprule
Panel & Questions & Answers from & $N$ & Judges & Scores \\
\midrule
\multicolumn{6}{l}{\emph{Public panels of PPE}} \\
GPQA, MATH, MMLU-Pro & 512 pairs each & models of PPE & 32 & 0 & 13 + length \\
\addlinespace[3pt]
\multicolumn{6}{l}{\emph{Our own panels}} \\
Qwen-Math & MATH500 & Qwen2.5-Math-7B & 32 & 16 & 2 \\
Phi-3.5 & MATH500 & Phi-3.5-mini & 32 & 7 & 2 \\
Hermes-3 & MATH500 & Hermes-3-8B & 32 & 8 & 2 \\
\addlinespace[3pt]
\multicolumn{6}{l}{\emph{Frozen tests}} \\
MATH Level-5 & \freshCUnits{} pairs, \freshCProblems{} problems & four open models & 32 & 0 & 7 + length \\
SuperGPQA & \superQuestions & gpt-oss-20b & \superAttempts & 4 & 0 \\
Hermes-3 GPQA & \freshQuestionRows{} rows, \freshProblemGroups{} problems & Hermes-3-8B & \freshBudget & \freshJudges & \freshScores \\
Hermes-3 MMLU-Pro & \freshBQuestions & Hermes-3-8B & \freshBudget & \freshJudges & \freshScores \\
\bottomrule
\end{tabularx}\\[7pt]
\begin{tabularx}{\linewidth}{L{.95in} Y}
\toprule
Answers & Qwen2.5-Math-7B-Instruct~\citep{yang2024qwen25math}, Phi-3.5-mini~\citep{abdin2024phi3},
Hermes-3-Llama-3.1-8B~\citep{teknium2024hermes3,grattafiori2024llama3}, gemma-2-9b-it~\citep{gemmateam2024gemma2},
Yi-1.5-9B-Chat~\citep{young2024yi}, Qwen2.5-7B-Instruct~\citep{qwen2024qwen25}, gpt-oss-20b~\citep{openai2025gptoss} \\
\addlinespace[2pt]
Our own panels & Judges on Qwen-Math: Qwen2.5 with 0.5B, 1.5B, 3B and 7B, Qwen2.5-Coder-7B, Qwen2.5-Math-7B, DeepSeekMath-7B, Hermes-3-8B, InternLM2.5-7B,
Mistral-7B v0.2 and v0.3, OpenHermes-2.5-Mistral-7B, Phi-3.5-mini, Phi-3-mini, Yi-1.5-9B and Zephyr-7B; seven of these on Phi-3.5 and eight on Hermes-3.
Scores: the InternLM2 reward models with 1.8B and 7B~\citep{cai2024internlm2} \\
\addlinespace[2pt]
Hermes-3 tests & Judges: Qwen2.5-7B, Mistral-7B-v0.3~\citep{jiang2023mistral}, InternLM2.5-7B, Yi-1.5-9B and Phi-3.5-mini. Scores: the same two reward models \\
\addlinespace[2pt]
SuperGPQA judges & Qwen2.5-72B-Instruct, Sky-T1-32B-Preview~\citep{novasky2025skyt1}, DeepSeek-R1-Distill-Qwen-32B and
DeepSeek-R1-Distill-Llama-70B~\citep{guo2025deepseekr1} \\
\addlinespace[2pt]
MATH Level-5 scores & ArmoRM-Llama3-8B~\citep{wang2024armorm}, Athene-RM-8B~\citep{frick2024athenerm},
Eurus-RM-7b~\citep{yuan2025eurus}, Llama-3-OffsetBias-RM-8B~\citep{park2024offsetbias},
Skywork-Reward-Llama-3.1-8B~\citep{liu2024skywork}, two InternLM2 reward models \\
\addlinespace[2pt]
Camera views & Qwen2.5-VL-7B-Instruct~\citep{bai2025qwen25vl} \\
\bottomrule
\end{tabularx}
\end{table}
}

\newcommand{\SourcesTable}{%
\begin{table}[htbp]
\caption{Sources and preparation of the data. The frozen verifier tests are in Table~\ref{tab:plans}.}
\label{tab:sources}
\footnotesize
\renewcommand{\arraystretch}{1.03}
\setlength{\tabcolsep}{4pt}
\begin{tabularx}{\linewidth}{L{.62in} Y}
\toprule
Benchmarks & GPQA~\citep{rein2024gpqa}, MMLU-Pro~\citep{wang2024mmlupro}, MATH~\citep{hendrycks2021math}, SuperGPQA~\citep{supergpqa2025}, and
MATH500, 500 MATH test problems that \citet{lightman2024verify} held out uniformly at random. \\
\addlinespace[1.5pt]
PPE & The Best-of-$K$ panels of \citet{frick2025ppe}. We keep the attempts that every reader scored. Every pair has both right and wrong attempts. \\
\addlinespace[1.5pt]
Our own panels & Answers sampled at temperature $.8$. Phi-3.5 and Hermes-3 exclude the model family that wrote the answers. Qwen-Math has six judges of the
Qwen family, one of them the answering model itself, and loses 641 of its 16,000 attempts to refusals, where neither a yes nor a no token is among a
judge's 20 most likely first tokens. Between \repeatCellOwnLo{} and \repeatCellOwnHi\% of the nonempty cells hold at least two attempts. Every training
fold here and on PPE leaves at least 7{,}778 residual degrees of freedom for $S_w$. \\
\addlinespace[1.5pt]
Good Judgment & CC0 release, Harvard Dataverse \href{https://doi.org/10.7910/DVN/BPCDH5}{doi:10.7910/\allowbreak DVN/\allowbreak
BPCDH5}~\citep{gjp2016data,ungar2012}, in the copies of the GitHub mirror \texttt{niplav/iqisa}. The four yearly forecast files match the Dataverse
checksums; the event file \texttt{ifps.csv} differs only in line breaks and in non-ASCII characters of three free-text columns that no reported
analysis uses. We join the yearly files before removing duplicates, because 51 events span files, and key forecasts by event and user, because
identifiers recur across users in year four. The weekly data hold \gjpWeeklySourceEvents{} resolved binary events at
\gjpWeeklySourceOrigins{} Mondays. \\
\addlinespace[1.5pt]
HFC & The human control group in the public archive of its second randomized controlled trial (RCT-B)~\citep{hilliard2020hfc,benjamin2023hfc}. \\
\addlinespace[1.5pt]
Camera views & MVHumanNet, studio recordings with 48 cameras~\citep{xiong2024mvhumannet}. The targets ask whether the left hand is a fist, whether the left wrist is
at or above shoulder height, and whether the top is light-colored. Labels come from the released 3D keypoints or the masked luminance of the torso,
independently of the readers. A fingertip spread of at most $1.30$ is a fist and one of at least $1.50$ is not; targets in between are excluded. Cameras
are ordered by the share of the left wrist's mesh vertices that they see under a whole-body z-buffer. Folds keep all views and repetitions of a person together. \\
\addlinespace[1.5pt]
Multi-view & Handwritten is the UCI Multiple Features data~\citep{duin1998mfeat}, Scene-15 the scene database of \citet{lazebnik2006beyond} with
fifteen categories, and PIE is drawn from the CMU PIE face database~\citep{sim2003pie}. \\
\bottomrule
\end{tabularx}
\end{table}
}

\newcommand{\ProtocolTable}{%
\begin{table}[htbp]
\caption{Protocol of the PPE panels and our own. Table~\ref{tab:plans} lists the differences for the frozen tests.}
\label{tab:protocol}
\footnotesize
\renewcommand{\arraystretch}{1.03}
\setlength{\tabcolsep}{4pt}
\begin{tabularx}{\linewidth}{L{.9in} Y}
\toprule
Folds & Five. All rows with the same question stem stay together, also with reordered or changed choices. A seeded
permutation of the sorted stems assigns them in turn. \\
\addlinespace[1.5pt]
Learned per fold & Reader means, standard deviations (at least $10^{-9}$) and $S_w$, from the training questions only.
Missing standardized scores become zero. \\
\addlinespace[1.5pt]
Without labels & Scalar start, ten updates, predictions from the final parameters. \\
\addlinespace[1.5pt]
With labels & The same, but $r_c=1$ for a training cell if more than half of its attempts are graded correct, else $r_c=0$. \\
\addlinespace[1.5pt]
Never fitted & Output calibration and thresholds. \\
\addlinespace[1.5pt]
Returned attempt & The one with the highest mean standardized score in the chosen cell, for our fit the cell with the highest posterior. Ties follow the release
order. A question without a valid cell counts as wrong. \\
\addlinespace[1.5pt]
Accuracy & Every release row counts once, duplicates included. Datasets recur across the models that wrote the answers, so a mean over panels is
descriptive. \\
\addlinespace[1.5pt]
Intervals & Paired bootstrap of problem groups with all rows: 2,000 draws, seed zero, no refitting. \\
\bottomrule
\end{tabularx}
\end{table}
}

\newcommand{\RulesTable}{%
\begin{table}[htbp]
\caption{The rules that we compare with. Those in the second block are trained on labels.}
\label{tab:rules}
\footnotesize
\renewcommand{\arraystretch}{1.03}
\setlength{\tabcolsep}{4pt}
\begin{tabularx}{\linewidth}{L{1.05in} Y}
\toprule
Majority vote & The largest cell. \\
\addlinespace[1.5pt]
Weighted vote & The cell with the largest sum of pooled standardized scores, rescaled to $[0,1]$ within a question ($.5$ if all tie). \\
\addlinespace[1.5pt]
Standardized pool & Averages the available standardized scores. Picks the best attempt, the cell with the best average (\emph{answer}), or the
cell with the best average plus $\log n_c$ (\emph{count prior}). \\
\addlinespace[1.5pt]
Rank pool & The same three rules on ranks in the training fold (half the mass at ties, clipped to $[10^{-6},1-10^{-6}]$) passed through the
inverse normal cdf; verdicts clipped to $[.001,.999]$ and turned into logits. On the two Hermes-3 tests, every pool except the standardized one by attempt was added
after scoring. \\
\addlinespace[1.5pt]
Scalar starting rule & The highest posterior of step 2 of the fit (Appendix~\ref{app:updates}). \\
\addlinespace[1.5pt]
Dawid--Skene, GLAD & The answer with the largest sum of posteriors over its attempts. Both fit all unlabeled attempts of a panel, including those that they
are scored on. Scores are cut at their panel median, constant binary readers are dropped, and the pooled score orients the classes.
Dawid--Skene: 60 EM iterations; sensitivities and specificities start at $.7$, attempts at vote fractions clipped to $[.02,.98]$. GLAD: 20 EM iterations of 80 gradient
steps, step size $.05$, priors $\mathcal N(1,1)$ on ability and $\mathcal N(0,1)$ on log-easiness, clipped to $[-4,4]$. Added to all four frozen tests after scoring. \\
\addlinespace[1.5pt]
Weaver without labels & Label model of 1,000 epochs at learning rate $10^{-5}$, seed zero. Median thresholds, a class prior of one half and no
pruning. \\
\midrule
\tr{Weaver} & The same label model. The binarization threshold (fourteen values from $.05$ to $.95$, the class balance of the training questions, or the median
of each verifier) and the pruning rule are those with the highest selection accuracy on the training folds. It uses the common sign rule on the PPE panels
and our own. Both Weaver rows were added after all tests had been scored, with settings chosen on all ten panels. \\
\addlinespace[1.5pt]
\tr{Logistic regression} & The highest predicted correctness, from an answer's mean scores, yes rates and $\log n_c$ and the log total attempt count,
standardized within each split. Labels are majority grades of the training cells. L2 penalty with $C\in\{10^{-3},10^{-2},10^{-1},1,10,100\}$ by selection accuracy on five
inner folds, the smaller on ties. Added to MATH Level-5 and the two Hermes-3 tests after scoring. \\
\addlinespace[1.5pt]
\tr{Single reader} & The best attempt of one score reader, chosen per fold; judges with yes or no verdicts are excluded. \\
\bottomrule
\end{tabularx}
\end{table}
}

\newcommand{\IntervalsTable}{%
\begin{table}[htbp]
\caption{Our fit minus each rule, in points, with paired $95\%$ intervals.}
\label{tab:intervals}
\footnotesize
\setlength{\tabcolsep}{2.5pt}
\begin{tabularx}{\linewidth}{ll@{\hspace{11pt}}l@{\hspace{9pt}}Xl}
\toprule
\multicolumn{2}{l}{\emph{Mean of the PPE panels}} & \multicolumn{3}{@{}l}{\emph{Single panels}} \\
Weaver without labels & \diff{+3.7}{+1.3,+6.1} & PPE MATH & Rank pool + count prior & \diff{-2.3}{-6.5,+1.6} \\
\tr{Weaver} & \tr{\diff{+4.4}{+2.0,+6.8}} & & \tr{Logistic regression} & \tr{\diff{-4.3}{-8.0,-0.6}} \\
\tr{Logistic regression} & \tr{\diff{-0.1}{-1.9,+1.7}} & MATH Level-5 & \tr{Weaver} & \tr{\diff{+4.2}{+1.3,+7.3}} \\
\tr{Our fit with labels} & \tr{\diff{-1.7}{-2.9,-0.5}} & SuperGPQA & Rank pool + count prior & \diff{-0.2}{-1.8,+1.3} \\
\multicolumn{2}{l}{\emph{Mean without PPE MMLU-Pro}} & & \tr{Weaver} & \tr{\diff{+2.4}{+0.4,+4.3}} \\
Majority vote & \diff{+2.3}{+1.3,+3.4} & & \tr{Logistic regression} & \tr{\diff{-0.4}{-1.7,+0.8}} \\
\tr{Weaver} & \tr{\diff{+2.3}{+1.2,+3.4}} & & \tr{Our fit with labels} & \tr{\diff{+0.3}{-0.8,+1.5}} \\
\bottomrule
\end{tabularx}
\end{table}
}

\newcommand{\ci}[1]{{\scriptsize$[#1]$}}
\newcommand{\FuseTable}{%
\begin{table}[htbp]
\caption{Accuracy (\%) without labels on the two benchmarks whose ratings FUSE's authors released, with $95\%$ intervals for our runs. The naive ensemble averages ratings after normalizing each verifier's scores within each question.}
\label{tab:fuse}
\footnotesize
\begin{tabularx}{\linewidth}{Xlll}
\toprule
Rule & Source & HLE, 649 questions & IMO Shortlist, 123 questions \\
\midrule
Majority vote & our run & 55.2 \ci{51.3,59.0} & 56.9 \ci{48.0,65.9} \\
Mean normalized rating & \citet{lee2026fuse} & 51.4 & 63.8 \\
FUSE & \citet{lee2026fuse} & 54.3 & 63.8 \\
\ourrow Measured Fusion & our run & 54.2 \ci{50.2,58.1} & 61.0 \ci{52.0,69.1} \\
\bottomrule
\end{tabularx}
\end{table}
}

\newcommand{\FrozenTable}{%
\begin{table}[htbp]
\caption{Planned comparisons: our fit minus the control, in points of accuracy, or in Brier score for HFC, where negative is better. Intervals are $95\%$; SuperGPQA and HFC, with two controls each, use $97.5\%$ and also refit (1,000 draws). Std.: standardized.}
\label{tab:frozen}
\footnotesize
\setlength{\tabcolsep}{3pt}
\begin{tabularx}{\linewidth}{X l c c c l}
\toprule
& & & \multicolumn{2}{c}{Interval} & \\
\cmidrule(lr){4-5}
Test & Control & Difference & fits held fixed & with refitting & Criterion \\
\midrule
MATH Level-5 & rank pool (attempt) & $+15.8$ & $[+11.9,+19.9]$ & & met \\
\FrozenGenerators
Hermes-3 GPQA & std.\ pool (attempt) & $-2.6$ & $[-6.7,+1.4]$ & & not met \\
Hermes-3 MMLU-Pro & std.\ pool (attempt) & $+1.2$ & $[-2.2,+4.6]$ & & not met \\
SuperGPQA & our fit, $\beta=0$ & $+0.8$ & $[-1.3,+2.9]$ & $[-1.3,+3.0]$ & not met \\
 & scalar starting rule & $-0.1$ & $[-1.6,+1.5]$ & $[-2.0,+1.4]$ & \\
HFC & fixed exponent 2.5 & $-.013$ & $[-.020,-.006]$ & $[-.020,-.005]$ & not met \\
 & GJP-fitted exponent & $-.004$ & $[-.007,-.002]$ & $[-.013,+.004]$ & \\
\bottomrule
\end{tabularx}
\end{table}
}

\newcommand{\PlansTable}{%
\begin{table}[htbp]
\caption{What was fixed for the four verifier tests, and when. Table~\ref{tab:forecast_settings} does this for HFC.}
\label{tab:plans}
\footnotesize
\setlength{\tabcolsep}{4pt}
\begin{tabularx}{\linewidth}{L{.66in} Y L{1.75in}}
\toprule
Test & Questions, attempts and folds & Plan fixed \\
\midrule
Hermes-3 & GPQA and MMLU-Pro, from the files released with Weaver. \freshBudget{} attempts per question, five folds by problem.
The fit reads the judges' verdicts; the pool and the scalar start read their raw log-odds. & Before reader outputs were
available. For MMLU-Pro, we knew how hard GPQA was and its majority accuracy, but not its fusion results. \\
\addlinespace[3pt]
MATH Level-5 & \freshCProblemsAll{} Level~5 problems with scalar answers, none in MATH500 or PPE MATH. 32 attempts per problem and model, with PPE's prompt
and sampling. We score only the pairs with 3 to 28 correct attempts, chosen before any reader scored them. Five folds by problem. &
Before any attempt existed, with a predicted gain. We chose these eight readers because our fit leads the planned pool with them on PPE MATH. \\
\addlinespace[3pt]
SuperGPQA & Science and medicine, \superFields{} fields: the 900 eligible archive questions except nine duplicates, found from the inputs alone. None has an exact or high lexical match
with the 4,004 question stems of our earlier panels; overlap in meaning and pretraining were not screened. \superAttempts{} archived attempts per question (in all, \superEmptyAttempts{} unextractable ones, which we keep) from \texttt{gpt-oss-20b\_low} in \texttt{harimo/scorio-lite}~\citep{hariri2026test}, revision
\texttt{8a00506b}, seeds 0 to 15. Five folds by question within fields, and the bootstrap resamples the same way. &
Before full judge acquisition, fitting, and any look at correctness or fusion outcomes. We knew the archived answers, input-only timing readings and the
archive's aggregate performance. \\
\bottomrule
\end{tabularx}
\end{table}
}

\newcommand{\PpeRunRows}{%
\multicolumn{2}{l}{Our fit at eight minus the full vote} & \lead{+0.8}{-1.9,+3.5} & & \lead{-3.8}{-7.2,-0.7} & & \lead{+13.7}{+10.4,+17.2} \\
Wrong majorities, of 512 & 136 & & 36 & & 105 & \\
\quad AC returns their answer & $99.5\%$ & & $99.4\%$ & & $99.2\%$ & \\
\quad median attempts of AC & 12 & & 11 & & 11 & \\
Our stop ends at two attempts & $1.2\%$ & & $12.5\%$ & & $19.4\%$ & \\
Our stop uses all attempts & $83.8\%$ & & $72.4\%$ & & $48.0\%$ & \\
}

\newcommand{\ForecastSettingsTable}{%
\begin{table}[htbp]
\caption{Settings of the two forecasting studies. Both predict every Monday from the forecasts made by then.}
\label{tab:forecast_settings}
\footnotesize
\renewcommand{\arraystretch}{1.03}
\setlength{\tabcolsep}{4pt}
\begin{tabularx}{\linewidth}{L{.62in} L{2.65in} Y}
\toprule
& Good Judgment (GJP) & HFC \\
\midrule
Scored & \gjpWeeklyRows{} predictions on \gjpWeeklyEvents{} events at \gjpWeeklyOrigins{} Mondays, 5 March 2012 to 8 June 2015, in a replay
that begins on 5 September 2011 & \hfcRawPredictions{} predictions on \hfcRawEvents{} events, of which \hfcCalPredictions{} on
\hfcCalEvents{} are late enough for a fit on earlier HFC outcomes \\
\addlinespace[1.5pt]
Plan fixed & before this evaluation; earlier GJP analyses and all HFC results were known & before access to the outcomes: eligibility, rules and
predictions \\
\addlinespace[1.5pt]
Forecasts & each person's latest by the preceding Sunday 00:00 UTC, clipped to $[.005,.995]$, from at least \gjpWeeklyMinReaders{} people; an event
counts once it has opened and until the day before it is suspended or closed & each person's latest, submitted and processed at least a day earlier and before the first
recorded closure or known answer \\
\addlinespace[1.5pt]
Correlation & from opened events of the other four event folds, at least \gjpWeeklyMinMeasurement; closed ones stay in & from topic and country families of the
other folds, as available by then \\
\addlinespace[1.5pt]
Fitted rules & on all earlier snapshots of at least \gjpWeeklyMinLabels{} events with known outcomes (\gjpWeeklyLabelsLo{} to
\gjpWeeklyLabelsHi), known one day after the recorded closing day, a proxy for public resolution; both fits exist at every Monday & on outcomes published by then; the exponent fitted
on GJP was fixed before the HFC outcomes were opened \\
\addlinespace[1.5pt]
Weights & events equal, each split over its Mondays & events equal, each split over its weeks \\
\addlinespace[1.5pt]
Intervals & \gjpWeeklyBootstrap{} draws of whole events, fits held fixed; all but the planned one are descriptive and unadjusted. Shared topics
and recurring forecasters can add dependence that this misses & draws of whole topic and country families \\
\bottomrule
\end{tabularx}
\end{table}
}

\newcommand{\VisionSettingsTable}{%
\begin{table}[htbp]
\caption{Settings of the two multi-view comparisons. CE is cross-entropy.}
\label{tab:vision_settings}
\footnotesize
\renewcommand{\arraystretch}{1.03}
\setlength{\tabcolsep}{4pt}
\begin{tabularx}{\linewidth}{L{.72in} Y}
\toprule
\multicolumn{2}{l}{\emph{Pools on the same classifiers}} \\
Classifiers & Heads trained with CE, TMC or RCML, \sameHeadSeeds{} initializations on one fixed split. One temperature per view, from five inner fits on
the training data. The class prior is the frequency in the training data. \\
\addlinespace[1.5pt]
Intervals & 100,000 bootstrap draws of images, or of subjects with equal image weights for PIE, after averaging the losses over initializations; heads and preprocessing are held
fixed. The Brier intervals are adjusted (Bonferroni) over the six planned comparisons on Scene-15 and over the ten on the other two; the rest is
descriptive. \\
\addlinespace[1.5pt]
Data & Inputs are scaled on all rows for Scene-15 and PIE, and on the test matrix itself for Handwritten. Five Scene-15 test examples repeat training
features in all views and stay in. \\
\addlinespace[3pt]
\multicolumn{2}{l}{\emph{Complete pipelines}} \\
Runs & \nSceneSeeds{} paired seeds, with Student-$t$ intervals. Handwritten: TMC's \texttt{handwritten\_6views} split, linear heads, 500 epochs, batch
size 200. Scene-15 and PIE: RCML's random 80/20 splits, learning rate and full-data input scaling, one linear layer per view. \\
\addlinespace[1.5pt]
Calibration & 60 golden-section steps over $\log T\in[\log.05,\log20]$ on the training log loss. Ours trains five inner models besides its final heads,
an evidential baseline one set. \\
\bottomrule
\end{tabularx}
\end{table}
}

\newcommand{\AssumptionsTable}{%
\begin{table}[htbp]
\caption{Two assumptions, checked on six panels: how far the data depart from each, and how accuracy changes, in points, when it is relaxed.}
\label{tab:assumptions}
\footnotesize
\setlength{\tabcolsep}{4pt}
\begin{tabularx}{\linewidth}{Xccccc}
\toprule
& \multicolumn{2}{c}{Departure} & \multicolumn{3}{c}{Accuracy when relaxed} \\
\cmidrule(lr){2-3}\cmidrule(l){4-6}
Assumption & Median (range) & Above $\swBar$ & Mean & Median (range) & Better, worse \\
\midrule
Same noise & $0.48$ ($0.09$ to $1.64$) & five panels & $+0.62$ & $0.00$ ($-0.40$ to $+3.91$) & two, two \\
Independent answers & $0.39$ ($0.26$ to $0.55$) & all six & $-2.0$ & $-1.3$ ($-6.8$ to $+1.4$) & two, three \\
\bottomrule
\end{tabularx}
\end{table}
}

\newcommand{\RepeatsTable}{%
\begin{table}[htbp]
\caption{Planned checks that repeated readings outside the verifier panels do not pass.}
\label{tab:repeats}
\footnotesize
\setlength{\tabcolsep}{4pt}
\begin{tabularx}{\linewidth}{Xll}
\toprule
Statistic & Observed & Required \\
\midrule
Camera views, light-colored top: mean absolute correlation & $\mvRepOffdiagTop$ & $\mvRepOffdiagTopLo$ to $\mvRepOffdiagTopHi$ \\
Camera views, fist: off-diagonal share of the squared norm & $\mvRepFrobFist$ & $\mvRepFrobFistLo$ to $\mvRepFrobFistHi$ \\
Forecast revisions: squared standardized drift & $\gjpRevDriftShare$ & at most $\gjpRevDriftGate$ \\
Forecast revisions: variogram ratio, lag two to lag one & $\gjpRevVarRatio\ [\gjpRevVarRatioLo, \gjpRevVarRatioHi]$ & at most $\gjpRevVarGate$ \\
\bottomrule
\end{tabularx}
\end{table}
}

\DeclareMathOperator{\logit}{logit}

\title{They Train the Fusion. We Measure It.}

\author{Madhav Khanal\textsuperscript{1,2}, Fanurs Chi-En Teh\textsuperscript{1}, Kimberly Elenberg\textsuperscript{1}, Artur Dubrawski\textsuperscript{1}}
\makeatletter
\newcommand{\affiliations}[1]{\begingroup\renewcommand{\thefootnote}{}\def\Hy@footnote@currentHref{affiliations}\long\def\@makefntext##1{\noindent##1}\footnotetext{#1}\endgroup}
\makeatother

\date{}

\begin{document}
\maketitle
\affiliations{\textsuperscript{1}Auton Lab, Carnegie Mellon University, Pittsburgh, PA, USA. \textsuperscript{2}Rollins College, Winter Park, FL, USA. \\
\texttt{mkhanal@andrew.cmu.edu}, \texttt{fanurs@cmu.edu}, \texttt{kelenber@andrew.cmu.edu}, \texttt{awd@cs.cmu.edu}}
\vspace{-12.4pt}%
\suppressfloats[t]

\begin{abstract}
Combining verifier judgments, camera views, or human forecasts means deciding
which sources to trust and how much evidence their agreement provides. Fusion
rules are commonly learned from labeled examples, which may be unavailable on
a new task. We argue that fusion is a measurement problem and propose \textbf{Measured
Fusion}. Within-answer score variation measures attempt noise separately from
persistent error. In a one-factor latent-class model, we establish
when scores and dependent binary judges identify their joint likelihood without
the need for labeled correctness. For equally informative, exchangeable Gaussian
scores, the log-likelihood ratio reduces to Kish's discounted sum, or an extremized
mean; the true likelihood-ratio process inherits standard anytime-valid e-value guarantees for a
candidate fixed in advance. Together, these measurements let teams deploy verifier ensembles, cut
inference-time sampling, and pool forecasts on new tasks before any labels exist.
\end{abstract}

\section{Introduction}
\label{sec:intro}

Camera views of one subject~\citep{hou2020,yeh2025allangles}, forecasts of
one event~\citep{ungar2012}, and verifier scores on one
answer~\citep{saadfalcon2025weaver} pose the same statistical problem: how much
weight should their agreement carry? We call each source a \emph{reader}. A second
reader adds little if it repeats the first reader's mistakes. Existing
fusion pipelines commonly use labels to train view heads~\citep{han2021tmc,xu2024rcml},
tune verifier thresholds~\citep{saadfalcon2025weaver}, or fit an
extremization constant for a forecast pool~\citep{baron2014,satopaa2014}.
Yet, new tasks often supply many readings
before correctness labels become available. It is often desirable in practice to fuse multisource evidence even if these labels are not at hand.

We argue that fusion is a measurement problem. A Bayes decision needs the
readers' joint likelihood ratio and a prior. Unlabeled disagreement can
identify reader reliability under assumptions about their errors
\citep{dawid1979,parisi2014,jaffe2016}. Shared error is harder to identify:
agreement can reflect either a common truth or a common mistake.

Repeated observations of a fixed truth supply an additional measurement:
how much of each score is noise. We model attempts with the same answer as sharing one correctness state, even when
their scores differ. We group these attempts into an answer cell. Subtracting
its mean removes the shared correctness signal and persistent error.
Under the repeated-reading model, the residual covariance identifies
attempt noise without a correctness label. This requires answers that
can be extracted and grouped by a fixed normalization rule.

\begin{figure}[t]
\centering
\includegraphics[width=\textwidth]{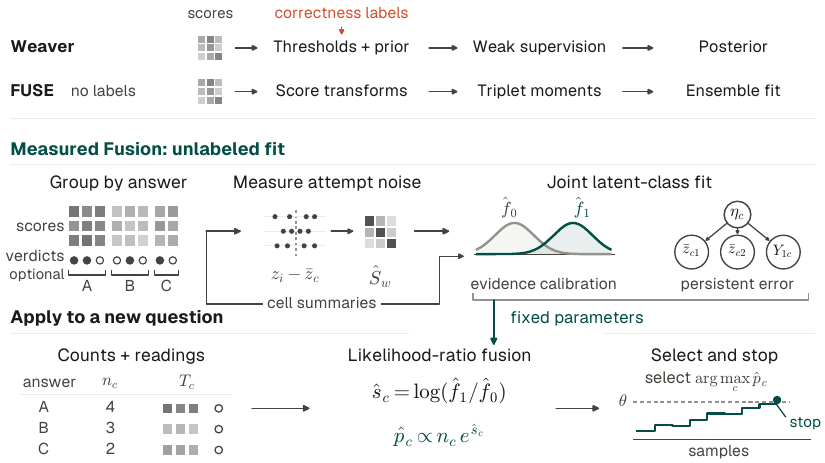}
\caption{Overview of \ours{}. Top: two earlier methods, of which only Weaver uses correctness
labels. Middle: attempts with the same answer are grouped, and the spread of their scores within a group
measures the noise of each verifier. A joint model then estimates the reliability of the verifiers and the
error they share. Bottom: the fitted model picks an answer for each new question and decides when to stop
sampling. All curves and numbers are illustrative.}
\label{fig:pipeline}
\end{figure}

With this measurement, a fusion rule can be fitted without correctness labels.
\ours{} fits reader reliability and persistent error in a
latent-class model (Figure~\ref{fig:pipeline}). We establish when scores identify this model and, as soft labels, the response of binary judges. The joint likelihood ratio then combines with a task prior.
For answer selection, a specified generation model provides count
weights. When labels are available, they replace the latent class
assignments in the same fit.

The same model tells us how strongly to extremize a pool of forecasts. Under a Gaussian model with common class covariance,
equally informative readers with exchangeable errors give Kish's discounted
sum of evidence, or an extremized mean; Section~\ref{sec:guarantees} states
the assumptions and separates this reduction from the marginal-correlation
proxy used in the applications.

In practice, this lets us combine verifiers before any answer is graded, stop sampling early with the same fit,
and measure the strength of a forecast pool before outcomes resolve.
Comparisons on identical multi-view classifiers with fixed calibration isolate the pooling rule.

\begin{samepage}
\noindent We contribute:

\begin{contributions}
\item \textbf{Repeated scores separate attempt noise from persistent
error.} In a one-factor latent-class model, we establish when scores and
dependent binary judges identify their joint likelihood without
correctness labels
(Theorem~\ref{thm:ident}).
\item \textbf{One likelihood ratio covers selection, pooling and stopping.} It gives a Bayes posterior
over answers with a count prior and reduces to Kish's discounted sum for equally informative,
exchangeable scores; the same formula, with the marginal correlation between readers, pools human
forecasts~\citep[cf.][]{satopaa2016diversity} and calibrated view heads without outcomes. The true likelihood ratio inherits the standard
anytime-valid bound (Section~\ref{sec:guarantees}).
\item \textbf{Without labels, \ours{} is competitive with label-tuned ensembles on ten verifier panels},
and the same frozen fit with early stopping gains 3.7 percentage points over Adaptive-Consistency on average,
using 20.5 attempts per question versus 18.4. We also
report labeled fits, and \nFrozenVerifierPanels{} of the panels are follow-up studies with prespecified protocols
(Section~\ref{sec:results}).
\end{contributions}
\end{samepage}
\section{Related work}
\label{sec:related}

\paragraph{Learned multi-view and verifier fusion.}
Joint feature models learn from readers' internal representations
\citep{hou2020,zhang2024mvweight,vora2023}.
Trusted Multi-View Classification (TMC)~\citep{han2021tmc} trains
evidential heads per view and combines their opinions. For conflicting views,
\citet{xu2024rcml} propose Evidential Conflictive Multi-View Learning (ECML).
We use the name RCML from their code. Further evidential and dynamic-fusion methods refine this combination
\citep{han2022etmc,liu2024ccml,huang2025tuned,liang2025asso}.
With frozen language-model verifiers, Weaver~\citep{saadfalcon2025weaver}
uses weak supervision to estimate verifier accuracies, with labeled data
for thresholds and its class prior.

\paragraph{Unlabeled reliability and shared error.}
The Dawid--Skene model and GLAD estimate annotator reliability from disagreement
\citep{dawid1979,whitehill2009}. The spectral meta-learner exploits a
low-rank structure in unlabeled covariance~\citep{parisi2014,jaffe2015}, and
dependent-predictor models allow for more structured errors
\citep{jaffe2016,kim2012bcc}.
In diagnostic testing without a gold standard, latent-class models estimate the error rates of tests~\citep{hui1980}
and random effects model their conditional dependence~\citep{qu1996,dendukuri2001}; with few tests, the data may not
distinguish models with different dependence structures, and a misspecified structure can bias the estimated error
rates~\citep{albert2004}. Our verdict block is a model of this kind; Theorem~\ref{thm:ident} identifies it with the scores as soft labels, once the score block is identified.
FUSE~\citep{lee2026fuse} transforms verifier scores to reduce measured
violations of triplet conditional independence, then uses estimated
correctness probabilities to fit an ensemble.
Our model uses repetitions to distinguish attempt noise from persistent
error, a distinction that an attempt-level mixture does not identify.
CARE~\citep{zhao2026care} models each item's LLM-judge scores or binary
verdicts through a latent quality factor and shared confounders, with
label-free identifiability guarantees.

\paragraph{Calibrated evidence and forecast pooling.}
Likelihood-ratio fusion is established in biometric
verification~\citep{nandakumar2008,poh2012}, as are log-odds pools and
corrections for dependent experts~\citep{genest1986,clemen1985} and for clustered samples~\citep{kish1965}.
Forecast averages can need recalibration~\citep{ranjan2010};
extremization strengthens the pooled log-odds
\citep{baron2014,satopaa2014}. We express this exponent as an effective
reader count and compare estimates from forecasts alone with fits to outcomes.
\citet{satopaa2016diversity} derive an extremizing aggregator that divides the
sum of $K$ probit forecasts by $1+(K-1)\rho$, with $\rho$ the pairwise
correlation of the forecasters' information, and rescales the result by a
factor that also depends on the amount of information each forecaster uses.
They estimate $\rho$ and that amount from Good Judgment forecasts without
outcomes~\citep[see also][]{satopaa2017partial} and do not compare the
aggregator with exponents fitted to outcomes.
Estimation error can erase the benefit of general covariance
weighting~\citep{bates1969,clemen1989,smith2009wallis}.

\paragraph{Answer selection and sequential evidence.}
Self-consistency selects the most frequent answer~\citep{wang2023};
verifier-weighted voting sums scores by answer
\citep{uesato2022solving,li2023diverse}. Confidence-weighted rules use the
model's own confidence signals~\citep{taubenfeld2025cisc,fu2025deepconf}.
Adaptive-Consistency stops from answer counts~\citep{aggarwal2023adaptive}.
Ada-SPRT jointly optimizes worker selection and stopping under Bayesian
risk~\citep{li2017adasprt}. Later rules stop by Bayesian criteria on answer
counts~\citep{huang2026optimal} or per-sample confidences~\citep{aghazadeh2025cges},
by a bound on future vote changes~\citep{chen2026mars}, or by anytime-valid
certification that the leading or a prespecified answer is the mode of the
model's answer distribution~\citep{corderoencinar2025certified,ota2026cite}. We reuse measured evidence from a fixed reader
panel with a count prior from a specified partition model~\citep{pitman1995}.
The fixed-candidate guarantee is an application of likelihood-ratio
martingales and Ville's inequality
\citep{ville1939,ramdas2023savi,vovk2021evalues}.

\section{\ours{}}
\label{sec:method}

Measured Fusion models a panel's joint evidence about a binary target:
an event outcome, a subject's attribute or an answer's correctness.
Readers often share errors, so their agreement alone can mislead. In our model, repeated
readings of one target differ only through attempt noise; this lets us measure that noise and, under the
conditions below, fit reader reliability and shared error without correctness labels.

\paragraph{Targets and readings.}
A cell $c$ contains $n_c$ repeated observations of a target with fixed,
unobserved state $y_c\in\{0,1\}$. In a verifier panel, a cell holds the attempts that give the same
answer, and $y_c$ says whether that answer is correct.
Each observation $i$ has a vector $z_i$ with one score per score reader, and one yes/no verdict per judge.
We summarize a cell by $T_c=(\bar z_c,Y_c)$, the average scores and each judge's number of yes verdicts.
Table~\ref{tab:notation} lists the notation.

\begin{statement}{Model}
The scores of attempt $i$ in cell $c$ are the sum of five parts:
\begin{equation}
\label{eq:model}
z_i=\scorepart[3.3em]{m}{midpoint}+\scorepart[5.9em]{d\,(y_c-\tfrac12)}{right or wrong}+\scorepart{b\,\eta_c}{shared error}
+\scorepart{\delta_c}{reader error}+\scorepart[4.7em]{\varepsilon_i\rlap{$\,.$}}{attempt noise}
\end{equation}
Given the classes and counts, the cell effects $\eta_c\sim\mathcal N(0,1)$ and $\delta_c\sim\mathcal N(0,D)$
are independent within and across cells. The noises $\varepsilon_i\sim\mathcal N(0,S_w)$ are independent
across attempts and independent of all cell effects.
$D$ is diagonal and positive; $S_w$ can be any covariance.
\end{statement}

Attempts with the same answer share every part except the last. Averaging them shrinks the
attempt noise and leaves the rest. Given $y_c$ and $n_c$, the average $\bar z_c$ is therefore Gaussian with covariance
$\Sigma_c=B+S_w/n_c$, where $B=bb^\top+D$ is the error that persists however many attempts we collect.

The judges share the same factor $\eta_c$. Given $y_c$, $\eta_c$ and $n_c$, the judges' counts are independent
of one another and of the scores. Judge $k$'s yes count is beta-binomial with mean rate $\Phi(\alpha_{y_ck}+\beta_k\eta_c)$ (Eq.~\eqref{eq:model_bin}). Here, $\Phi$ is the standard-normal cdf, $\alpha_{0k}$ and
$\alpha_{1k}$ set how often the judge accepts wrong and right answers, and $\beta_k$ sets how far the shared error sways it.
Integrating over $\eta_c$ gives one joint likelihood
$f_y(T_c\mid n_c;\psi)$ of all readers (Eq.~\eqref{eq:mixed_likelihood}); $\psi$ collects the model parameters.

\begin{statement}{Decision rule}
The evidence for a cell is its log-likelihood ratio, right against wrong:
\begin{equation}
\label{eq:s}
s_c(\psi)=\log\frac{f_1(T_c\mid n_c;\psi)}{f_0(T_c\mid n_c;\psi)}
\;\overset{\text{scores only}}{=}\;d^\top\Sigma_c^{-1}(\bar z_c-m).
\end{equation}
The posterior probability of answer $h$ weighs this evidence by how often the answer was given:
\begin{equation}
\label{eq:posterior}
p_h(\psi)=
\frac{w_h\, e^{s_h(\psi)}}
{w_{\varnothing}+\sum_{c\in\mathcal C_q}w_c\, e^{s_c(\psi)}},
\qquad w_c=n_c,
\qquad h\in\mathcal C_q\cup\{\varnothing\}.
\end{equation}
\end{statement}

Here, $\mathcal C_q$ holds the distinct answers to question $q$. The model allows at most one correct answer, with $\varnothing$ denoting none.
If the prior is proportional to $w_h$ and the cell summaries are independent given the correct answer and the counts, Eq.~\eqref{eq:posterior} is
the Bayes posterior (Proposition~\ref{prop:exact}). $\Sigma_c^{-1}$ discounts readers that repeat one another.
The weights $w_c=n_c$ follow an answer-generation model with a uniform success rate and a
unit-concentration Chinese restaurant partition for incorrect answers
(Proposition~\ref{prop:crp}). We set $s_{\varnothing}=0$ and $w_{\varnothing}=1+n_{\varnothing}$; adding the $n_{\varnothing}$ unextractable
attempts is a smoothing convention. With no verifier evidence,
Eq.~\eqref{eq:posterior} reduces to smoothed vote share.

\paragraph{Fitting with and without labels.}
We estimate $S_w$ from unlabeled within-cell
residuals and hold it fixed. Ten EM-style updates fit the remaining
parameters. We initialize with a discounted sum of the form in Eq.~\eqref{eq:kish}, using the mean correlation of
attempt noise. The updates use the posterior in Eq.~\eqref{eq:posterior} in place of correctness labels. With labels, training-cell grades replace
this posterior, and nothing else changes. The updates assume that
higher reader outputs favor correctness, and they have no ascent
guarantee. Appendix~\ref{app:estimator} gives the numerical details, and
Appendix~\ref{app:numerics} checks the quadrature.

Write $\hat p_h=p_h(\hat\psi)$ for the fitted posterior.
Selection returns the answer with the largest $\hat p_c$,
or no answer if $\mathcal C_q$ is empty. During sampling, $\hat\psi$ stays
fixed while counts and averages change. From the second attempt, sampling
stops when an answer reaches posterior $\theta\in(0,1)$, or at the
budget. Section~\ref{sec:sampling} evaluates this stopping rule.

\subsection{Trust, stopping and pooling without labels}
\label{sec:guarantees}

With labels, one could learn how far to trust each reader, when to
stop sampling and how much agreement is worth. In our model, the joint likelihood ratio
answers all three questions, and it can be identified from unlabeled readings
(Theorem~\ref{thm:ident}). We state the results at the model's population parameters $\psi$.
Appendix~\ref{app:proof} proves the theorem and the corollary.

Unlabeled scores show how far to trust each reader. Under Eq.~\eqref{eq:model}, attempts with the same
answer share a correctness state and persistent errors. Their scores differ only through attempt noise. Repeated answers therefore reveal the noise covariance
$S_w$ without labels. Among answers that were given equally often, the average scores then form two
Gaussian groups, one for right and one for wrong answers. The gap between them is $d$. Their spread,
once the noise is subtracted, is the persistent error $B$. Nothing in the scores of
an answer says which group is the right one, so we assume that right answers score higher on average
(Appendix~\ref{app:ident}).

\begin{theorem}[Identification without labels, informal; see
Propositions~\ref{prop:ident} and~\ref{prop:verdictfactor}]
\label{thm:ident}
Suppose some answers repeat, both right and wrong answers occur with positive probability
at a common cell size $n$, and right answers score higher on average ($\mathbf1^\top d>0$). Then unlabeled scores identify $S_w$,
$B$, $d$ and the score likelihood ratio. If at least three scores load on the shared
factor and $d$ is not proportional to $b$, adding the verdicts identifies the joint
ratio at that cell size.
\end{theorem}

The binary judges need no labels either, because the scores act as soft labels for them. Together
with the count prior, the joint ratio gives the Bayes-optimal answer through
Eq.~\eqref{eq:posterior}.

The same ratio can decide when to stop, without a threshold tuned on labels. If we check
the evidence after every attempt, a wrong answer gets many chances to look right by accident. Repeated tests normally need a correction for
this, but a likelihood ratio does not. Fix a candidate answer in
advance. Let $\Lambda_t$ be the likelihood ratio for all observations through attempt $t$,
comparing the hypotheses that the candidate is right and that it is wrong. Set $\Lambda_0=1$. Under the law $P_0$ of a wrong candidate, further attempts leave $\Lambda_t$
unchanged on average, so it is unlikely ever to become large:
\begin{equation}
\label{eq:sequential_bound}
P_0\!\left(\sup_t\Lambda_t\ge1/\alpha\right)\le\alpha,
\qquad \alpha\in(0,1).
\end{equation}
This is the standard anytime-valid bound for e-values~\citep{ville1939,ramdas2023savi}, and it holds however often we check.
It assumes the true parameters and a candidate that is fixed in advance. Our
sampler stops on a fitted posterior of the leading answer, so the bound does not cover it, and we test it in
Section~\ref{sec:sampling}.

The ratio also gives the value of agreement between readers. We would add up the
evidence of independent readers and average that of identical copies. For equally informative readers with a common nonnegative error
correlation, the combined evidence lies between the mean and the sum.

\begin{corollary}[Kish's discount; exact conditions in Appendix~\ref{app:scalar}]
\label{cor:kish}
Consider $K=K_S>1$ score readers at a fixed cell size, with no binary judges.
Let $\lambda_{ck}=d_k(\bar z_{ck}-m_k)/(\Sigma_c)_{kk}$ be the evidence of reader $k$ alone.
If the readers are equally informative and all pairs of errors have correlation $\rho_c$, then
\begin{equation}
\label{eq:kish}
s_c(\psi)=\frac{\sum_{k=1}^{K}\lambda_{ck}}{1+(K-1)\rho_c}
=K_{\mathrm{eff}}\,\bar\lambda_c,
\qquad K_{\mathrm{eff}}=\frac{K}{1+(K-1)\rho_c},
\end{equation}
where $\bar\lambda_c$ is the average of the $\lambda_{ck}$.
\end{corollary}

Together, the $K$ readers are worth $K_{\mathrm{eff}}$ independent ones, and the same number is the exponent that extremizes an average of
calibrated forecasts (Appendix~\ref{app:calibrated-information}). For human forecasts and multi-view classifiers we replace
$\rho_c$ by the marginal correlation between the readers. This needs neither outcomes nor
repeats, but it is only an empirical proxy, because the marginal correlation also contains real
differences between targets (Section~\ref{sec:bench}).

\FloatBarrier
\section{Results}
\label{sec:results}

Fusion rules are usually tuned on graded outcomes, which delays deployment on a new task. Across verifier ensembles,
adaptive sampling and forecast pooling, our experiments ask how much of this tuning can be replaced by measurement alone.
Averaged over ten verifier panels, our label-free fit recovers most of what supervised fusion gains over a majority vote
(Table~\ref{tab:main}). It is ahead of a label-tuned ensemble and about as accurate as logistic regression trained on
labels.

Each panel pairs one benchmark with sampled answers and verifier scores. Three panels come from Preference Proxy
Evaluations (PPE)~\citep{frick2025ppe}, three from our own runs, and four are frozen tests, whose protocols we fixed before
scoring: MATH Level-5, SuperGPQA~\citep{supergpqa2025} and two Hermes-3 panels. A fifth frozen test, the Hybrid Forecasting Competition (HFC),
covers human forecasts. We developed the method on the original Weaver panels, PPE and our own panels.
We excluded the original Weaver panels from the ten-panel comparison because some recomputed verifier scores
differed from the release (Appendix~\ref{app:datasets}). We did not use the frozen tests for development.

\HeadlineTable

\subsection{Verifier ensembles without correctness labels}
\label{sec:selection}

On a new task, verifiers are often available before any answer has been graded. They differ
in accuracy and repeat each other's mistakes, so a good ensemble needs a weight for each
verifier and an estimate of the errors they share. Ensembles such as Weaver tune their settings on graded questions.

We use repeated attempts instead (Section~\ref{sec:guarantees}). The model assigns one correctness state to each normalized
answer, so we treat score differences within an answer as verifier noise. Appendix~\ref{app:matched} describes exceptions in the recorded grades. Once this noise is known, the average scores of many answers show
how reliable the verifiers are and how much of their error is shared. The scores alone cannot tell whether
high means correct or incorrect, so we assume that every verifier tends to score correct answers higher.
On the PPE panels and our own, a check without labels first reverses any verifier that runs against the rest. It reverses
only the response length (Appendix~\ref{app:orientation}).

Without labels, \ours{} is on average more accurate than label-tuned Weaver. Training the same model on labels adds less than half a point on average
(Table~\ref{tab:main} and Appendix~\ref{app:protocol}), so the verifiers can be used before any grading starts. Of the ten panels, only PPE
MATH gains clearly from labels.

FUSE~\citep{lee2026fuse} also needs no labels. On the two benchmarks with released verifier ratings, our fit trails
the published FUSE accuracy by $0.1$ percentage points on Humanity's Last Exam and $2.8$ on the IMO Shortlist (Table~\ref{tab:fuse}).

Scores alone can mislead on contested problems. When a model solves a problem only some of the time, the attempt with the best average
score can carry an answer that hardly any other attempt supports, and its high score may be luck. On the frozen MATH Level-5 test, which
keeps only such problems, returning this attempt is less accurate than a plain majority vote. Our fit also counts how often each answer
was given and is clearly more accurate than both (Table~\ref{tab:panel_c}).

A simpler alternative is to average the verifiers with equal weights, which can be done in several ways. Such pools can look strong
after the fact, yet none of them is the best on every panel, and picking the right one takes labels. Our fit needs no such choice.
Against an oracle that picks the best pool for each panel, the mean accuracy difference is $+0.4$ percentage points
(adjusted $95\%$ interval $[-1.0,+1.8]$, Table~\ref{tab:orientation}). The strongest pool also counts
how often each answer was given. It is ahead of our fit on some panels, though never clearly,
and far behind on PPE MMLU-Pro
(Appendix~\ref{app:protocol}).

How well our fit works depends on the verifiers. With weak ones, it can fall behind the vote and a plain average of the same
verifiers, as on Hermes-3 GPQA (Table~\ref{tab:fresh_panel}). Of the four frozen verifier tests, it is clearly ahead of its
planned control only on MATH Level-5 (Table~\ref{tab:frozen}).

\subsection{Adaptive sampling}
\label{sec:sampling}

A fixed budget wastes compute on easy questions. Stopping once the votes agree avoids this, but a model can repeat one wrong
answer until the votes look certain. In that case, Adaptive-Consistency~\citep{aggarwal2023adaptive}, which stops on votes alone,
almost always returns it (Appendix~\ref{app:stopping}). Our posterior also uses the
verifier scores, so it can overrule the votes in some of these cases. We keep the fit of Section~\ref{sec:selection} and stop when an answer reaches
a posterior of .9.

\begin{figure}[htbp]
\centering
\includegraphics[width=\textwidth]{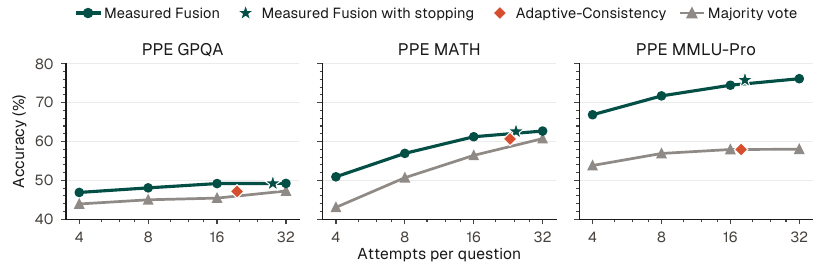}
\caption{Accuracy (y-axis) against the number of attempts per question (x-axis) on the
three PPE panels. At every budget, \ours{} is more accurate than a majority vote over the same attempts.
The star and the diamond mark the two rules that stop early, at their average number of attempts. All values are
averages over thirty random orders of the attempts.}
\label{fig:sampling}
\end{figure}

Some questions then end after two attempts, while most use the whole budget. On average, stopping saves about a third of the attempts
and costs almost no accuracy. Adaptive-Consistency stops slightly earlier and keeps the accuracy of the full vote, so our clear lead
over it comes from the verifier scores (Table~\ref{tab:sampling_matched}).

On most panels, the scores also help at a fixed budget (Figure~\ref{fig:sampling} and Table~\ref{tab:orientation}). The votes all come from the same model and share
its mistakes, while a verifier gives a second opinion. Once scored, half of the attempts are on average enough to match a vote over all
of them (post hoc, Appendix~\ref{app:stopping}). This pays off as long as running all verifiers on an attempt costs less than generating
it.

The posterior is often overconfident. On the hardest panel, an answer that reaches .9 is right less than 40\% of the time, and on one of
our own panels, stopping early costs more than a point of accuracy (Appendix~\ref{app:stopping}). The rule is best suited to tasks with
cheap and informative verifiers.

\subsection{Calibrated pooling and human forecasts}
\label{sec:bench}

The average of many forecasts tends to be too cautious, partly because each forecaster
has only some of the evidence~\citep{baron2014}. If ten people start from even odds, see different evidence and each
arrive at 70\%, the group has reason to be more confident than that. A common
correction is to extremize the average, moving it away from one half with an exponent
fitted to the outcomes of past questions~\citep{baron2014,satopaa2014}, which a new forecasting
project does not have.

Corollary~\ref{cor:kish} lets us set this exponent without any outcomes. For equally informative forecasters
whose errors are equally correlated, it is the number of independent forecasters that the crowd is worth. We use the correlation of forecasts
across events, taking each person's latest forecast per event at each weekly cutoff. Real differences between questions
also raise this correlation, so the exponent should not be read as a head count (Appendix~\ref{app:gjp-weekly}).

\PoolingTable

Even a large crowd can have little effective independence. In the Good Judgment Project (GJP), the forecasts are so correlated that
a typical crowd of almost 500 people gets an exponent below three (Figure~\ref{fig:strength} in
Appendix~\ref{app:forecast-matched}). Averaging the log-odds is too cautious for such a crowd. Adding them up treats every
forecaster as independent and is far too confident (Table~\ref{tab:pooling}). Our exponent lies in between and scores almost as
well as one that is refitted as outcomes come in over nearly four years. A fixed exponent of $\forecastFixedExponent$ does as well here
(Table~\ref{tab:gjp_weekly}), but it lies in the range that \citet{baron2014} fitted to first-year outcomes of the same project.

We use the same rule for classifiers that see different views of one image. The three feature views of a Scene-15 image share part
of their evidence, and adding it all up would count the shared part more than once. Our pool discounts this overlap. With
cross-entropy classifiers (Table~\ref{tab:pooling}), it ties or beats the other label-free pools in Brier score on all three
multi-view datasets and comes close to a pool fitted on labels.

The rule assumes calibrated inputs and can lose to other pools without them. We did not calibrate the
GJP or HFC forecasts. Our pool still does well on GJP. On HFC, the frozen forecasting test, sharpening the average hurts, so both
averages are better than our pool. The planned criterion, which compares it with two other exponents, is not met either
(Appendix~\ref{app:hfc}). On raw classifier outputs, a plain
product of the view probabilities is usually better than our pool (Appendix~\ref{app:identical-heads}), so it is safer to calibrate
the readers first when labels for this exist. Even then, the product stays ahead for some other classifiers
(Table~\ref{tab:identical_head_brier}).

\section{Scope and limitations}
\label{sec:fails}

\ours{} needs informative readers whose errors follow the stated model. It also assumes which
group of answers is the right one (Section~\ref{sec:guarantees}). Its count prior $w_c=n_c$ is most natural when about half of the attempts are right, and it can leave little margin over the
vote when right answers are rare (Appendix~\ref{app:outvoted}). Selecting without labels between our fit and a simpler
average also remains open (Appendix~\ref{app:fresh-panel}).

The model is a simplification. It assumes the same noise covariance for right and wrong attempts
and conditional independence of the cell summaries given the correct answer and the counts. Diagnostics show departures from both (Appendix~\ref{app:variants}), although a noise covariance fitted per class on labels noticeably improves selection only on PPE MATH. A noise scale that ignores how often an answer was given is more
accurate than our $S_w/n_c$ on one of six panels and not clearly different on the others (Appendix~\ref{app:repeat-noise}). The
fit runs ten updates, without a convergence guarantee.

Label-free refers to the fusion step only; training and calibrating the readers may still need labels
(Section~\ref{sec:bench}). The stopping guarantee of Section~\ref{sec:guarantees} does not cover our fitted
posterior. 

\section{Conclusion}
\label{sec:conclusion}

\ours{} combines readers without correctness labels by treating fusion as a measurement problem.
Under the model, attempts with the same answer share a correctness state, so differences between their
scores measure verifier noise. For equally informative, equally correlated readers, the rule becomes an extremized mean with one
parameter, the effective number of readers.

On a new task with informative readers, teams can fuse evidence before any answer has been graded. Averaged over ten
verifier panels, most of what a trained ensemble gains over a majority vote needs no labels, and
\ours{} without labels is more accurate than label-tuned Weaver. Over the same panels, half of the attempts are on average enough to match a vote
over all of them once they are scored, which saves compute when verifiers are cheap to run. The measured exponent scores almost as well on the weekly Good Judgment forecasts as one fitted on years of
outcomes. Until labels exist, measurement is enough to start; once they do, they can still improve our model and are worth adding.

\subsubsection*{Ethics statement}
Experiments use publicly released research datasets and model-generated readings
under their access terms. The Good Judgment release is de-identified.
MVHumanNet~\citep{xiong2024mvhumannet} is restricted to
non-commercial research. Dataset sources and construction are documented
in Appendix~\ref{app:datasets}. The human forecasts (Good Judgment and HFC) and the MVHumanNet recordings come
from these releases; we collected no new human-subject data.

\subsubsection*{AI use statement}
LLM assistants helped search related work, propose analyses, implement code
and run documented experiments. Under the authors' direction and review,
they also helped develop and check parts of the proofs, draft selected
passages and smooth prose. LLMs also generated answer attempts and
verifier readings; model-based recovery simulations were generated by code.
The authors developed the formulation, estimator, theory, experimental
design, and claims, reviewed the AI-assisted work, and take responsibility
for the paper's content.

\subsubsection*{Reproducibility statement}
The simulation and the checks of the fit are in Appendix~\ref{app:numerics}. Tables~\ref{tab:protocol}, \ref{tab:plans}
and~\ref{tab:forecast_settings} give the development and frozen protocols.
The appendix gives proofs, estimator settings, evaluation and baseline
details, and dataset construction. Superseded exploratory runs and some secondary diagnostics are not reported, and no held-out comparison relies on them.

\subsubsection*{Acknowledgements}
The Defense Advanced Research Projects Agency supported this work in part under award HR00112420329.
This material is based upon work supported by the National Science Foundation under Award No.~2406231.
The National Artificial Intelligence Research Resource (NAIRR) Pilot provided computing time through
allocation NAIRR240073 on Bridges-2~\citep{brown2021bridges} at the Pittsburgh Supercomputing Center (PSC).
NSF award OAC-1928147 supports Bridges-2.
The views, opinions, findings, conclusions, and recommendations expressed are those of
the authors and should not be interpreted as representing the official views
or policies of the Department of Defense, the National Science Foundation or
the U.S. Government, and no official endorsement should be inferred.

\bibliographystyle{plainnat}
\bibliography{refs}

\begin{thebibliography}{95}
\providecommand{\natexlab}[1]{#1}
\providecommand{\url}[1]{\texttt{#1}}
\expandafter\ifx\csname urlstyle\endcsname\relax
  \providecommand{\doi}[1]{doi: #1}\else
  \providecommand{\doi}{doi: \begingroup \urlstyle{rm}\Url}\fi

\bibitem[{01.AI} et~al.(2024){01.AI}, Young, Chen, Li, Huang, et~al.]{young2024yi}
{01.AI}, Alex Young, Bei Chen, Chao Li, Chengen Huang, et~al.
\newblock {Yi}: Open foundation models by {01.AI}.
\newblock \emph{arXiv preprint arXiv:2403.04652}, 2024.
\newblock \doi{10.48550/arXiv.2403.04652}.

\bibitem[Abdin et~al.(2024)Abdin, Aneja, Awadalla, Awadallah, Awan, et~al.]{abdin2024phi3}
Marah Abdin, Jyoti Aneja, Hany Awadalla, Ahmed Awadallah, Ammar~Ahmad Awan, et~al.
\newblock {Phi-3} technical report: A highly capable language model locally on your phone.
\newblock \emph{arXiv preprint arXiv:2404.14219}, 2024.
\newblock \doi{10.48550/arXiv.2404.14219}.

\bibitem[Aggarwal et~al.(2023)Aggarwal, Madaan, Yang, and {Mausam}]{aggarwal2023adaptive}
Pranjal Aggarwal, Aman Madaan, Yiming Yang, and {Mausam}.
\newblock Let's sample step by step: {Adaptive-Consistency} for efficient reasoning and coding with {LLM}s.
\newblock In \emph{Proceedings of the 2023 Conference on Empirical Methods in Natural Language Processing}, pages 12375--12396, 2023.
\newblock \doi{10.18653/v1/2023.emnlp-main.761}.

\bibitem[Aghazadeh et~al.(2025)Aghazadeh, Ghasemi, Beyhaghi, and Pishro-Nik]{aghazadeh2025cges}
Ehsan Aghazadeh, Ahmad Ghasemi, Hedyeh Beyhaghi, and Hossein Pishro-Nik.
\newblock {CGES}: Confidence-guided early stopping for efficient and accurate self-consistency.
\newblock \emph{arXiv preprint arXiv:2511.02603}, 2025.
\newblock \doi{10.48550/arXiv.2511.02603}.

\bibitem[Albert and Dodd(2004)]{albert2004}
Paul~S. Albert and Lori~E. Dodd.
\newblock A cautionary note on the robustness of latent class models for estimating diagnostic error without a gold standard.
\newblock \emph{Biometrics}, 60\penalty0 (2):\penalty0 427--435, 2004.
\newblock \doi{10.1111/j.0006-341X.2004.00187.x}.

\bibitem[Allman et~al.(2009)Allman, Matias, and Rhodes]{allman2009}
Elizabeth~S. Allman, Catherine Matias, and John~A. Rhodes.
\newblock Identifiability of parameters in latent structure models with many observed variables.
\newblock \emph{The Annals of Statistics}, 37\penalty0 (6A):\penalty0 3099--3132, 2009.
\newblock \doi{10.1214/09-AOS689}.

\bibitem[Anderson and Rubin(1956)]{anderson1956}
T.~W. Anderson and Herman Rubin.
\newblock Statistical inference in factor analysis.
\newblock In \emph{Proceedings of the Third Berkeley Symposium on Mathematical Statistics and Probability}, volume~5, pages 111--150. University of California Press, 1956.
\newblock URL \url{https://digitalassets.lib.berkeley.edu/math/ucb/text/math_s3_v5_article-08.pdf}.

\bibitem[Bai et~al.(2025)Bai, Chen, Liu, Wang, Ge, et~al.]{bai2025qwen25vl}
Shuai Bai, Keqin Chen, Xuejing Liu, Jialin Wang, Wenbin Ge, et~al.
\newblock {Qwen2.5-VL} technical report.
\newblock \emph{arXiv preprint arXiv:2502.13923}, 2025.
\newblock \doi{10.48550/arXiv.2502.13923}.

\bibitem[Baron et~al.(2014)Baron, Mellers, Tetlock, Stone, and Ungar]{baron2014}
Jonathan Baron, Barbara~A. Mellers, Philip~E. Tetlock, Eric Stone, and Lyle~H. Ungar.
\newblock Two reasons to make aggregated probability forecasts more extreme.
\newblock \emph{Decision Analysis}, 11\penalty0 (2):\penalty0 133--145, 2014.
\newblock \doi{10.1287/deca.2014.0293}.

\bibitem[Bates and Granger(1969)]{bates1969}
J.~M. Bates and C.~W.~J. Granger.
\newblock The combination of forecasts.
\newblock \emph{Journal of the Operational Research Society}, 20\penalty0 (4):\penalty0 451--468, 1969.
\newblock \doi{10.1057/jors.1969.103}.

\bibitem[Benjamin et~al.(2023)Benjamin, Morstatter, Abbas, Abeliuk, Atanasov, Bennett, Beger, Birari, Budescu, Catasta, Ferrara, Haravitch, Himmelstein, Hossain, Huang, Jin, Joseph, Leskovec, Matsui, Mirtaheri, Ren, Satyukov, Sethi, Singh, Sosic, Steyvers, Szekely, Ward, and Galstyan]{benjamin2023hfc}
Daniel~M. Benjamin, Fred Morstatter, Ali~E. Abbas, Andres Abeliuk, Pavel Atanasov, Stephen Bennett, Andreas Beger, Saurabh Birari, David~V. Budescu, Michele Catasta, Emilio Ferrara, Lucas Haravitch, Mark Himmelstein, KSM~Tozammel Hossain, Yuzhong Huang, Woojeong Jin, Regina Joseph, Jure Leskovec, Akira Matsui, Mehrnoosh Mirtaheri, Xiang Ren, Gleb Satyukov, Rajiv Sethi, Amandeep Singh, Rok Sosic, Mark Steyvers, Pedro~A Szekely, Michael~D. Ward, and Aram Galstyan.
\newblock Hybrid forecasting of geopolitical events.
\newblock \emph{AI Magazine}, 44\penalty0 (1):\penalty0 112--128, 2023.
\newblock \doi{10.1002/aaai.12085}.

\bibitem[Brown et~al.(2021)Brown, Buitrago, Hanna, Sanielevici, Scibek, and Nystrom]{brown2021bridges}
Shawn~T. Brown, Paola Buitrago, Edward Hanna, Sergiu Sanielevici, Robin Scibek, and Nicholas~A. Nystrom.
\newblock {Bridges-2}: A platform for rapidly-evolving and data intensive research.
\newblock In \emph{Practice and Experience in Advanced Research Computing}, pages 1--4, 2021.
\newblock \doi{10.1145/3437359.3465593}.

\bibitem[Cai et~al.(2024)Cai, Cao, Chen, Chen, Chen, et~al.]{cai2024internlm2}
Zheng Cai, Maosong Cao, Haojiong Chen, Kai Chen, Keyu Chen, et~al.
\newblock {InternLM2} technical report.
\newblock \emph{arXiv preprint arXiv:2403.17297}, 2024.
\newblock \doi{10.48550/arXiv.2403.17297}.

\bibitem[Chen et~al.(2026)Chen, Li, Liu, Su, and Xie]{chen2026mars}
Wenbo Chen, Puheng Li, Mengyang Liu, Weijie Su, and Tianpei Xie.
\newblock {MARS}: Margin-adversarial risk-controlled stopping for parallel {LLM} test-time scaling.
\newblock \emph{arXiv preprint arXiv:2606.12935}, 2026.
\newblock \doi{10.48550/arXiv.2606.12935}.

\bibitem[Clemen(1989)]{clemen1989}
Robert~T. Clemen.
\newblock Combining forecasts: A review and annotated bibliography.
\newblock \emph{International Journal of Forecasting}, 5\penalty0 (4):\penalty0 559--583, 1989.
\newblock \doi{10.1016/0169-2070(89)90012-5}.

\bibitem[Clemen and Winkler(1985)]{clemen1985}
Robert~T. Clemen and Robert~L. Winkler.
\newblock Limits for the precision and value of information from dependent sources.
\newblock \emph{Operations Research}, 33\penalty0 (2):\penalty0 427--442, 1985.
\newblock \doi{10.1287/opre.33.2.427}.

\bibitem[Cordero-Encinar and Duncan(2025)]{corderoencinar2025certified}
Paula Cordero-Encinar and Andrew~B. Duncan.
\newblock Certified self-consistency: Statistical guarantees and test-time training for reliable reasoning in {LLM}s.
\newblock \emph{arXiv preprint arXiv:2510.17472}, 2025.
\newblock \doi{10.48550/arXiv.2510.17472}.

\bibitem[Dawid and Skene(1979)]{dawid1979}
A.~P. Dawid and A.~M. Skene.
\newblock Maximum likelihood estimation of observer error-rates using the {EM} algorithm.
\newblock \emph{Journal of the Royal Statistical Society. Series C (Applied Statistics)}, 28\penalty0 (1):\penalty0 20--28, 1979.
\newblock \doi{10.2307/2346806}.

\bibitem[Dendukuri and Joseph(2001)]{dendukuri2001}
Nandini Dendukuri and Lawrence Joseph.
\newblock Bayesian approaches to modeling the conditional dependence between multiple diagnostic tests.
\newblock \emph{Biometrics}, 57\penalty0 (1):\penalty0 158--167, 2001.
\newblock \doi{10.1111/j.0006-341X.2001.00158.x}.

\bibitem[Du et~al.(2025)Du, Yao, Ma, Wang, Zheng, et~al.]{supergpqa2025}
Xeron Du, Yifan Yao, Kaijing Ma, Bingli Wang, Tianyu Zheng, et~al.
\newblock {SuperGPQA}: Scaling {LLM} evaluation across 285 graduate disciplines.
\newblock In \emph{Advances in Neural Information Processing Systems}, volume~38, 2025.
\newblock \doi{10.52202/085713-3766}.
\newblock Datasets and Benchmarks Track.

\bibitem[Duin(1998)]{duin1998mfeat}
Robert Duin.
\newblock {Multiple Features}.
\newblock UCI Machine Learning Repository, 1998.
\newblock URL \url{https://doi.org/10.24432/C5HC70}.

\bibitem[Frick et~al.(2024)Frick, Jin, Li, Ganesan, Zhang, Jiao, and Zhu]{frick2024athenerm}
Evan Frick, Peter Jin, Tianle Li, Karthik Ganesan, Jian Zhang, Jiantao Jiao, and Banghua Zhu.
\newblock {Llama3-Athene-RM-8B}.
\newblock Hugging Face model card, Nexusflow, 2024.
\newblock URL \url{https://huggingface.co/Nexusflow/Athene-RM-8B}.

\bibitem[Frick et~al.(2025)Frick, Li, Chen, Chiang, Angelopoulos, Jiao, Zhu, Gonzalez, and Stoica]{frick2025ppe}
Evan Frick, Tianle Li, Connor Chen, Wei-Lin Chiang, Anastasios~N. Angelopoulos, Jiantao Jiao, Banghua Zhu, Joseph~E. Gonzalez, and Ion Stoica.
\newblock How to evaluate reward models for {RLHF}.
\newblock In \emph{International Conference on Learning Representations}, pages 18128--18163, 2025.
\newblock URL \url{https://proceedings.iclr.cc/paper_files/paper/2025/hash/2e01083b381b4865919b4915ef32e3d2-Abstract-Conference.html}.

\bibitem[Fu et~al.(2026)Fu, Wang, Zhang, Tian, and Zhao]{fu2025deepconf}
Yichao Fu, Xuewei Wang, Hao Zhang, Yuandong Tian, and Jiawei Zhao.
\newblock Deep think with confidence.
\newblock In \emph{International Conference on Learning Representations}, pages 94355--94377, 2026.
\newblock URL \url{https://proceedings.iclr.cc/paper_files/paper/2026/hash/98257285340854262185500e59bc0f28-Abstract-Conference.html}.

\bibitem[{Gemma Team} et~al.(2024){Gemma Team}, Riviere, Pathak, Sessa, Hardin, et~al.]{gemmateam2024gemma2}
{Gemma Team}, Morgane Riviere, Shreya Pathak, Pier~Giuseppe Sessa, Cassidy Hardin, et~al.
\newblock {Gemma} 2: Improving open language models at a practical size.
\newblock \emph{arXiv preprint arXiv:2408.00118}, 2024.
\newblock \doi{10.48550/arXiv.2408.00118}.

\bibitem[Genest and Zidek(1986)]{genest1986}
Christian Genest and James~V. Zidek.
\newblock Combining probability distributions: A critique and an annotated bibliography.
\newblock \emph{Statistical Science}, 1\penalty0 (1):\penalty0 114--135, 1986.
\newblock \doi{10.1214/ss/1177013825}.

\bibitem[{Good Judgment Project}(2016)]{gjp2016data}
{Good Judgment Project}.
\newblock {GJP} data.
\newblock Harvard Dataverse, V1, 2016.
\newblock URL \url{https://doi.org/10.7910/DVN/BPCDH5}.

\bibitem[Grattafiori et~al.(2024)Grattafiori, Dubey, Jauhri, Pandey, Kadian, et~al.]{grattafiori2024llama3}
Aaron Grattafiori, Abhimanyu Dubey, Abhinav Jauhri, Abhinav Pandey, Abhishek Kadian, et~al.
\newblock The {Llama} 3 herd of models.
\newblock \emph{arXiv preprint arXiv:2407.21783}, 2024.
\newblock \doi{10.48550/arXiv.2407.21783}.

\bibitem[Guo et~al.(2025)Guo, Yang, Zhang, Song, Wang, et~al.]{guo2025deepseekr1}
Daya Guo, Dejian Yang, Haowei Zhang, Junxiao Song, Peiyi Wang, et~al.
\newblock {DeepSeek-R1} incentivizes reasoning in {LLMs} through reinforcement learning.
\newblock \emph{Nature}, 645\penalty0 (8081):\penalty0 633--638, 2025.
\newblock \doi{10.1038/s41586-025-09422-z}.

\bibitem[Han et~al.(2021)Han, Zhang, Fu, and Zhou]{han2021tmc}
Zongbo Han, Changqing Zhang, Huazhu Fu, and Joey~Tianyi Zhou.
\newblock Trusted multi-view classification.
\newblock In \emph{International Conference on Learning Representations}, 2021.
\newblock URL \url{https://openreview.net/forum?id=OOsR8BzCnl5}.

\bibitem[Han et~al.(2023)Han, Zhang, Fu, and Zhou]{han2022etmc}
Zongbo Han, Changqing Zhang, Huazhu Fu, and Joey~Tianyi Zhou.
\newblock Trusted multi-view classification with dynamic evidential fusion.
\newblock \emph{IEEE Transactions on Pattern Analysis and Machine Intelligence}, 45\penalty0 (2):\penalty0 2551--2566, 2023.
\newblock \doi{10.1109/TPAMI.2022.3171983}.

\bibitem[Hariri et~al.(2026)Hariri, Chen, Shahini, Singh, Ye, Samandar, Ganguly, Sankar, Zhang, Wang, Peng, Zhang, Hinczewski, and Chaudhary]{hariri2026test}
Mohsen Hariri, Weicong Chen, Nahal Shahini, Vikash Singh, Kai Ye, Amirhossein Samandar, Debargha Ganguly, Sreehari Sankar, Yanyan Zhang, Shouren Wang, Jerry Peng, Biyao Zhang, Michael Hinczewski, and Vipin Chaudhary.
\newblock Test-time scaling in reasoning {LLM}s: Inference regimes, evaluation, and reproducibility.
\newblock \emph{arXiv preprint arXiv:2608.04001}, 2026.
\newblock \doi{10.48550/arXiv.2608.04001}.

\bibitem[Hendrycks et~al.(2021{\natexlab{a}})Hendrycks, Burns, Basart, Zou, Mazeika, Song, and Steinhardt]{hendrycks2021mmlu}
Dan Hendrycks, Collin Burns, Steven Basart, Andy Zou, Mantas Mazeika, Dawn Song, and Jacob Steinhardt.
\newblock Measuring massive multitask language understanding.
\newblock In \emph{International Conference on Learning Representations}, 2021{\natexlab{a}}.
\newblock URL \url{https://openreview.net/forum?id=d7KBjmI3GmQ}.

\bibitem[Hendrycks et~al.(2021{\natexlab{b}})Hendrycks, Burns, Kadavath, Arora, Basart, Tang, Song, and Steinhardt]{hendrycks2021math}
Dan Hendrycks, Collin Burns, Saurav Kadavath, Akul Arora, Steven Basart, Eric Tang, Dawn Song, and Jacob Steinhardt.
\newblock Measuring mathematical problem solving with the {MATH} dataset.
\newblock In \emph{Proceedings of the Neural Information Processing Systems Track on Datasets and Benchmarks}, volume~1, 2021{\natexlab{b}}.
\newblock URL \url{https://datasets-benchmarks-proceedings.neurips.cc/paper/2021/hash/be83ab3ecd0db773eb2dc1b0a17836a1-Abstract-round2.html}.

\bibitem[Hilliard(2020)]{hilliard2020hfc}
Phil Hilliard.
\newblock {HFC} files.
\newblock Harvard Dataverse, V2, 2020.
\newblock URL \url{https://doi.org/10.7910/DVN/S0K6TV}.

\bibitem[Hou et~al.(2020)Hou, Zheng, and Gould]{hou2020}
Yunzhong Hou, Liang Zheng, and Stephen Gould.
\newblock Multiview detection with feature perspective transformation.
\newblock In \emph{Computer Vision -- ECCV 2020}, pages 1--18, 2020.
\newblock \doi{10.1007/978-3-030-58571-6_1}.

\bibitem[Huang et~al.(2025)Huang, Qin, Liu, Ma, Chen, Fang, Ban, Sun, and He]{huang2025tuned}
Haojian Huang, Chuanyu Qin, Zhe Liu, Kaijing Ma, Jin Chen, Han Fang, Chao Ban, Hao Sun, and Zhongjiang He.
\newblock Trusted unified feature-neighborhood dynamics for multi-view classification.
\newblock In \emph{Proceedings of the AAAI Conference on Artificial Intelligence}, volume~39, pages 17413--17421, 2025.
\newblock \doi{10.1609/aaai.v39i16.33914}.

\bibitem[Huang et~al.(2026)Huang, Ma, and Zhou]{huang2026optimal}
Jingkai Huang, Will Ma, and Zhengyuan Zhou.
\newblock Optimal {B}ayesian stopping for efficient inference of consistent {LLM} answers.
\newblock In \emph{Proceedings of the 43rd International Conference on Machine Learning}, volume 306 of \emph{Proceedings of Machine Learning Research}, pages 47306--47331. PMLR, 2026.
\newblock URL \url{https://proceedings.mlr.press/v306/huang26ak.html}.

\bibitem[Hui and Walter(1980)]{hui1980}
S.~L. Hui and S.~D. Walter.
\newblock Estimating the error rates of diagnostic tests.
\newblock \emph{Biometrics}, 36\penalty0 (1):\penalty0 167--171, 1980.
\newblock \doi{10.2307/2530508}.

\bibitem[Jaffe et~al.(2015)Jaffe, Nadler, and Kluger]{jaffe2015}
Ariel Jaffe, Boaz Nadler, and Yuval Kluger.
\newblock Estimating the accuracies of multiple classifiers without labeled data.
\newblock In \emph{Proceedings of the Eighteenth International Conference on Artificial Intelligence and Statistics}, volume~38 of \emph{Proceedings of Machine Learning Research}, pages 407--415. PMLR, 2015.
\newblock URL \url{https://proceedings.mlr.press/v38/jaffe15.html}.

\bibitem[Jaffe et~al.(2016)Jaffe, Fetaya, Nadler, Jiang, and Kluger]{jaffe2016}
Ariel Jaffe, Ethan Fetaya, Boaz Nadler, Tingting Jiang, and Yuval Kluger.
\newblock Unsupervised ensemble learning with dependent classifiers.
\newblock In \emph{Proceedings of the 19th International Conference on Artificial Intelligence and Statistics}, volume~51 of \emph{Proceedings of Machine Learning Research}, pages 351--360. PMLR, 2016.
\newblock URL \url{https://proceedings.mlr.press/v51/jaffe16.html}.

\bibitem[Jiang et~al.(2023)Jiang, Sablayrolles, Mensch, Bamford, Chaplot, et~al.]{jiang2023mistral}
Albert~Q. Jiang, Alexandre Sablayrolles, Arthur Mensch, Chris Bamford, Devendra~Singh Chaplot, et~al.
\newblock {Mistral} 7{B}.
\newblock \emph{arXiv preprint arXiv:2310.06825}, 2023.
\newblock \doi{10.48550/arXiv.2310.06825}.

\bibitem[Kim and Ghahramani(2012)]{kim2012bcc}
Hyun-Chul Kim and Zoubin Ghahramani.
\newblock Bayesian classifier combination.
\newblock In \emph{Proceedings of the Fifteenth International Conference on Artificial Intelligence and Statistics}, volume~22 of \emph{Proceedings of Machine Learning Research}, pages 619--627. PMLR, 2012.
\newblock URL \url{https://proceedings.mlr.press/v22/kim12.html}.

\bibitem[Kish(1965)]{kish1965}
Leslie Kish.
\newblock \emph{Survey Sampling}.
\newblock John Wiley \& Sons, New York, 1965.
\newblock URL \url{https://books.google.com/books?id=yoppAAAAMAAJ}.

\bibitem[Kruskal(1977)]{kruskal1977}
Joseph~B. Kruskal.
\newblock Three-way arrays: Rank and uniqueness of trilinear decompositions, with application to arithmetic complexity and statistics.
\newblock \emph{Linear Algebra and its Applications}, 18\penalty0 (2):\penalty0 95--138, 1977.
\newblock \doi{10.1016/0024-3795(77)90069-6}.

\bibitem[Lazebnik et~al.(2006)Lazebnik, Schmid, and Ponce]{lazebnik2006beyond}
Svetlana Lazebnik, Cordelia Schmid, and Jean Ponce.
\newblock Beyond bags of features: Spatial pyramid matching for recognizing natural scene categories.
\newblock In \emph{IEEE Computer Society Conference on Computer Vision and Pattern Recognition}, volume~2, pages 2169--2178, 2006.
\newblock \doi{10.1109/CVPR.2006.68}.

\bibitem[Lee et~al.(2026)Lee, Ma, Zhao, Nair, Spector, Cohen, and Cand{\`e}s]{lee2026fuse}
Joonhyuk Lee, Virginia Ma, Sarah Zhao, Yash Nair, Asher Spector, Regev Cohen, and Emmanuel Cand{\`e}s.
\newblock {FUSE}: Ensembling verifiers with zero labeled data.
\newblock In \emph{Proceedings of the 43rd International Conference on Machine Learning}, volume 306 of \emph{Proceedings of Machine Learning Research}, pages 64737--64763. PMLR, 2026.
\newblock URL \url{https://proceedings.mlr.press/v306/lee26av.html}.
\newblock arXiv:2604.18547v1.

\bibitem[Li et~al.(2021)Li, Chen, Chen, Liu, and Ying]{li2017adasprt}
Xiaoou Li, Yunxiao Chen, Xi~Chen, Jingchen Liu, and Zhiliang Ying.
\newblock Optimal stopping and worker selection in crowdsourcing: An adaptive sequential probability ratio test framework.
\newblock \emph{Statistica Sinica}, 31\penalty0 (1):\penalty0 519--546, 2021.
\newblock \doi{10.5705/ss.202018.0300}.

\bibitem[Li et~al.(2023)Li, Lin, Zhang, Fu, Chen, Lou, and Chen]{li2023diverse}
Yifei Li, Zeqi Lin, Shizhuo Zhang, Qiang Fu, Bei Chen, Jian-Guang Lou, and Weizhu Chen.
\newblock Making language models better reasoners with step-aware verifier.
\newblock In \emph{Proceedings of the 61st Annual Meeting of the Association for Computational Linguistics (Volume 1: Long Papers)}, pages 5315--5333, 2023.
\newblock \doi{10.18653/v1/2023.acl-long.291}.

\bibitem[Liang et~al.(2025)Liang, Lv, Guo, Jiang, Li, Du, and Chen]{liang2025asso}
Xinyan Liang, Li~Lv, Qian Guo, Bingbing Jiang, Feijiang Li, Liang Du, and Lu~Chen.
\newblock View-association-guided dynamic multi-view classification.
\newblock In \emph{Proceedings of the Thirty-Fourth International Joint Conference on Artificial Intelligence (IJCAI-25)}, pages 5680--5688, 2025.
\newblock \doi{10.24963/ijcai.2025/632}.

\bibitem[Lightman et~al.(2024)Lightman, Kosaraju, Burda, Edwards, Baker, Lee, Leike, Schulman, Sutskever, and Cobbe]{lightman2024verify}
Hunter Lightman, Vineet Kosaraju, Yuri Burda, Harrison Edwards, Bowen Baker, Teddy Lee, Jan Leike, John Schulman, Ilya Sutskever, and Karl Cobbe.
\newblock Let's verify step by step.
\newblock In \emph{International Conference on Learning Representations}, pages 39578--39601, 2024.
\newblock URL \url{https://proceedings.iclr.cc/paper_files/paper/2024/hash/aca97732e30bcf1303bc22ac3924fd16-Abstract-Conference.html}.

\bibitem[Liu et~al.(2024{\natexlab{a}})Liu, Zeng, Liu, Yan, He, Wang, Yan, Liu, and Zhou]{liu2024skywork}
Chris~Yuhao Liu, Liang Zeng, Jiacai Liu, Rui Yan, Jujie He, Chaojie Wang, Shuicheng Yan, Yang Liu, and Yahui Zhou.
\newblock {Skywork-Reward}: Bag of tricks for reward modeling in {LLMs}.
\newblock \emph{arXiv preprint arXiv:2410.18451}, 2024{\natexlab{a}}.
\newblock \doi{10.48550/arXiv.2410.18451}.

\bibitem[Liu et~al.(2025)Liu, Zeng, Xiao, He, Liu, Wang, Yan, Shen, Zhang, Xu, Liu, and Zhou]{liu2025skyworkv2}
Chris~Yuhao Liu, Liang Zeng, Yuzhen Xiao, Jujie He, Jiacai Liu, Chaojie Wang, Rui Yan, Wei Shen, Fuxiang Zhang, Jiacheng Xu, Yang Liu, and Yahui Zhou.
\newblock {Skywork-Reward-V2}: Scaling preference data curation via human-{AI} synergy.
\newblock \emph{arXiv preprint arXiv:2507.01352}, 2025.
\newblock \doi{10.48550/arXiv.2507.01352}.

\bibitem[Liu et~al.(2024{\natexlab{b}})Liu, Liu, Xu, Song, Guan, and Zhao]{liu2024ccml}
Ying Liu, Lihong Liu, Cai Xu, Xiangyu Song, Ziyu Guan, and Wei Zhao.
\newblock Dynamic evidence decoupling for trusted multi-view learning.
\newblock In \emph{Proceedings of the 32nd ACM International Conference on Multimedia}, pages 7269--7277, 2024{\natexlab{b}}.
\newblock \doi{10.1145/3664647.3681404}.

\bibitem[Luong et~al.(2025)Luong, Hwang, Nguyen, Ghiasi, Chervonyi, et~al.]{luong2025imobench}
Thang Luong, Dawsen Hwang, Hoang~H Nguyen, Golnaz Ghiasi, Yuri Chervonyi, et~al.
\newblock Towards robust mathematical reasoning.
\newblock In \emph{Proceedings of the 2025 Conference on Empirical Methods in Natural Language Processing}, pages 35418--35442, 2025.
\newblock \doi{10.18653/v1/2025.emnlp-main.1794}.

\bibitem[Nandakumar et~al.(2008)Nandakumar, Chen, Dass, and Jain]{nandakumar2008}
Karthik Nandakumar, Yi~Chen, Sarat~C. Dass, and Anil~K. Jain.
\newblock Likelihood ratio-based biometric score fusion.
\newblock \emph{IEEE Transactions on Pattern Analysis and Machine Intelligence}, 30\penalty0 (2):\penalty0 342--347, 2008.
\newblock \doi{10.1109/TPAMI.2007.70796}.

\bibitem[{NovaSky Team}(2025)]{novasky2025skyt1}
{NovaSky Team}.
\newblock {Sky-T1}: Train your own {O1} preview model within \$450.
\newblock Blog post, 2025.
\newblock URL \url{https://novasky-ai.github.io/posts/sky-t1/}.

\bibitem[{OpenAI} et~al.(2025){OpenAI}, Agarwal, Ahmad, Ai, Altman, et~al.]{openai2025gptoss}
{OpenAI}, Sandhini Agarwal, Lama Ahmad, Jason Ai, Sam Altman, et~al.
\newblock {gpt-oss-120b} \& {gpt-oss-20b} model card.
\newblock \emph{arXiv preprint arXiv:2508.10925}, 2025.
\newblock \doi{10.48550/arXiv.2508.10925}.

\bibitem[Ota et~al.(2026)Ota, Iwase, Ichihara, Komiyama, and Imaizumi]{ota2026cite}
Hirofumi Ota, Naoto Iwase, Yuki Ichihara, Junpei Komiyama, and Masaaki Imaizumi.
\newblock {CITE}: Anytime valid statistical inference in {LLM} self-consistency.
\newblock In \emph{The Fortieth Annual Conference on Neural Information Processing Systems}, 2026.
\newblock URL \url{https://openreview.net/forum?id=jdhnUghROp}.

\bibitem[Parisi et~al.(2014)Parisi, Strino, Nadler, and Kluger]{parisi2014}
Fabio Parisi, Francesco Strino, Boaz Nadler, and Yuval Kluger.
\newblock Ranking and combining multiple predictors without labeled data.
\newblock \emph{Proceedings of the National Academy of Sciences}, 111\penalty0 (4):\penalty0 1253--1258, 2014.
\newblock \doi{10.1073/pnas.1219097111}.

\bibitem[Park et~al.(2024)Park, Jwa, Ren, Kim, and Choi]{park2024offsetbias}
Junsoo Park, Seungyeon Jwa, Meiying Ren, Daeyoung Kim, and Sanghyuk Choi.
\newblock {OffsetBias}: Leveraging debiased data for tuning evaluators.
\newblock In \emph{Findings of the Association for Computational Linguistics: {EMNLP} 2024}, pages 1043--1067, 2024.
\newblock \doi{10.18653/v1/2024.findings-emnlp.57}.

\bibitem[Phan et~al.(2025)Phan, Gatti, Han, Li, Hu, et~al.]{phan2025hle}
Long Phan, Alice Gatti, Ziwen Han, Nathaniel Li, Josephina Hu, et~al.
\newblock Humanity's {Last} {Exam}.
\newblock \emph{arXiv preprint arXiv:2501.14249}, 2025.
\newblock \doi{10.48550/arXiv.2501.14249}.

\bibitem[Pitman(1995)]{pitman1995}
Jim Pitman.
\newblock Exchangeable and partially exchangeable random partitions.
\newblock \emph{Probability Theory and Related Fields}, 102\penalty0 (2):\penalty0 145--158, 1995.
\newblock \doi{10.1007/BF01213386}.

\bibitem[Poh and Kittler(2012)]{poh2012}
Norman Poh and Josef Kittler.
\newblock A unified framework for biometric expert fusion incorporating quality measures.
\newblock \emph{IEEE Transactions on Pattern Analysis and Machine Intelligence}, 34\penalty0 (1):\penalty0 3--18, 2012.
\newblock \doi{10.1109/TPAMI.2011.102}.

\bibitem[Qu et~al.(1996)Qu, Tan, and Kutner]{qu1996}
Yinsheng Qu, Ming Tan, and Michael~H. Kutner.
\newblock Random effects models in latent class analysis for evaluating accuracy of diagnostic tests.
\newblock \emph{Biometrics}, 52\penalty0 (3):\penalty0 797--810, 1996.
\newblock \doi{10.2307/2533043}.

\bibitem[{Qwen} et~al.(2024){Qwen}, Yang, Yang, Zhang, Hui, et~al.]{qwen2024qwen25}
{Qwen}, An~Yang, Baosong Yang, Beichen Zhang, Binyuan Hui, et~al.
\newblock {Qwen2.5} technical report.
\newblock \emph{arXiv preprint arXiv:2412.15115}, 2024.
\newblock \doi{10.48550/arXiv.2412.15115}.

\bibitem[Ramdas et~al.(2023)Ramdas, Gr{\"u}nwald, Vovk, and Shafer]{ramdas2023savi}
Aaditya Ramdas, Peter Gr{\"u}nwald, Vladimir Vovk, and Glenn Shafer.
\newblock Game-theoretic statistics and safe anytime-valid inference.
\newblock \emph{Statistical Science}, 38\penalty0 (4):\penalty0 576--601, 2023.
\newblock \doi{10.1214/23-STS894}.

\bibitem[Ranjan and Gneiting(2010)]{ranjan2010}
Roopesh Ranjan and Tilmann Gneiting.
\newblock Combining probability forecasts.
\newblock \emph{Journal of the Royal Statistical Society. Series B (Statistical Methodology)}, 72\penalty0 (1):\penalty0 71--91, 2010.
\newblock \doi{10.1111/j.1467-9868.2009.00726.x}.

\bibitem[Rein et~al.(2024)Rein, Hou, Stickland, Petty, Pang, Dirani, Michael, and Bowman]{rein2024gpqa}
David Rein, Betty~Li Hou, Asa~Cooper Stickland, Jackson Petty, Richard~Yuanzhe Pang, Julien Dirani, Julian Michael, and Samuel~R. Bowman.
\newblock {GPQA}: A graduate-level {Google}-proof {Q\&A} benchmark.
\newblock In \emph{First Conference on Language Modeling}, 2024.
\newblock URL \url{https://openreview.net/forum?id=Ti67584b98}.

\bibitem[Saad-Falcon et~al.(2025)Saad-Falcon, Buchanan, Chen, Huang, McLaughlin, Bhathal, Zhu, Athiwaratkun, Sala, Linderman, Mirhoseini, and R{\'e}]{saadfalcon2025weaver}
Jon Saad-Falcon, E.~Kelly Buchanan, Mayee~F. Chen, Tzu-Heng Huang, Brendan McLaughlin, Tanvir Bhathal, Shang Zhu, Ben Athiwaratkun, Frederic Sala, Scott Linderman, Azalia Mirhoseini, and Christopher R{\'e}.
\newblock {Weaver}: Shrinking the generation-verification gap by scaling compute for verification.
\newblock In \emph{Advances in Neural Information Processing Systems}, volume~38, 2025.
\newblock \doi{10.52202/085713-2639}.

\bibitem[Satop{\"a}{\"a} et~al.(2014)Satop{\"a}{\"a}, Baron, Foster, Mellers, Tetlock, and Ungar]{satopaa2014}
Ville~A. Satop{\"a}{\"a}, Jonathan Baron, Dean~P. Foster, Barbara~A. Mellers, Philip~E. Tetlock, and Lyle~H. Ungar.
\newblock Combining multiple probability predictions using a simple logit model.
\newblock \emph{International Journal of Forecasting}, 30\penalty0 (2):\penalty0 344--356, 2014.
\newblock \doi{10.1016/j.ijforecast.2013.09.009}.

\bibitem[Satop{\"a}{\"a} et~al.(2016)Satop{\"a}{\"a}, Pemantle, and Ungar]{satopaa2016diversity}
Ville~A. Satop{\"a}{\"a}, Robin Pemantle, and Lyle~H. Ungar.
\newblock Modeling probability forecasts via information diversity.
\newblock \emph{Journal of the American Statistical Association}, 111\penalty0 (516):\penalty0 1623--1633, 2016.
\newblock \doi{10.1080/01621459.2015.1100621}.

\bibitem[Satop{\"a}{\"a} et~al.(2017)Satop{\"a}{\"a}, Jensen, Pemantle, and Ungar]{satopaa2017partial}
Ville~A. Satop{\"a}{\"a}, Shane~T. Jensen, Robin Pemantle, and Lyle~H. Ungar.
\newblock Partial information framework: Model-based aggregation of estimates from diverse information sources.
\newblock \emph{Electronic Journal of Statistics}, 11\penalty0 (2):\penalty0 3781--3814, 2017.
\newblock \doi{10.1214/17-EJS1346}.

\bibitem[Sim et~al.(2003)Sim, Baker, and Bsat]{sim2003pie}
Terence Sim, Simon Baker, and Maan Bsat.
\newblock The {CMU} pose, illumination, and expression database.
\newblock \emph{IEEE Transactions on Pattern Analysis and Machine Intelligence}, 25\penalty0 (12):\penalty0 1615--1618, 2003.
\newblock \doi{10.1109/TPAMI.2003.1251154}.

\bibitem[Smith and Wallis(2009)]{smith2009wallis}
Jeremy Smith and Kenneth~F. Wallis.
\newblock A simple explanation of the forecast combination puzzle.
\newblock \emph{Oxford Bulletin of Economics and Statistics}, 71\penalty0 (3):\penalty0 331--355, 2009.
\newblock \doi{10.1111/j.1468-0084.2008.00541.x}.

\bibitem[Taubenfeld et~al.(2025)Taubenfeld, Sheffer, Ofek, Feder, Goldstein, Gekhman, and Yona]{taubenfeld2025cisc}
Amir Taubenfeld, Tom Sheffer, Eran Ofek, Amir Feder, Ariel Goldstein, Zorik Gekhman, and Gal Yona.
\newblock Confidence improves self-consistency in {LLM}s.
\newblock In \emph{Findings of the Association for Computational Linguistics: ACL 2025}, pages 20090--20111, 2025.
\newblock \doi{10.18653/v1/2025.findings-acl.1030}.

\bibitem[Teicher(1963)]{teicher1963}
Henry Teicher.
\newblock Identifiability of finite mixtures.
\newblock \emph{The Annals of Mathematical Statistics}, 34\penalty0 (4):\penalty0 1265--1269, 1963.
\newblock \doi{10.1214/aoms/1177703862}.

\bibitem[Teknium et~al.(2024)Teknium, Quesnelle, and Guang]{teknium2024hermes3}
Ryan Teknium, Jeffrey Quesnelle, and Chen Guang.
\newblock {Hermes} 3 technical report.
\newblock \emph{arXiv preprint arXiv:2408.11857}, 2024.
\newblock \doi{10.48550/arXiv.2408.11857}.

\bibitem[Uesato et~al.(2022)Uesato, Kushman, Kumar, Song, Siegel, Wang, Creswell, Irving, and Higgins]{uesato2022solving}
Jonathan Uesato, Nate Kushman, Ramana Kumar, Francis Song, Noah Siegel, Lisa Wang, Antonia Creswell, Geoffrey Irving, and Irina Higgins.
\newblock Solving math word problems with process- and outcome-based feedback.
\newblock \emph{arXiv preprint arXiv:2211.14275}, 2022.
\newblock \doi{10.48550/arXiv.2211.14275}.

\bibitem[Ungar et~al.(2012)Ungar, Mellers, Satop{\"a}{\"a}, Baron, Tetlock, Ramos, and Swift]{ungar2012}
Lyle Ungar, Barbara Mellers, Ville Satop{\"a}{\"a}, Jon Baron, Philip Tetlock, Jaime Ramos, and Sam Swift.
\newblock The {Good Judgment Project}: A large scale test of different methods of combining expert predictions.
\newblock In \emph{AAAI Fall Symposium: Machine Aggregation of Human Judgment}, pages 37--42, 2012.
\newblock URL \url{https://cdn.aaai.org/ocs/5570/5570-23868-1-PB.pdf}.

\bibitem[Ville(1939)]{ville1939}
Jean Ville.
\newblock \emph{\'Etude critique de la notion de collectif}.
\newblock Gauthier-Villars, Paris, 1939.
\newblock URL \url{https://numdam.org/item/THESE_1939__218__1_0/}.

\bibitem[Vora et~al.(2023)Vora, Dutta, Jain, Karthik, and Gandhi]{vora2023}
Jeet Vora, Swetanjal Dutta, Kanishk Jain, Shyamgopal Karthik, and Vineet Gandhi.
\newblock Bringing generalization to deep multi-view pedestrian detection.
\newblock In \emph{Proceedings of the IEEE/CVF Winter Conference on Applications of Computer Vision (WACV) Workshops}, pages 110--119, 2023.
\newblock \doi{10.1109/WACVW58289.2023.00016}.

\bibitem[Vovk and Wang(2021)]{vovk2021evalues}
Vladimir Vovk and Ruodu Wang.
\newblock E-values: Calibration, combination and applications.
\newblock \emph{The Annals of Statistics}, 49\penalty0 (3):\penalty0 1736--1754, 2021.
\newblock \doi{10.1214/20-AOS2020}.

\bibitem[Wang et~al.(2024{\natexlab{a}})Wang, Xiong, Xie, Zhao, and Zhang]{wang2024armorm}
Haoxiang Wang, Wei Xiong, Tengyang Xie, Han Zhao, and Tong Zhang.
\newblock Interpretable preferences via multi-objective reward modeling and mixture-of-experts.
\newblock In \emph{Findings of the Association for Computational Linguistics: {EMNLP} 2024}, pages 10582--10592, 2024{\natexlab{a}}.
\newblock \doi{10.18653/v1/2024.findings-emnlp.620}.

\bibitem[Wang et~al.(2023)Wang, Wei, Schuurmans, Le, Chi, Narang, Chowdhery, and Zhou]{wang2023}
Xuezhi Wang, Jason Wei, Dale Schuurmans, Quoc Le, Ed~H. Chi, Sharan Narang, Aakanksha Chowdhery, and Denny Zhou.
\newblock Self-consistency improves chain of thought reasoning in language models.
\newblock In \emph{The Eleventh International Conference on Learning Representations}, 2023.
\newblock URL \url{https://openreview.net/forum?id=1PL1NIMMrw}.

\bibitem[Wang et~al.(2024{\natexlab{b}})Wang, Ma, Zhang, Ni, Chandra, Guo, Ren, Arulraj, He, Jiang, Li, Ku, Wang, Zhuang, Fan, Yue, and Chen]{wang2024mmlupro}
Yubo Wang, Xueguang Ma, Ge~Zhang, Yuansheng Ni, Abhranil Chandra, Shiguang Guo, Weiming Ren, Aaran Arulraj, Xuan He, Ziyan Jiang, Tianle Li, Max Ku, Kai Wang, Alex Zhuang, Rongqi Fan, Xiang Yue, and Wenhu Chen.
\newblock {MMLU-Pro}: A more robust and challenging multi-task language understanding benchmark.
\newblock In \emph{Advances in Neural Information Processing Systems}, volume~37, pages 95266--95290, 2024{\natexlab{b}}.
\newblock \doi{10.52202/079017-3018}.
\newblock Datasets and Benchmarks Track.

\bibitem[Whitehill et~al.(2009)Whitehill, Ruvolo, Wu, Bergsma, and Movellan]{whitehill2009}
Jacob Whitehill, Paul Ruvolo, Tingfan Wu, Jacob Bergsma, and Javier Movellan.
\newblock Whose vote should count more: Optimal integration of labels from labelers of unknown expertise.
\newblock In \emph{Advances in Neural Information Processing Systems}, volume~22, pages 2035--2043. Curran Associates, Inc., 2009.
\newblock URL \url{https://papers.nips.cc/paper_files/paper/2009/file/f899139df5e1059396431415e770c6dd-Paper.pdf}.

\bibitem[Xiong et~al.(2024)Xiong, Li, Liu, Liao, Hu, Zhu, Ning, Qiu, Wang, Wang, Cui, and Han]{xiong2024mvhumannet}
Zhangyang Xiong, Chenghong Li, Kenkun Liu, Hongjie Liao, Jianqiao Hu, Junyi Zhu, Shuliang Ning, Lingteng Qiu, Chongjie Wang, Shijie Wang, Shuguang Cui, and Xiaoguang Han.
\newblock {MVHumanNet}: A large-scale dataset of multi-view daily dressing human captures.
\newblock In \emph{Proceedings of the IEEE/CVF Conference on Computer Vision and Pattern Recognition (CVPR)}, pages 19801--19811, 2024.
\newblock \doi{10.1109/CVPR52733.2024.01872}.

\bibitem[Xu et~al.(2024)Xu, Si, Guan, Zhao, Wu, and Gao]{xu2024rcml}
Cai Xu, Jiajun Si, Ziyu Guan, Wei Zhao, Yue Wu, and Xiyue Gao.
\newblock Reliable conflictive multi-view learning.
\newblock In \emph{Proceedings of the AAAI Conference on Artificial Intelligence}, volume~38, pages 16129--16137, 2024.
\newblock \doi{10.1609/aaai.v38i14.29546}.

\bibitem[Yakowitz and Spragins(1968)]{yakowitz1968}
Sidney~J. Yakowitz and John~D. Spragins.
\newblock On the identifiability of finite mixtures.
\newblock \emph{The Annals of Mathematical Statistics}, 39\penalty0 (1):\penalty0 209--214, 1968.
\newblock \doi{10.1214/aoms/1177698520}.

\bibitem[Yang et~al.(2024)Yang, Zhang, Hui, Gao, Yu, Li, Liu, Tu, Zhou, Lin, Lu, Xue, Lin, Liu, Ren, and Zhang]{yang2024qwen25math}
An~Yang, Beichen Zhang, Binyuan Hui, Bofei Gao, Bowen Yu, Chengpeng Li, Dayiheng Liu, Jianhong Tu, Jingren Zhou, Junyang Lin, Keming Lu, Mingfeng Xue, Runji Lin, Tianyu Liu, Xingzhang Ren, and Zhenru Zhang.
\newblock {Qwen2.5-Math} technical report: Toward mathematical expert model via self-improvement.
\newblock \emph{arXiv preprint arXiv:2409.12122}, 2024.
\newblock \doi{10.48550/arXiv.2409.12122}.

\bibitem[Yeh et~al.(2026)Yeh, Wang, Tong, Cheng, Wang, Chu, Zhai, Chen, Gao, and Ma]{yeh2025allangles}
Chun-Hsiao Yeh, Chenyu Wang, Shengbang Tong, Ta-Ying Cheng, Ruoyu Wang, Tianzhe Chu, Yuexiang Zhai, Yubei Chen, Shenghua Gao, and Yi~Ma.
\newblock Seeing from another perspective: Evaluating multi-view understanding in {MLLMs}.
\newblock In \emph{Proceedings of the AAAI Conference on Artificial Intelligence}, volume~40, pages 12000--12008, 2026.
\newblock \doi{10.1609/aaai.v40i14.38188}.

\bibitem[Yuan et~al.(2025)Yuan, Cui, Wang, Ding, Wang, Shan, Liu, Deng, Chen, Xie, Lin, Liu, Zhou, Peng, Liu, and Sun]{yuan2025eurus}
Lifan Yuan, Ganqu Cui, Hanbin Wang, Ning Ding, Xingyao Wang, Boji Shan, Zeyuan Liu, Jia Deng, Huimin Chen, Ruobing Xie, Yankai Lin, Zhenghao Liu, Bowen Zhou, Hao Peng, Zhiyuan Liu, and Maosong Sun.
\newblock Advancing {LLM} reasoning generalists with preference trees.
\newblock In \emph{International Conference on Learning Representations}, pages 24897--24919, 2025.
\newblock URL \url{https://proceedings.iclr.cc/paper_files/paper/2025/hash/3e2c12c1a41af7c19c5b38e0837a52d1-Abstract-Conference.html}.

\bibitem[Zhang et~al.(2024)Zhang, Gong, Chen, Chan, and Huang]{zhang2024mvweight}
Qi~Zhang, Yunfei Gong, Daijie Chen, Antoni~B. Chan, and Hui Huang.
\newblock Multi-view people detection in large scenes via supervised view-wise contribution weighting.
\newblock In \emph{Proceedings of the AAAI Conference on Artificial Intelligence}, volume~38, pages 7242--7250, 2024.
\newblock \doi{10.1609/aaai.v38i7.28553}.

\bibitem[Zhao et~al.(2026)Zhao, Shin, Huang, Namburi~GNVV, and Sala]{zhao2026care}
Jitian Zhao, Changho Shin, Tzu-Heng Huang, Satya Sai~Srinath Namburi~GNVV, and Frederic Sala.
\newblock {CARE}: Confounder-aware aggregation for reliable {LLM} evaluation.
\newblock In \emph{Proceedings of the 43rd International Conference on Machine Learning}, volume 306 of \emph{Proceedings of Machine Learning Research}, pages 162114--162150. PMLR, 2026.
\newblock URL \url{https://proceedings.mlr.press/v306/zhao26aq.html}.

\end{thebibliography}

\clearpage
\appendix
\makeatletter
\renewcommand{\normalsize}{%
  \@setfontsize\normalsize\@xpt\@xipt
  \abovedisplayskip 5\p@ \@plus 2\p@ \@minus 3\p@
  \abovedisplayshortskip 1\p@ \@plus 2\p@
  \belowdisplayskip \abovedisplayskip
  \belowdisplayshortskip 4\p@ \@plus 2\p@ \@minus 2\p@}
\normalsize
\setlength{\parskip}{4pt plus 1pt minus .5pt}
\setlength{\textfloatsep}{9pt plus 2pt minus 2pt}
\setlength{\floatsep}{8pt plus 2pt minus 2pt}
\setlength{\intextsep}{7pt plus 2pt minus 2pt}
\captionsetup{skip=3pt}
\tcbset{statement/.append style={top=3.5pt, bottom=3.5pt, before skip=6pt plus 2pt minus 1pt, after skip=6pt plus 2pt minus 1pt}}
\renewcommand{\topfraction}{.95}
\renewcommand{\bottomfraction}{.9}
\renewcommand{\textfraction}{.05}
\renewcommand{\floatpagefraction}{.85}
\setcounter{topnumber}{4}
\setcounter{bottomnumber}{3}
\setcounter{totalnumber}{6}
\renewcommand{\paragraph}{\@startsection{paragraph}{4}{\z@}%
  {.35ex \@plus .3ex \@minus .1ex}{-0.8em}{\normalsize\bfseries}}
\renewcommand{\section}{\@startsection{section}{1}{\z@}%
  {-2.1ex \@plus -0.6ex \@minus -0.2ex}{.8ex \@plus 0.2ex}{\large\bfseries\raggedright\color{accent}}}
\renewcommand{\subsection}{\@startsection{subsection}{2}{\z@}%
  {-1.5ex \@plus -0.5ex \@minus -0.2ex}{0.3ex \@plus 0.2ex}{\normalsize\bfseries\raggedright}}
\@beginparpenalty=10000
\setlength{\@fptop}{0pt}
\setlength{\@fpsep}{14pt}
\makeatother

\pdfbookmark[0]{Appendix}{appendix}
\noindent{\Large\bfseries\color{accent}Appendix}\par
\vspace{2pt}
\noindent Each section answers one question. In the text, \emph{our fit} is \ours{} without labels.\par
\vspace{1pt}
\AppendixMap

\section{Notation}
\label{app:notation}

All questions of a panel share the same parameters $\psi$.

\NotationTable

\section{Proofs}
\label{app:proof}

This section proves Theorem~\ref{thm:ident}, Eq.~\eqref{eq:posterior} and Corollary~\ref{cor:kish}. The theorem joins
Propositions~\ref{prop:ident} (scores) and~\ref{prop:verdictfactor} (judges), which give the exact conditions. All results hold at the
population parameters $\psi$. They do not establish that the fitted values $\hat s_c$ and $\hat p_c$ are consistent or calibrated.

\subsection{Identification from repeated scores}
\label{app:ident}

Scores of attempts with the same answer differ only through attempt noise. Once this noise is known, the averages of
many answers show the rest of the model.

\begin{proposition}[Identification from repeated scores]
\label{prop:ident}
Assume Eq.~\eqref{eq:model}.
\begin{parts}
\item Repeated cells identify $S_w$ through
\[
\mathbb E\!\left[\sum_{i\in c}(z_i-\bar z_c)(z_i-\bar z_c)^\top
\,\middle|\, n_c\right]=(n_c-1)S_w,\qquad n_c\ge2.
\]
\item Suppose cells of size at least two have positive probability, some cell size $n$ has both classes with positive
probability, $d\ne0$, and $\Sigma_n=B+S_w/n\succ0$. The distribution of means at that size, together with $S_w$,
identifies $m,d,B$ up to class exchange. A known orientation $\mathbf1^\top d>0$ fixes the exchange and identifies the
score likelihood ratio.
\end{parts}
\end{proposition}

\begin{proof}
\textbf{(a)} Let $z_{ci}\in\mathbb R^{K_S}$ be the scores of attempt $i$ in cell $c$. Within a cell, the class, the
factor and the reader error cancel, so $z_{ci}-z_{cj}=\varepsilon_{ci}-\varepsilon_{cj}$. For distinct attempts, the
conditional second moment of this difference is $2S_w$, which identifies $S_w$. Equivalently, the pooled estimator
\begin{equation}
\label{eq:sw_estimator}
\widehat S_w=
\frac{\sum_{c:n_c\ge2}\sum_{i=1}^{n_c}
 (z_{ci}-\bar z_c)(z_{ci}-\bar z_c)^\top}
 {\sum_{c:n_c\ge2}(n_c-1)}
\end{equation}
is conditionally unbiased whenever its denominator is positive.

\textbf{(b)} Let $\pi_n$ be the share of right answers among cells of size $n$. Their score means follow the mixture
$(1-\pi_n)\,\mathcal N(m-d/2,\Sigma_n)+\pi_n\,\mathcal N(m+d/2,\Sigma_n)$. Because $0<\pi_n<1$, $d\ne0$ and $\Sigma_n\succ0$, Gaussian-mixture identification determines the two means, the common
covariance and the mixing proportion up to class exchange~\citep{teicher1963,yakowitz1968}. This gives $m$, $d$ and
$B=\Sigma_n-S_w/n$, and $\mathbf1^\top d>0$ fixes the exchange.
\end{proof}

\paragraph{What the repeats add.} The mixture alone is identifiable at $n=1$; the repeats identify the split between $B$ and
$S_w$. Both parts assume one $S_w$ for all classes and cell sizes. Appendix~\ref{app:variants} compares the classes on real
panels. No test here compares cell sizes; Appendix~\ref{app:repeat-noise} tests only the $1/n_c$ scaling.

\paragraph{Which group is the right one?}
Exchanging the classes, $d\to-d$, $\pi_n\to1-\pi_n$ and $\alpha_{0k}\leftrightarrow\alpha_{1k}$ for the judges, leaves the
distribution of the readings of a cell unchanged. Proposition~\ref{prop:ident} therefore needs an assumption that links readings to
correctness, here $\mathbf1^\top d>0$.

\needroom{9\baselineskip}
\subsection{Identification of the judges}
\label{app:proof-verdictfactor}

The scores act as soft labels for the judges: with the evidence about the shared factor held fixed, they still separate likely
right from likely wrong answers, which reveals how the judges respond to each.

\begin{proposition}[Identification of the judges]
\label{prop:verdictfactor}
Under the mixed likelihood in Eq.~\eqref{eq:mixed_likelihood}, fix a cell size $n$ and assume the hypotheses of
Proposition~\ref{prop:ident} at that size, the orientation $\mathbf1^\top d>0$, that $b$ and $D$ are identified from
$B=bb^\top+D$ (three nonzero loadings suffice~\citep{anderson1956}, with a sign convention on $b$), and that $d$ is not a scalar multiple of $b$.
Then, for each class, the conditional law of $Y_c$ given $\bar z_c$ is identified and depends on $\bar z_c$ only through the
factor score $b^\top(D+S_w/n)^{-1}\bar z_c$, so the joint log-likelihood ratio $s_c(\psi)$ is identified.
\end{proposition}

\begin{proof}
Fix $n$ and write
\[
V_n=D+S_w/n,\quad v_n=\frac1{1+b^\top V_n^{-1}b},\quad \mu_y=m+d(y-\tfrac12),\quad
t(\bar z)=b^\top V_n^{-1}\bar z .
\]
Let $\pi_n=P(y_c=1\mid n_c=n)$ and
$\rho_n(\bar z)=P(y_c=1\mid\bar z_c=\bar z,n_c=n)=\sigma(\logit\pi_n+s_n(\bar z))$, with $s_n$ the score log-likelihood ratio of
Eq.~\eqref{eq:s} and $\sigma$ the logistic function; this posterior probability $\rho_n$ is distinct from the correlation $\rho_c$ of
Corollary~\ref{cor:kish}. By Proposition~\ref{prop:ident}, $m,d,S_w,B,\pi_n$ and hence $s_n$ and $\rho_n$ are identified; by
assumption so are $b$ and $D$.
\begin{steps}
\item \emph{Factor posterior.} Since $\bar z\mid y,\eta\sim\mathcal N(\mu_y+b\eta,V_n)$ and $\eta\sim\mathcal N(0,1)$, Gaussian
conjugacy gives $\eta\mid\bar z,y\sim\mathcal N(g_y(t(\bar z)),v_n)$ with $g_y(t)=v_n[t-b^\top V_n^{-1}\mu_y]$. It depends on $\bar z$ only through $t(\bar z)$.
\item \emph{Decomposition.} The two blocks are independent given $(y,\eta,n)$. With $q_y(Y;t)=P(Y\mid\bar z,y)$,
\begin{gather}
q_y(Y;t)=\int\mathcal N(\eta;g_y(t),v_n)\,P(Y\mid y,\eta)\,d\eta,\notag\\
\label{eq:verdict-decomp}
P(Y\mid\bar z)=\rho_n(\bar z)\,q_1(Y;t(\bar z))+(1-\rho_n(\bar z))\,q_0(Y;t(\bar z)).
\end{gather}
\item \emph{Observability.} The law of $(\bar z_c,Y_c)$ given $n_c=n$ is observed, and $\bar z_c$ has a positive density on
$\mathbb R^{K_S}$, so the left side of Eq.~\eqref{eq:verdict-decomp} is determined for almost every $\bar z$. Both sides
are continuous in $\bar z$, since $\rho_n$ is a logistic function of an affine map and each $q_y(Y;t)$ is a Gaussian smoothing of a
bounded function of $\eta$ whose mean $g_y(t)$ is affine in $t$. The left side is thus determined for all $\bar z$.
\item \emph{Separating the classes.} Fix $t$ and consider the hyperplane $H_t=\{\bar z:t(\bar z)=t\}$. The affine map $s_n$ is not
constant on $H_t$: by the Sherman--Morrison identity,
\[
\Sigma_n^{-1}d=V_n^{-1}d-v_n\,(b^\top V_n^{-1}d)\,V_n^{-1}b,
\]
which lies in the span of $V_n^{-1}b$ if and only if $d$ lies in the span of $b$, excluded by assumption. Hence $\rho_n$ takes two
distinct values $\rho',\rho''$ at two points of $H_t$, at which Eq.~\eqref{eq:verdict-decomp} has the same unknowns
$q_1(Y;t),q_0(Y;t)$. The two equations have determinant $\rho'-\rho''\ne0$ and determine both. Since $t$ was arbitrary, the
conditional laws are identified, and the joint ratio follows as
\[
s_c=d^\top\Sigma_n^{-1}(\bar z-m)+\log\frac{q_1(Y;t)}{q_0(Y;t)}.
\]
Only the conditional independence of $Y_c$ and $\bar z_c$ given $(y_c,\eta_c,n_c)$ was used, so the result holds for any conditional
law of the verdicts.\qedhere
\end{steps}
\end{proof}

\paragraph{Scope.} The result holds at every cell size at which right and wrong answers both occur, once some answers repeat, and the
judges inherit the orientation of the scores. The result does not cover
the collinear case $d\in\operatorname{span}(b)$, where step 4 fails, fewer than three nonzero loadings in $b$, or judges alone, as on
SuperGPQA. Without a shared error ($\beta=0$), three informative judges alone identify their response in each class, up to
class exchange~\citep{allman2009,kruskal1977}.

\paragraph{Our data.} Among the ten primary fits, only the two Hermes-3 tests use both scores and verdicts. With two score readers each
(Table~\ref{tab:panels}), they do not reach the three loadings, so Proposition~\ref{prop:verdictfactor} does not cover their joint fit.

\needroom{9\baselineskip}
\subsection{Posterior over answers}

Eq.~\eqref{eq:posterior} is Bayes' rule with one likelihood ratio per answer. Its weights $w_c=n_c$ follow from a simple model of
how a language model generates answers.

\begin{proposition}[Bayes posterior and answer selection]
\label{prop:exact}
Fix the counts and $\psi$. Suppose the prior over $H_q$ is proportional to
$w_h$, and conditional on $H_q$ and the counts, the cell summaries are
independent with likelihood
$f_{\mathbf1\{H_q=c\}}(T_c\mid n_c;\psi)$.
Then Eq.~\eqref{eq:posterior} is the Bayes posterior.
For $\mathcal C_q\ne\varnothing$, choosing its largest observed-cell
probability minimizes selection error among observed answers.
Under Eq.~\eqref{eq:model}, the score log-likelihood ratio is Eq.~\eqref{eq:s}.
\end{proposition}

\begin{proof}
Condition on the observed answer partition and counts. Under $H_q=\varnothing$, the joint likelihood is
$L_{\varnothing}=\prod_{u\in\mathcal C_q}f_0(T_u\mid n_u;\psi)$. Under $H_q=c$, only cell $c$ changes class, so
$L_c/L_{\varnothing}=f_1(T_c\mid n_c;\psi)/f_0(T_c\mid n_c;\psi)=\exp s_c(\psi)$. Multiplying these likelihoods by
$w_{\varnothing}$ and $w_c$, then normalizing, gives Eq.~\eqref{eq:posterior}. Given the cell summaries, choosing $c\in\mathcal C_q$
errs with probability $1-p_c(\psi)$; choosing the largest observed-cell probability minimizes this error pointwise and hence in
expectation. For score readers, both classes have the covariance $\Sigma_c\succ0$ and the means $m\pm d/2$, and the difference of the two
Gaussian log densities is Eq.~\eqref{eq:s}.
\end{proof}

\begin{proposition}[Answer-count prior]
\label{prop:crp}
Suppose every attempt has an extracted answer. Draw one question-level
$p_{\mathrm{gen}}\sim\mathrm{Uniform}[0,1]$; conditional on it, attempts
are independently correct with probability $p_{\mathrm{gen}}$.
Correct attempts share one answer, while wrong attempts form an independent
Chinese restaurant partition with unit concentration,
whose answers differ from the correct one.
Given the observed partition $\mathcal P$ of $N$ attempts into cells,
\[
P(H_q=c\mid\mathcal P)=\frac{n_c}{N+1},\qquad
P(H_q=\varnothing\mid\mathcal P)=\frac1{N+1}.
\]
\end{proposition}

\begin{proof}
At unit concentration, $M$ wrong attempts form a given partition into cells of sizes $m_1,\ldots,m_J$ with probability
$\prod_j(m_j-1)!/M!$~\citep{pitman1995}. The attempts that are correct are a given set of $N-M$ with probability
$\int_0^1p^{N-M}(1-p)^M\,dp=(N-M)!\,M!/(N+1)!$. The joint probability of the observed partition and this set of correct attempts is therefore $(N-M)!\prod_j(m_j-1)!/(N+1)!$. If no cell is correct, the product runs over
all cells and $M=N$. If cell $c$ is correct, its factor $(n_c-1)!$ is replaced by $(N-M)!=n_c!$. The odds are $n_c$, and
$1+\sum_cn_c=N+1$ is the normalizer.
\end{proof}

\paragraph{Where this prior is rough.}
The model gives probability $1/(N+1)$ to sampling no correct answer, $\priorMissImpliedThirtyTwo\%$ at $N=32$. The observed
rates on the panels with this budget run from $\priorMissLo$ to $\priorMissHi\%$. The implemented $w_{\varnothing}=1+n_{\varnothing}$ also counts extraction failures, which Proposition~\ref{prop:crp} does not
derive.

\needroom{9\baselineskip}
\subsection{Kish's discount}
\label{app:scalar}

For equally informative readers with equally correlated errors, the joint evidence is the average evidence times one number,
the effective reader count.

\begin{statement}{Corollary~\ref{cor:kish}, exact statement}
Consider score readers at a fixed cell size, with $K=K_S>1$. Let $A_c=\operatorname{diag}(\sqrt{(\Sigma_c)_{kk}})$ and
$R_c=A_c^{-1}\Sigma_c A_c^{-1}$. Assume that
\begin{parts}
\item the standardized separations are equal, $A_c^{-1}d=a_c\mathbf1$ for $a_c>0$, which makes the readers equally informative;
\item $R_c=(1-\rho_c)I+\rho_c\mathbf1\mathbf1^\top$ with $-1/(K-1)<\rho_c<1$, which gives every pair of errors the correlation
$\rho_c$.
\end{parts}
Then Eq.~\eqref{eq:kish} holds.
\end{statement}

\begin{proof}
Set $x=A_c^{-1}(\bar z_c-m)$ and $a=A_c^{-1}d$. Since $\Sigma_c=A_cR_cA_c$, the score rule is $s_c=a^\top R_c^{-1}x$, with
$\lambda_{ck}=a_kx_k$. Under the assumptions, $a=a_c\mathbf1$ and $R_c\mathbf1=[1+(K-1)\rho_c]\mathbf1$. Hence
\[
s_c=\frac{a_c\mathbf1^\top x}{1+(K-1)\rho_c}
=\frac{\sum_k\lambda_{ck}}{1+(K-1)\rho_c}=K_{\mathrm{eff}}\bar\lambda_c,\qquad \bar\lambda_c=K^{-1}\sum_k\lambda_{ck}.
\]
Discounting the sum and extremizing the mean give the same statistic. For $K=1$, the rule is the single reader's log-likelihood
ratio.
\end{proof}

The $K$ readers have squared separation $d^\top\Sigma_c^{-1}d=a_c^2K_{\mathrm{eff}}$, like $K_{\mathrm{eff}}$ independent readers of the same quality. For $0<\rho_c<1$, $K_{\mathrm{eff}}$ grows with $K$ but stays below
$1/\rho_c$~\citep{clemen1985}.

\subsection{Fusion of calibrated binary probabilities}
\label{app:calibrated-information}

For calibrated forecasts, the same effective count is the exponent that extremizes their average.

\begin{statement}{Extremized mean}
Let $\pi=P(Y=1)\in(0,1)$, let each of $K>1$ readers report a calibrated probability $P_k$, so that $E[Y\mid P_k]=P_k$, and let
$\ell_k=\logit P_k-\logit\pi$ be its evidence. Suppose that $\ell$ is jointly Gaussian in each class with the same positive
definite covariance, that all readers have the same variance $v>0$, and that every pair has the same within-class correlation
$\rho$, with $-1/(K-1)<\rho<1$. Then
\[
\logit P(Y=1\mid P_1,\ldots,P_K)
 =\logit\pi+
 \frac{K}{1+(K-1)\rho}\,\overline\ell .
\]
\end{statement}

\begin{proof}
Let $\Sigma$ be the common covariance. Calibration makes $e^{\ell_k}$ the likelihood ratio of reader $k$, which matches the Gaussian
ratio only if the class means are $\pm\Sigma_{kk}/2$. The readers are then equally informative, and Corollary~\ref{cor:kish} gives the
average, centered at the common prior, the exponent $K_{\mathrm{eff}}$.
\end{proof}

\paragraph{Marginal correlation.} Our applications replace $\rho$ by the marginal correlation of the readers. In this model, it is larger
than $\rho$ and gives a smaller exponent, because real differences between targets count as agreement. It is only a proxy, and the inputs
need not satisfy the conditions above.

\section{Fitting the model}
\label{app:estimator}

All verifier panels share one likelihood and one set of updates. In simulations, the fit fails when right answers are rare (Table~\ref{tab:rare}).

\subsection{Likelihood and updates}
\label{app:updates}

Attempts at question $q$ with the same normalized answer form a cell $c\in\mathcal C_q$. We standardize each reader's scores over the training questions and keep the cell averages and yes counts, $T_c=(\bar z_c,Y_c)$.

\begin{statement}{Likelihood of a cell}
Let $\mu_y=m+d(y-\tfrac12)$. Given the cell size $n_c$, class $y$ and shared factor $\eta\sim\mathcal N(0,1)$, the average score vector
and the judges' yes counts are mutually independent:
\begin{gather}
\bar z_c\sim\mathcal N\!\left(\mu_y+b\eta,\ D+S_w/n_c\right),\notag\\
\label{eq:model_bin}
Y_{kc}\sim\mathrm{BetaBinomial}\!\left(n_c,\ p_{yk}(\eta),\ \varrho_k\right),
\qquad p_{yk}(\eta)=\Phi(\alpha_{yk}+\beta_k\eta).
\end{gather}
Averaging over the factor gives the likelihood of the cell:
\begin{equation}
\label{eq:mixed_likelihood}
f_y(T_c\mid n_c;\psi)
=\int\phi(\eta)\,
\mathcal N\!\left(\bar z_c;\, \mu_y+b\eta,\, D+\tfrac{S_w}{n_c}\right)
\prod_{k=1}^{K_B}
\mathrm{BB}\!\left(Y_{kc};\, n_c,p_{yk}(\eta),\varrho_k\right)d\eta.
\end{equation}
\end{statement}

$\mathrm{BetaBinomial}(n,p,\varrho)$ has mean $np$ and variance $np(1-p)[1+(n-1)\varrho]$; its beta parameters are $p\kappa$ and
$(1-p)\kappa$ with $\kappa=(1-\varrho)/\varrho$. $\mathrm{BB}$ is its mass function, $\phi$ is the standard normal density, and
$\psi=(m,d,b,D,S_w,\alpha_0,\alpha_1,\beta,\varrho)$ collects the parameters.

\begin{statement}{The fit without labels}
\begin{steps}
\item \emph{Noise.} Estimate $S_w$ with Eq.~\eqref{eq:sw_estimator} and keep it fixed. Each question's unextractable attempts
count as one more cell, and the denominator is at least one.
\item \emph{Start.} Fit the scalar starting rule by EM, from equal probabilities for all answers to a question. It treats every reader, judges
included, as a Gaussian score with two ordered class means, adds up the evidence of the $K$ readers and divides the sum by $1+(K-1)\bar\rho$, where
$\bar\rho$ is the average correlation of their attempt noise. Its posterior, with the counts and the option that no answer is right, gives the first
probability $r_c$ that a cell is right. Step 4 with this $r_c$ gives the first $m,d,b,D$. Judges start at $\Phi^{-1}$ of the weighted yes rates,
clipped to $[.02,.98]$ and ordered, with $\hat\beta_k=.5$ and $\hat\varrho_k=.05$.
\item \emph{Posterior.} Set $r_c=\operatorname{clip}(\hat p_c,10^{-6},1-10^{-6})$ with Eq.~\eqref{eq:posterior} and no separate class prior.
Within each class, weight the 32 Gauss--Hermite nodes of $\eta$ by the conditional likelihood, normalize, and multiply by $r_c$ or $1-r_c$. Probit
probabilities are clipped to $[10^{-5},1-10^{-5}]$. Nodes are fixed (adaptive on SuperGPQA) and can miss a narrow likelihood in a large cell.
\item \emph{Scores.} The weighted class means give $m$ and $d$; if a reader's class-one mean is below its class-zero mean, both become their
midpoint. Take the weighted covariance of the cell averages about their class means and subtract the noise
$\widehat S_w\,\overline{1/n_c}$, with an unweighted mean over the valid training cells. Project the result to positive definiteness and fit
it by $\hat b\hat b^\top+\widehat D$, in thirty alternations of a rank-one eigenfit and a diagonal update, with $\widehat D_{kk}\ge10^{-3}$.
\item \emph{Judges.} Take six damped Fisher-scoring steps per judge, with the exact beta-binomial score and the quasi-binomial
information, order the intercepts so that $\hat\alpha_{1k}\ge\hat\alpha_{0k}$, and search $\log\varrho_k\in[\log.005,\log.9]$ by golden
section.
\item Repeat steps 3 to 5 ten times, then compute the posterior from the final parameters.
\end{steps}
\end{statement}

With labels, the training grades fix $r_c$ (Table~\ref{tab:protocol}), and nothing else changes. On the PPE panels and our own, two threads fit and predict a fold in about $0.1$ seconds or less once the readings are loaded.

\paragraph{No guarantee of ascent.} The moment updates and the ordering constraints, $d_k\ge0$ and $\alpha_{1k}\ge\alpha_{0k}$, can
lower the likelihood, and identification does not guarantee that the updates converge. The constraints are stronger than the orientation
in Proposition~\ref{prop:ident}. Unextractable attempts enter $\widehat S_w$ and the start as if they were one answer; after that, only their number counts, through $w_{\varnothing}$.

\subsection{Checks of the fit}
\label{app:numerics}
\label{app:recovery}
\label{app:outvoted}
\label{app:repeat-noise}

The quadrature and the start matter little and the counts much (Table~\ref{tab:changes}). The $1/n_c$ scaling of the noise has no
demonstrated advantage: a constant scale is more accurate on one of six panels.

\ChangesTable

\paragraph{Rare right answers.} If few attempts are right, the fit misses the separation $d$ (Table~\ref{tab:rare}), and where it finds none, it returns little more than the vote. The count prior causes this. It expects an attempt to be right half of the time on average and so trusts frequent
answers too much, and the updates lose a separation that the starting rule had found. The simulation follows our model, except that every attempt is right with the same chance (2,500 questions, 12 attempts, 5 score readers, 3 draws).

\RareTable

\section{Data}
\label{app:datasets}

The panels pair public benchmarks with answers and readings that others released or that we generated.
Table~\ref{tab:panels} lists the panels and the models. Table~\ref{tab:sources} says how we obtained and prepared each dataset.

\PanelsTable
\SourcesTable

\paragraph{Files released with Weaver.}
We developed the method on the files released with Weaver, which supply GPQA, MATH500, MMLU-Pro and MMLU~\citep{hendrycks2021mmlu} for
Llama-70B and Llama-8B, with 100 attempts per question and their verifier scores.
The PPE panels and our own were also in use during development. Apart from the code check in Appendix~\ref{app:baselines}, we report no results on the original
Weaver panels because some recomputed verifier scores differed from the release. The two frozen Hermes-3 panels use questions
from the Weaver files (Table~\ref{tab:plans}).

\paragraph{Judges on our own panels.} Their log-odds enter the fit as scores. Their verdicts are mostly yes: of the 31 judge readers (16
distinct judges), 26 say yes on $82.2$ to $99.9\%$ of the admitted attempts and five on $38.3$ to $72.0\%$. In a prespecified test of whether the shared factor carries a gain, we refitted these panels with the verdicts as a judge block, without and then with an
execution checker, which runs programs written for the problem and compares their output with the answer. Its four conditions, among them that the judges add to the scores,
are not all met on any panel in either stage.

\paragraph{Grades.} On our own panels, an attempt is correct if its normalized boxed answer equals the reference. This misses some
equivalent forms. Of the 47{,}359 attempts on our own panels, 2{,}151 are correct but graded wrong.
On PPE MATH, we evaluated 16{,}328 attempts out of a budget of 16{,}384 ($512\times32$).
Of those evaluated, 233 are correct but graded wrong. We kept the original grades. With the corrected ones, every rule gains 4 to 8 points on our own panels, and the mean differences in
Table~\ref{tab:orientation} move by less than $0.2$ points, except for the two pools by answer (up to $0.5$).

\section{The ten verifier panels}
\label{app:verifier}

On average over the ten panels, our fit leads every other rule without labels (Table~\ref{tab:orientation}), but the intervals over both count-prior pools and the scalar starting rule reach zero.

\subsection{Protocol and rules}
\label{app:matched}
\label{app:baselines}

All rules share the questions, readings and grading, and all but Dawid--Skene and GLAD share the folds (Tables~\ref{tab:protocol} and~\ref{tab:rules}). We specified this protocol after development experiments on the same panels and on those released with Weaver. Two amendments, the second after a look at preliminary outputs, corrected the grouping of repeated instructions and reordered options, and we reran every fit. 

\ProtocolTable
\RulesTable

\paragraph{Several right answers.} The model allows at most one correct cell per question. On two panels, some questions have inconsistent
grades or several correct cells: 79 of the 512 pairs of PPE MATH and 84 of the 594 of MATH Level-5. They stay in the evaluation. For them, the fit with labels is a reference that treats every cell on its own.

\paragraph{Weaver.} The released code in the GitHub repository
\texttt{HazyResearch/scaling-verification} at commit \texttt{5924c97} reproduces the
published 70B MATH500, MMLU-Pro and MMLU accuracies on the released files. In our Weaver runs, answer frequency
enters the label model as an additional verifier. Transformations, pruning, class prior and label-model
parameters are fitted on the same training questions as our fit. The released code can also set thresholds from the class balance of the questions that it scores. Our runs
never use that option: no label of a held-out question enters a fit, and shuffling those labels leaves every Weaver score unchanged.
Weaver has no released constants for the ten panels. On average over them, tuning it on labels does not make it more accurate
(Table~\ref{tab:main}).

\subsection{Which way a verifier points}
\label{app:orientation}

On the PPE panels and our own, a verifier that runs against the others is reversed before anything is fitted. This changes our
ten-panel mean by only $0.1$ points (Table~\ref{tab:orientation}).

\paragraph{The rule.} Within each training fold, we correlate every standardized reader with the mean of the others and reverse it if the correlation is negative: $z\mapsto-z$ for scores, $v\mapsto1-v$ for verdicts. All signs are set in one pass from the original readings;
an undefined correlation changes nothing. They also apply to the test fold and to every rule, and Dawid--Skene and GLAD apply the rule to
their full panel. The rule relies on the other readers pointing to correctness, which their agreement alone cannot guarantee.

\paragraph{What it changes.} We fixed this rule after a check with labels revealed inverted columns on our own panels. We later dropped those columns. We predicted no reversal on the PPE panels, but
it reverses the response length on each. We also ran this check on the panels released with Weaver. The four frozen verifier tests keep the signs of their plans.

\subsection{Results and paired intervals}
\label{app:protocol}

The best equal-weight pool changes from panel to panel. Every pool except the two that average within answers is best, or tied for best,
on at least one. The strongest, the rank pool with our count prior, was chosen by its mean accuracy over the ten panels and so with their
outcomes. It is above the majority vote on every panel but Qwen-Math, by up to $6.8$ points. On four of the ten
panels, among them PPE MATH and SuperGPQA, it is also ahead of our fit, always with an interval that includes zero
(Tables~\ref{tab:orientation} and~\ref{tab:intervals}). Our own lead is largest on PPE MMLU-Pro. Without this panel, our lead over the vote and over Weaver is smaller, and its unadjusted intervals still exclude zero. Our fit is then only $0.1$ points ahead of the rank pool with our count prior $[-0.8,+1.1]$. Table~\ref{tab:rules} says which rules were added after scoring.

\OrientationTable
\IntervalsTable

\paragraph{Intervals.} Unless stated otherwise, intervals are $95\%$ percentile intervals from a paired bootstrap with at least 2,000 draws of whole problem groups or, for forecasts, of whole event trajectories. They hold the fitted models and the method's development fixed. Differences are computed before rounding. We did not test for equivalence. The last column of
Table~\ref{tab:orientation}, computed post hoc, is adjusted for its sixteen comparisons (Bonferroni) and holds the ten panels and the best pool
of each fixed. On SuperGPQA, the intervals for logistic regression and our fit with labels are post hoc.

\paragraph{Dawid--Skene and GLAD.} We compared three readouts after seeing the results and print the most accurate one, the answer with the largest
sum of posteriors, at $55.5$ and $55.7\%$ on average. The attempt with the largest posterior (ties go to the higher pooled score) reaches $53.2$ and $53.3\%$, and the mean log-odds within an answer plus $\log n_c$ reaches $48.5$ and $45.8\%$.

\paragraph{A single reader.} On the PPE panels and our own, our fit is level with the best score reader chosen with labels on
PPE MMLU-Pro and $1.0$ to $4.4$ points ahead of it on the others. Only the interval on Phi-3.5 excludes zero.

\subsection{Comparison with FUSE}
\label{app:fuse}

We could not locate public FUSE code when we ran the comparison. We used the released verifier ratings for
Humanity's Last Exam (HLE)~\citep{phan2025hle} and the IMO Shortlist~\citep{luong2025imobench} and compared
our accuracy with the results reported by \citet{lee2026fuse} (Table~\ref{tab:fuse}).
Their HLE subset includes 649 questions with at least 50 successful responses and at least one correct response each.
On HLE, our fit scored $54.2\%$, FUSE $54.3\%$ and majority vote $55.2\%$. On the IMO Shortlist, our fit trailed FUSE by $2.8$ percentage points.

\FuseTable

Each question has 50 attempts, rated from 0 to 5 by seven models on HLE and by nine on the IMO Shortlist (Hugging Face account
\texttt{FUSE-verifiers}). The fit is that of the PPE panels without the sign check, and a missing rating counts as zero, as in FUSE. With the
sign check, our fit reaches $53.6\%$ on HLE and is unchanged on the IMO Shortlist; if a missing rating counts as average, as on our panels, it
reaches $53.9$ and $56.9\%$. FUSE's values stay inside our intervals each time. The comparison is post hoc.

\section{Frozen tests}
\label{app:frozen}

For five tests, we fixed the readers, the planned rules and the planned comparison before scoring. One planned reader of the
two Hermes-3 tests, Skywork-Reward-V2-Qwen3-8B~\citep{liu2025skyworkv2}, was dropped after scoring because our software had not returned its
reward; with it, the differences were $-5.1$ points $[-9.5,-0.2]$ on GPQA and $-1.0$ $[-4.6,+2.6]$ on MMLU-Pro. The criterion is met only on MATH Level-5 (Table~\ref{tab:frozen}).

\FrozenTable

Table~\ref{tab:plans} says what was fixed and when, and Table~\ref{tab:fresh_panel} has the pools and the versions of our fit;
Dawid--Skene and GLAD are in Table~\ref{tab:orientation}. The verifier tests use the transformations in Appendix~\ref{app:matched}
and the initialization and ten updates in Appendix~\ref{app:updates}. HFC is in Appendix~\ref{app:hfc}.

\PlansTable
\FreshPanelTable

\subsection{Hermes-3 and MATH Level-5}
\label{app:fresh-panel}

\paragraph{Hermes-3.} The full model is not clearly more accurate than the planned pool on either panel. The criterion also asked it to beat the scalar
starting rule, the fit with $\beta=0$ and the scores alone, each with an interval above zero (Table~\ref{tab:fresh_panel}). On GPQA, every simpler version of our model has a
higher point accuracy; on MMLU-Pro, the scalar starting rule and the scores alone do. The comparison with the verdicts alone
is descriptive. By the protocol, a panel counts as uninformative if the judges say yes on more than $90\%$ of the attempts or if the balanced
accuracy of every judge is below $.55$. Neither panel does, although the judges on GPQA only reach $.547$ to $.558$.

\paragraph{MATH Level-5.} The pools with a count prior and the scalar starting rule come within one point of our fit, with intervals that
include zero. The panel keeps only problems that a model solves some of the time, so all accuracies hold for such problems; the filter is
the same for every rule and tunes nothing. On a fixed sample, the Spearman correlations between our scores and the released PPE scores
were at least \freshCParityLo{}. Response lengths matched exactly.

\paragraph{Corrected grades.} After scoring, we corrected the grades of four pairs of MATH Level-5. The grader had accepted wrong answers to
one problem whose reference answer is $1/2004!$, and it had rejected one right answer written with a root. Three pairs then had no correct
attempt and left the panel, and we refitted every rule. The planned difference was $+15.7$ points before the correction.

\paragraph{Fit or pool.} We know of no label-free diagnostic that tells in advance whether the fit or a pool is more accurate.

\subsection{SuperGPQA}
\label{app:supergpqa}

With four judges and no scores, this test asks whether the fusion of judges transfers. Neither planned difference is clearly above zero
(Table~\ref{tab:frozen}). The test says nothing about our noise estimate or about judges identified through scores.

\paragraph{Planned comparisons.} The two controls are our model without the shared error ($\beta=0$, refitted in the same way) and the scalar starting rule.
Success required positive lower bounds for both differences, with fits held fixed and with refitting, and positive differences with 128
quadrature nodes. The planned secondary scores favor our fit over $\beta=0$ and over the scalar rule: Brier score $.786$ against $.923$ and
$.811$, log loss $1.660$ against $3.343$ and $1.768$.

\paragraph{Other rules.} Against the majority vote, our fit gains \superVoteGap{} points [\superVoteGapLo, \superVoteGapHi], a planned
secondary comparison whose interval was computed post hoc. The product of judge marginals keeps the parameters of our fit and integrates
each judge on its own, with 128 nodes on both sides. The rules trained on labels use the \superLabelsLo{} to \superLabelsHi{} training
questions of each fold and are references without an equivalence margin. Our model stops after ten updates, which need not be its optimum,
and logistic regression selects $C=\superLogisticC$ on every fold.

\paragraph{Judges.} A judge sees the question, the options and the whole visible response, but not the reference answer. It writes its reasoning, kept even at the length cap, and we then compare the log-probabilities of the continuations \texttt{True} and
\texttt{False}. The four judges gave \superReadings{} new readings. Their balanced accuracy, \superJudgeBalancedLo{} to
\superJudgeBalancedHi\%, played no part in choosing questions. Checkpoints, templates and length caps were fixed in advance, and we used the answer key only after saving the label-free predictions of all five folds.

\section{Adaptive sampling}
\label{app:stopping}

Stopping early costs about half a point or less against using all attempts on nine of the ten panels, and $1.3$ points on Phi-3.5. On average it is
$3.7$ points more accurate than Adaptive-Consistency (Table~\ref{tab:sampling_matched}), which stays within about $0.1$ points of the vote over all attempts on every panel. This lead is largest on PPE
MMLU-Pro; without that panel, it is $2.2$ points $[+1.1,+3.2]$. On average, $16\%$ of our runs end after two attempts and $61\%$ use all of them.

\MatchedSamplingTable

\paragraph{Setup.} Both stopping rules see the same attempts, in thirty seeded orders per question, with the final label-free fits; nothing is
fitted on held-out outcomes. From the second attempt on, ours stops at posterior $.9$ and Adaptive-Consistency by its Beta criterion at the
published threshold of $.95$, which uses counts only, with ties in release order. Both return the attempt of the chosen answer with the highest pooled score; only this step gives Adaptive-Consistency verifier scores. Unextractable attempts count only toward the option that no
answer is right. A question with fewer attempts than a fixed budget uses all of them. Intervals resample problem groups with all their orders.

\paragraph{Wrong majorities.} When more than half of the attempts agree on one wrong answer, Adaptive-Consistency returns that answer almost
every time (Table~\ref{tab:sampling_budgets}, computed after the outcomes were available). An answer counts as wrong here if most of its
attempts are graded wrong.

\SamplingBudgetTable

\paragraph{Fewer attempts.} With half of the attempts, 8 on SuperGPQA and 16 elsewhere, our fit is on average $2.2$ points more accurate than a vote over all of them $[+1.4,+3.1]$, and the vote is clearly ahead on no panel. Without PPE MMLU-Pro, where our lead is
largest, the difference is $+0.7$ points $[-0.2,+1.5]$. With only eight attempts, the comparison rests on that panel: against the vote over
all attempts, our fit is at $0.0$ points $[-0.8,+0.8]$ on the mean of the ten panels and at $-1.6$ points $[-2.4,-0.7]$ without PPE
MMLU-Pro. Against Adaptive-Consistency, the two differences are $0.0$ $[-0.8,+0.8]$ and $-1.5$ points $[-2.3,-0.7]$. We chose these
budgets after seeing the results.

\paragraph{Pools at the same budget.}
\label{app:pools-budget}
At eight attempts, even the best pool of each PPE panel, chosen on outcomes, is behind our fit, by $1.5$, $1.2$ and $6.3$ points (Table~\ref{tab:sampling_pools}). On the other seven panels, our lead over the best pool is between $-0.7$ and $+1.4$ points. The pools get the same
attempts, orders, readers and transforms as our fit, and nothing is refitted. We specified this analysis after the comparison with
Adaptive-Consistency had been reported.

\paragraph{Cost.}
\label{app:sampling-cost}
Every verifier reads every attempt. Half of the attempts with scores therefore cost less than a vote over all of them if running all
verifiers on an attempt costs less than generating it and extracting its answer. This leaves aside the fit, which needs scored attempts
on other questions. Adaptive-Consistency uses only counts to stop and takes slightly fewer attempts on average.
In our evaluation, it uses verifier scores to select an attempt with the chosen answer.
We report no measured savings, because the PPE release has no acquisition times.

\paragraph{How far to trust the posterior.}
\label{app:trust}
The fitted posterior is overconfident on eight of the ten panels. Across all ten, $16$ to $69\%$ of the runs reach posterior $.9$. They return a correct
answer $38\%$ (Hermes-3 GPQA) to $95\%$ (Qwen-Math) of the time, against mean posteriors of $91$ to $95\%$ (computed after the outcomes were available). The threshold sets an
empirical trade-off between accuracy and budget and is not a certificate: the bound of Eq.~\eqref{eq:sequential_bound} needs the true
parameters and a candidate fixed in advance, while our rule uses fitted ones and follows the leading answer. A true likelihood ratio has
mean one on wrong answers; the fitted one need not. In one fit to the whole panel with the original verifier signs, its mean on PPE MATH is about $15$, and one wrong
answer contributes $61\%$ of the sum. On each of the PPE panels and our own, at most $.038$ of the wrong cells have a ratio above $10$.

\paragraph{What no label-free rule can see.} Errors shared by the generating model and the readers can make a popular, high-scoring answer wrong
and leave the joint distribution of cell sizes and readings unchanged. A rule without labels cannot tell this world from one where the answer
is right.

\section{Forecast pooling}
\label{app:forecast-matched}

\begin{figure}[htbp]
\centering
\includegraphics[width=\textwidth]{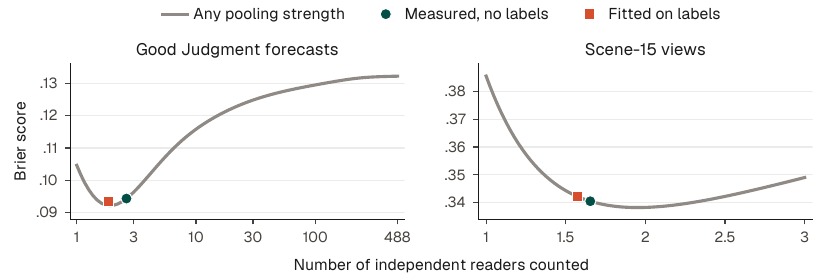}
\caption{Brier score (lower is better) of a pool that counts its readers as a given number of independent ones: at 1 it is the average of the
evidence, at the right end the full sum. Left: weekly Good Judgment forecasts, read at the median crowd of \crowdMedian{} people. Right: the
three calibrated cross-entropy classifiers for the three views of Scene-15. The gray curve uses the test outcomes and is only a reference.}
\label{fig:strength}
\end{figure}

On the weekly Good Judgment forecasts, the measured exponent scores almost as well as one fitted on outcomes. On HFC, the frozen test, both averages
score better. Figure~\ref{fig:strength} shows how the score depends on the exponent, and Table~\ref{tab:forecast_settings} gives the settings.

\ForecastSettingsTable

\subsection{Good Judgment}
\label{app:gjp-weekly}

The interval of the planned comparison, against the fitted exponent, includes zero (Table~\ref{tab:gjp_weekly}). Our pool recovers
\gjpWeeklyRecoveredShare\% of what the fitted exponent gains over the mean log-odds. The interval of this share is wide,
\gjpWeeklyRecoveredShareLo\% to \gjpWeeklyRecoveredShareHi\%, and was computed after the results were known.

\GjpWeeklyTable

\paragraph{The measured pool.} Event $q$ has $K_q$ forecasts $p_{qi}$. With $z_{qi}=\logit\operatorname{clip}(p_{qi},.005,.995)$ and
$x_q=K_q^{-1}\sum_iz_{qi}$, the pool predicts
\[
\hat p_q=\sigma\!\left(\frac{K_qx_q}{1+(K_q-1)\hat\rho}\right),
\qquad
\hat\rho=1-
\frac{\sum_{q\in\mathrm{train}}K_q\,\widehat{\mathrm{Var}}_i(z_{qi})}
{\left(\sum_{q\in\mathrm{train}}K_q\right)
 \widehat{\mathrm{Var}}_{q,i\in\mathrm{train}}(z_{qi})},
\]
with population-variance denominators and $\sigma$ the logistic function. $\hat\rho$ is the share of the variance that lies between
events, which needs no outcomes. The left curve of Figure~\ref{fig:strength} replaces $\hat\rho$ by constants from $1$ to $0$.
The markers show the median exponents.

\paragraph{How to read the exponent.} $\hat\rho$ differs from the correlation in Corollary~\ref{cor:kish} in two ways, so the exponent does not
count independent forecasters, and the pool has no exact-posterior interpretation. First, it contains each forecaster's own error: for $K$
unrelated forecasts it tends to $1/K$. Without this part, the median exponent stays at \crowdKeff{}, and no Brier score in
Tables~\ref{tab:gjp_weekly} and~\ref{tab:hfc_raw} moves by more than $.0002$. Second, real differences between events raise it. If the outcomes are used to remove them, the median crowd is worth about $5.6$ independent forecasters, at a higher Brier score, $.107$.

\paragraph{The other rules.} The fitted exponent $\gamma\in[0,10]$ minimizes the Brier score of $\sigma(\gamma x_q)$ on the training events,
and the intercept and slope minimize the training log loss without a penalty. \citet[][Figure~1]{baron2014} use the exponent
$\forecastFixedExponent$ to illustrate extremization; their Table~1 has exponents between $\baronExponentLo$ and $\baronExponentHi$, fitted to
first-year outcomes of the same project. We do not refit the $\forecastFixedExponent$, and the comparison does not reproduce a published system.

\paragraph{Last forecasts.} The last column of Table~\ref{tab:gjp_weekly} scores \forecastReadings{} forecasts, each person's last before the
closing day, on \forecastEvents{} events with five event folds. There, our pool minus the exponent fitted on the other folds is $.0034$
$[-.0004,.0075]$. Fitting on earlier closing days instead gives the same order.

\subsection{Hybrid Forecasting Competition}
\label{app:hfc}

The planned criterion asked our pool to beat both exponents, with fits held fixed and with refitting. It is not met: after refitting,
the interval against the GJP-fitted exponent includes zero (Table~\ref{tab:frozen}). Both averages score better than our pool
(Table~\ref{tab:hfc_raw}); against the mean log-odds, the difference in Brier score is $\hfcRawMinusLogit$
$[\hfcRawMinusLogitLo,\hfcRawMinusLogitHi]$. The sum of the log-odds in Table~\ref{tab:pooling} was added later.

\HfcRawTable

\paragraph{Sharpening only.} An estimated correlation is at most one, so $K_{\mathrm{eff}}\ge1$: our pool can sharpen the mean log-odds but not
soften it.

\paragraph{Calibrated inputs.} In a development analysis designed after these results, we calibrated each forecast with an intercept and slope
fitted on earlier events and centered the pooled log-odds at the historical event rate. On the later predictions, measured and fitted pooling
then both score $\hfcCalMeasuredBrier$, against $.134$ for the mean log-odds and $.136$ for the mean probability, with intervals that include zero.

\section{Multi-view classifiers}
\label{app:multiview}

On the same calibrated classifiers, our pool improves on both averages for Scene-15. There, a plain product or a fitted discount
is better for TMC and RCML heads (Table~\ref{tab:identical_head_brier}; settings in Table~\ref{tab:vision_settings}).

\VisionSettingsTable

\subsection{Pools on the same classifiers}
\label{app:identical-heads}

Every classifier and its calibration stay fixed, and only the pool changes. For the calibrated probabilities $p_v$ of each view and the class
prior $\pi$, write
\[
Q_a=\operatorname{softmax}\Big(\log\pi+a\sum_v[\log p_v-\log\pi]\Big).
\]
The mean and sum of the evidence $\log p_v-\log\pi$ yield $Q_{1/K}$ and $Q_1$, respectively. Our pool is $Q_{1/[1+(K-1)\hat\rho]}$. Corollary~\ref{cor:kish} covers two
classes; with more classes, its discount is a heuristic. The fitted pool chooses $a\in[0,20]$ by
inner-fold log loss with the same training labels. The product leaves out the class prior. Native fusion keeps the concentrations of
TMC or RCML and fits one temperature after fusion. The right curve of Figure~\ref{fig:strength} scores $Q_a$ for the CE heads of Scene-15, with
$K_{\mathrm{eff}}=3a$; our pool is at about \viewKeff{}.

\IdenticalHeadBrierTable

\paragraph{The measured correlation.} $\hat\rho$ is the intraclass correlation of the evidence $\log p_v-\log\pi$ between views on the inner-fold
predictions, clipped to $[0,.999]$. For each class, the evidence is centered at one mean over all targets and views, and the cross-products between
views are pooled over classes. Differences between the average evidence of the views lower it, and signal between classes raises it.

\paragraph{Against the averages.} All six planned Brier comparisons on Scene-15 favor our pool, and the log loss points the same way
(Table~\ref{tab:identical_head_contrasts}). On Handwritten and PIE, our pool beats the mean probability for every set of heads. Against the mean
log-probability, the adjusted interval excludes zero there only for TMC heads on Handwritten. In accuracy, our pool is $0.4$ to $2.7$ points ahead
of the mean probability, with an interval above zero for TMC and RCML heads on Scene-15 and PIE. Against the mean log-probability, it is
level, $0.0$ to $0.6$ points ahead, and no interval is clearly above zero.

\IdenticalHeadContrastsTable

\paragraph{Against the other pools on Scene-15.} Our pool has its lowest Brier score and its highest accuracy
on CE heads. There, it also scores lower than the product and the fitted pool, and the interval against the sum includes zero. On TMC heads, native fusion, the product and the fitted
pool score lower than ours, and on RCML heads the fitted pool does, each with an interval that excludes zero. The sum on both and the product on RCML
heads are also lower, with intervals that include zero.

\paragraph{Share of the fitted gain.} On the CE heads of Scene-15, our pool recovers $104\%$ of what the fitted pool gains over the mean
log-probability, and $73$ to $113\%$ over all eight sets. Centering the evidence of each view at its own mean (post hoc) gives
larger correlations and shares of $88\%$ and $87$ to $107\%$.

\paragraph{Where the discount does not help.} On raw probabilities, the undiscounted product has a lower Brier score than our pool on seven of the
eight sets of heads, all but CE on PIE. On calibrated PIE, $\hat\rho=0$ throughout, so our pool is the sum. On Handwritten, the class prior is flat,
so the discount leaves the order of the classes and the accuracy as they are.

\subsection{Complete pipelines}
\label{sec:trained}

Our pipeline replaces evidential heads with CE heads, calibrates each view and pools with $Q_{1/[1+(K-1)\hat\rho]}$. It is more accurate
than TMC on all \nVisionBenchmarks{} benchmarks (Table~\ref{tab:trainedmain}). RCML's published accuracies are above our runs of its code and
above our pipeline.

\SupervisedComparisonTable

\paragraph{Where the gain comes from.} On Scene-15, most of it comes from the heads and their calibration. The discount alone adds
\mvSumSceneAccDelta{} points of accuracy, improves the Brier score by \mvSumSceneBrierDelta{} and lowers the expected calibration error from
\mvSumSceneEceSum{} to \mvSumSceneEceBridge{}; each interval excludes zero. On Handwritten, our pipeline is $0.75$ points more accurate than TMC
$[0.66,0.84]$ and than RCML $[0.68,0.82]$, and the discount lowers the Brier score by \mvSumHandBrierDelta. On PIE, it matches the accuracy of RCML,
and $\hat\rho$ is slightly negative before clipping, so the two pools coincide.

\paragraph{RCML.} \citet{xu2024rcml} report $99.40\%$ on Handwritten, \rcmlPublishedSceneAcc\% on Scene-15 and \rcmlPublishedPieAcc\% on PIE. For
Scene-15 and PIE, their released code uses one linear layer per view, ends each view with a softplus and fuses the views in index order; their
technical appendix describes a ReLU layer and fusion in order of decreasing uncertainty. Whether this explains the gap is untested. Our
Handwritten run of RCML, added after the other results, uses the fixed split and RCML's own learning rate; at TMC's learning rate it reaches
$97.0\%$.

\section{Checks of the assumptions}
\label{app:checks}

Real panels depart from two assumptions of the model, and relaxing either one does not help selection consistently. Repeated readings outside
the panels miss planned criteria too.

\subsection{Noise and independence on the panels}
\label{app:variants}

For these checks, we fit each of the PPE panels and our own once as a whole, with the original verifier signs. Each departure is above the
prespecified threshold of $\swBar$ on at least five of the six panels (Table~\ref{tab:assumptions}).

\AssumptionsTable

\paragraph{Same noise.} The departure is the Frobenius distance between the within-cell covariances of right and wrong answers, relative to the
pooled one. We relax the assumption with one $S_w$ per class, fitted on labels, which is an oracle. $S_w$ itself is estimated from answers with at
least two attempts, which are right more often than answers in general, by a median of $12.8$ points and at most $21.3$.

\paragraph{Independent answers.} The departure is the correlation of the pooled readings of a question's wrong cells, after centering by class. For
cells with $n_c\ge5$ its median rises to $0.58$, consistent with a shared question effect as $S_w/n_c$ shrinks. The planned probe
subtracts each question's mean from its scores. This also removes information on difficulty, because easy questions tend to have high-scoring
cells and a correct leader, so the probe does not isolate the cost of the dependence.

\subsection{Repeated readings outside the panels}
\label{app:repeats}

Neither camera samples nor forecast revisions meet the planned criteria for repeats (Table~\ref{tab:repeats}).

\RepeatsTable

\paragraph{Camera views.} A vision-language model reads \mvRepAttributes{} yes or no attributes from \mvRepViews{} camera
views of MVHumanNet recordings (the readers), with
\mvRepSamples{} samples per view (the repeats), on \mvRepTargets{} targets. The fit follows Appendix~\ref{app:matched}, with folds by subject and a
fitted class prior instead of the count prior. Two statistics of $S_w$ should lie in the $95\%$ range of a permutation null. Each leaves it on one
attribute, so the planned criterion is not met. In held-out AUROC, the fit without labels is \mvRepNoLabelsMinusMajority{} points ahead of
the majority vote $[\mvRepNoLabelsMinusMajorityLo,\mvRepNoLabelsMinusMajorityHi]$ and \mvRepPoolMinusNoLabels{} points behind the equal-weight pool
$[\mvRepPoolMinusNoLabelsLo,\mvRepPoolMinusNoLabelsHi]$. It does not differ clearly from the fit with labels or from a prespecified beta-binomial
version. The Gaussian likelihood only approximates binary readings and gives overconfident probabilities.

\paragraph{Forecast revisions.} Successive forecasts of one person do not repeat one reading. In \gjpRevTowardShare\% of the
\gjpRevPairs{} pairs of forecaster and event with a revision, the last one moves toward the outcome, and \gjpRevSystematicShare\% of the
residual variance attributed to noise is systematic. The variogram ratio is one for exchangeable repeats, two for a random walk.
Section~\ref{sec:bench} therefore uses only each person's latest forecast.

\end{document}